\pdfoutput=1
\documentclass[11pt,a4paper,onecolumn]{article}
\usepackage{latexml}
\iflatexml
  \usepackage{amsmath,amssymb,graphicx,booktabs,tabularx,enumitem,xcolor}
  \usepackage[round,authoryear]{natbib}
  \usepackage{hyperref}
  \providecommand{\Needspace}[1]{}
  \providecommand{\FloatBarrier}{}
  \newcommand{\seciEmph}[1]{\textbf{#1}}
  \newcommand{\seciResult}[1]{\textbf{#1}}
  \newcommand{\seciHFmark}{\includegraphics[height=10pt,alt={Hugging Face}]{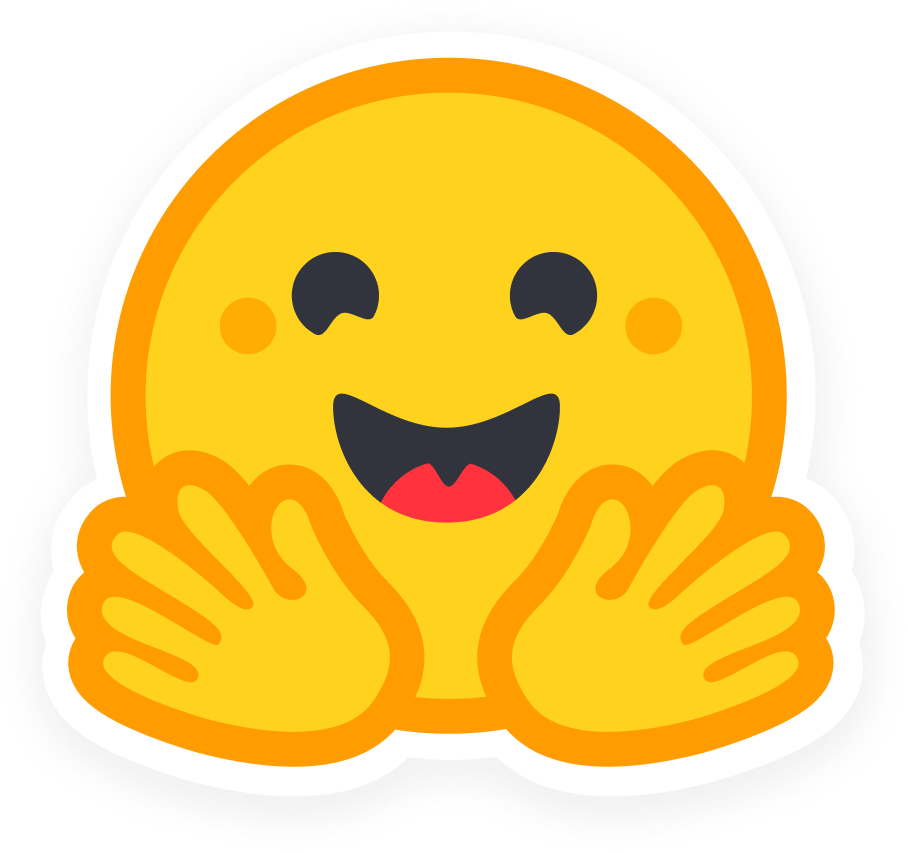}\,}
  \newcommand{\seciGHmark}{\includegraphics[height=10pt,alt={GitHub}]{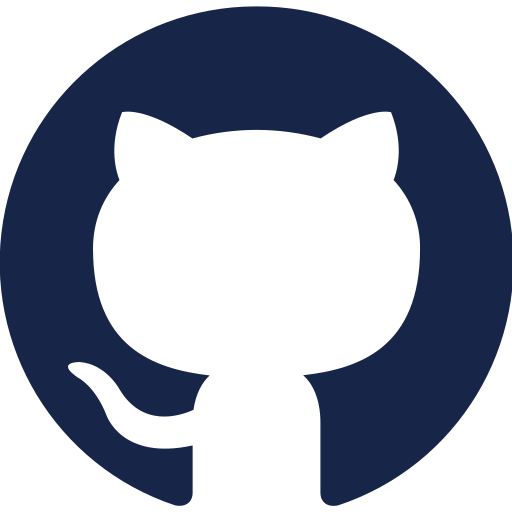}\,}
  \providecommand{\doi}[1]{\href{https://doi.org/#1}{doi: #1}}
  \newcommand{\seciTableStyle}{}
  \newcommand{\seciTightTable}{}
  \newcommand{\seciTeal}{}
  \newcommand{\seciPurple}{}
  \providecommand{\rowcolor}[1]{}
  \providecommand{\columncolor}[1]{}
  \definecolor{seciGroupText}{HTML}{225A9C}
  \newcommand{\seciCI}[2]{\ensuremath{#1\,#2}}
  \newcommand{\seciStack}[2]{#1\,#2}
  \newcommand{\seciPair}[2]{\shortstack{#1\\#2}}
\else
\makeatletter

\RequirePackage[T1]{fontenc}
\RequirePackage[utf8]{inputenc}
\RequirePackage[width=164mm,top=24mm,bottom=23mm,headheight=27pt,headsep=13pt,footskip=30pt]{geometry}
\RequirePackage{amsmath,amssymb,graphicx,booktabs,tabularx,colortbl}
\RequirePackage{newtxtext,newtxmath}
\RequirePackage{microtype,xcolor,etoolbox,placeins,enumitem,needspace}
\RequirePackage{fancyhdr,titlesec,caption,tikz}
\RequirePackage[round,authoryear]{natbib}
\RequirePackage[pdfusetitle]{hyperref}
\RequirePackage{bookmark}
\hypersetup{colorlinks=true,linkcolor=blueink,citecolor=blueink,urlcolor=blueink,
  bookmarksopen=false,bookmarksnumbered=true,pdfstartview=FitH,pdfdisplaydoctitle=true}
\providecommand{\doi}[1]{\href{https://doi.org/#1}{doi:\,\nolinkurl{#1}}}
\IfFileExists{T1Nunito-TLF.fd}{
  
  \newcommand{\seciBlack}{\fontseries{ub}\selectfont}
  \newcommand{\seciBold}{\fontseries{eb}\selectfont}
}{\newcommand{\seciBlack}{\bfseries}\newcommand{\seciBold}{\bfseries}}
\definecolor{ink}{HTML}{172549}
\definecolor{blueink}{HTML}{225A9C}
\definecolor{muted}{HTML}{536381}
\definecolor{linegray}{HTML}{CBD8E8}
\definecolor{sky}{HTML}{91D5FF}
\definecolor{peach}{HTML}{FFB386}
\definecolor{glow}{HTML}{FFD693}
\definecolor{pale}{HTML}{EFF8FF}
\definecolor{papertext}{HTML}{1F2737}
\AtBeginDocument{\color{papertext}\global\let\default@color\current@color}
\renewcommand{\headrule}{\hbox to\headwidth{\color{sky}\rule{28pt}{.65pt}\color{peach}\rule{13pt}{.65pt}%
  \color{linegray}\leaders\hrule height .45pt\hfill}}
\renewcommand{\sectionmark}[1]{\markboth{Benchmarking Social Event Fidelity}{}}
\fancypagestyle{opening}{\fancyhf{}\renewcommand{\headrule}{}%
  \fancyfoot[C]{\sffamily\seciBold\color{muted}\small\thepage}}
\titleformat{\section}{\sffamily\seciBlack\fontsize{16.2}{18}\selectfont\color{ink}\raggedright}{\color{blueink}\thesection}{.65em}{}
\titleformat{\subsection}{\sffamily\seciBold\fontsize{13.2}{15.5}\selectfont\color{ink}\raggedright}{\color{blueink}\thesubsection}{.65em}{}
\titleformat{\subsubsection}{\sffamily\seciBold\fontsize{11.1}{13.5}\selectfont\color{blueink}\raggedright}{\thesubsubsection}{.65em}{}
\titlespacing*{\section}{0pt}{14pt plus 3pt minus 2pt}{5pt}
\titlespacing*{\subsection}{0pt}{10pt plus 2pt minus 2pt}{3pt}
\titlespacing*{\subsubsection}{0pt}{8pt plus 1pt minus 1pt}{2pt}
\setlist[itemize]{topsep=4pt,itemsep=2pt,parsep=1pt,leftmargin=1.5em,label=\textcolor{blueink}{\small\textbullet}}
\AtBeginDocument{\setlength{\abovedisplayskip}{6pt plus 2pt minus 2pt}
  \setlength{\belowdisplayskip}{6pt plus 2pt minus 2pt}
  \setlength{\abovedisplayshortskip}{1pt plus 2pt}
  \setlength{\belowdisplayshortskip}{4pt plus 1pt minus 2pt}}
\DeclareCaptionFont{compact}{\fontsize{9.6}{11.6}\selectfont}
\DeclareCaptionFont{caplabel}{\sffamily\seciBlack\color{blueink}}
\newcommand{\entry}[2]{\par\noindent{\sffamily\fontsize{9.8}{11.5}\selectfont
  \hyperref[#1]{\makebox[1.8em][l]{\seciBlack\ref*{#1}}\textcolor{ink}{\bfseries #2}\hspace{6pt}%
  {\color{linegray}\leaders\hbox to .55em{\hss.\hss}\hfill}\hspace{4pt}\makebox[1.5em][r]{\seciBold\pageref*{#1}}}\par}}
\definecolor{seciTealHead}{HTML}{D9EEFF}
\definecolor{seciTealGroup}{HTML}{EAF5FE}
\definecolor{seciTealBand}{HTML}{F4F9FD}
\definecolor{seciTealInk}{HTML}{215785}
\definecolor{seciPurpleHead}{HTML}{FFE3CE}
\definecolor{seciPurpleGroup}{HTML}{FFF0E5}
\definecolor{seciPurpleBand}{HTML}{FFFAF5}
\definecolor{seciPurpleInk}{HTML}{8D4420}
\newcommand{\seciTeal}{%
  \colorlet{seciHead}{seciTealHead}%
  \colorlet{seciGroup}{seciTealGroup}%
  \colorlet{seciBand}{seciTealBand}%
  \colorlet{seciGroupText}{seciTealInk}%
}
\newcommand{\seciPurple}{%
  \colorlet{seciHead}{seciPurpleHead}%
  \colorlet{seciGroup}{seciPurpleGroup}%
  \colorlet{seciBand}{seciPurpleBand}%
  \colorlet{seciGroupText}{seciPurpleInk}%
}
\newcommand{\seciTableStyle}{%
  \fontsize{9}{11}\selectfont
  \renewcommand{\arraystretch}{1.18}%
  \setlength{\tabcolsep}{2.5pt}%
  \setlength{\aboverulesep}{0pt}%
  \setlength{\belowrulesep}{0pt}%
}
\newcommand{\seciTightTable}{%
  \seciTableStyle
  \fontsize{9}{11}\selectfont
  \setlength{\tabcolsep}{1.8pt}%
}
\newcommand{\seciStack}[2]{\ensuremath{\vcenter{\offinterlineskip\halign{\hfil##\cr\noalign{\vskip2pt}#1\cr\noalign{\vskip1.5pt}{\fontsize{7}{8}\selectfont\color{black!75}#2}\cr\noalign{\vskip2pt}}}}}
\newcommand{\seciPair}[2]{\ensuremath{\vcenter{\offinterlineskip\halign{\hfil##\cr\noalign{\vskip2pt}#1\cr\noalign{\vskip2pt}#2\cr\noalign{\vskip2pt}}}}}
\newcommand{\seciCI}[2]{\seciPair{$#1$}{$#2$}}

\definecolor{seciAmber}{HTML}{A54A14}
\newcommand{\seciEmph}[1]{\textcolor{blueink}{\textbf{#1}}}
\newcommand{\seciResult}[1]{\textcolor{seciAmber}{\textbf{#1}}}
\newcommand{\seciHFmark}{\raisebox{-.15em}{\includegraphics[height=.94em]{huggingface.png}}\kern.23em}
\newcommand{\seciGHmark}{\raisebox{-.12em}{\includegraphics[height=.89em]{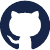}}\kern.23em}
\makeatother
\fi

\title{SECI: Benchmarking Social Event Fidelity in Brain-Conditioned Video Understanding and Reconstruction}
\iflatexml
\newcommand{\seciAff}[1]{\textsuperscript{#1}}
\author{%
  \href{https://hharr1son.github.io/}{Shuai~Huang}\seciAff{1,6*} \and
  \href{https://www.researchgate.net/profile/Haodong-Jing}{Haodong~Jing}\seciAff{2,6\textdagger{}*} \and
  \href{https://scholar.google.com/citations?user=WylY07wAAAAJ}{Jiaqi~Zhang}\seciAff{3,6} \and
  Zhehao~Xiao\seciAff{1,6} \and
  Yongwei~Zheng\seciAff{6} \and
  Wenbo~Li\seciAff{1} \and
  Shuhui~Zheng\seciAff{1} \and
  \href{https://scholar.google.com/citations?user=KbDu6NgAAAAJ}{Chendong~Qin}\seciAff{4,6} \and
  Hengyu~Zhang\seciAff{1} \and
  \href{https://faculty.xjtu.edu.cn/musaqy/}{Yongqiang~Ma}\seciAff{2} \and
  \href{https://www.hmshan.io/}{Hongming~Shan}\seciAff{1} \and
  \href{https://ai.fudan.edu.cn/zjp/list.htm}{Junping~Zhang}\seciAff{1} \and
  \href{https://ai.szu.edu.cn/english/info/1075/1315.htm}{Yifan~Yuan}\seciAff{5*} \and
  \href{https://faculty.xjtu.edu.cn/chenbd/}{Badong~Chen}\seciAff{2*}}
\else
\author{Shuai Huang, Haodong Jing, Jiaqi Zhang, Zhehao Xiao, Yongwei Zheng, Wenbo Li, Shuhui Zheng,
  Chendong Qin, Hengyu Zhang, Yongqiang Ma, Hongming Shan, Junping Zhang, Yifan Yuan, Badong Chen}
\fi
\date{}
\hypersetup{pdfkeywords={Brain decoding, Video reconstruction, Social event fidelity, Temporal event graphs, Benchmark}}
\newcommand{\CodeURL}{https://github.com/LynionAI/SECI}
\newcommand{\DataURL}{https://huggingface.co/datasets/LYNION28/SECI}
\newcommand{\ProjectURL}{https://lynionai.github.io/SECI/}
\newcommand{\IndustryName}{Lynion Intelligence}
\newcommand{\seciHFfile}[2]{\href{https://huggingface.co/datasets/LYNION28/SECI/blob/b894d87b78f6acc8ff190a87c8218076706c6d25/#1}{#2}}
\newcommand{\seciHFdir}[2]{\href{https://huggingface.co/datasets/LYNION28/SECI/tree/b894d87b78f6acc8ff190a87c8218076706c6d25/#1}{#2}}
\newcommand{\seciCode}[2]{\href{https://github.com/LynionAI/SECI/tree/2da82acd93790b306c84e16aa014782f360f945b#1}{#2}}

\newcommand{\seciAbstract}{%
Visual similarity alone cannot establish whether brain-conditioned video reconstruction preserves who attends to, communicates with, or interacts with whom. We introduce \seciEmph{Social, Emotional, and Cognitive Interactions (SECI)}, a benchmark linking machine-generated event graphs for 8,100 CineBrain clips to 32,400 participant--clip observations. The graphs encode speech, affect, and directed interactions across five temporal bins. Independent annotations of 156 representative clips yielded attention F1 scores of 0.322 for same-bin agreement and 0.179 when actor identity and direction also had to match. A blinded audit of 202 jointly annotated clips confirmed gaze in 13 of 14 jointly marked cases and shared direction in three of six. We develop NeuroSECI and benchmark five decoders using electroencephalography (EEG), functional magnetic resonance imaging (fMRI), or both. All five joint decoders surpassed the training prior in actor-presence timing, but none in directed-relation macro F1. Recording exchanges changed 0.1\% to 13.8\% of direction decisions without a clear accuracy advantage for matched recordings. Human review of 200 held-out clips raised the original NeuroSECI's matched F1 from \seciEmph{0.1724~to~0.5235} on 37 attention queries, whereas recording exchange changed human-scored F1 by only \seciEmph{0.0011}. Further review of 99 clips found agreement with human direction on 16 of 27 eligible queries under either recording assignment. Two blinded readers confirmed original actors and gaze direction in \seciResult{9~of~21} reconstructions using visually selected inputs, but \seciResult{none} using brain-selected inputs. SECI establishes a framework for evaluating stimulus-specific social event fidelity beyond visual similarity. We release the \mbox{\href{\DataURL}{\seciHFmark SECI annotations}} and \mbox{\href{\CodeURL}{\seciGHmark SECI benchmark code}}.%
}

\begin{document}
\iflatexml
  \maketitle
  \begin{abstract}
    \seciAbstract
  \end{abstract}
  \par
  \begin{center}
    \small
    \mbox{\shortstack[c]{\includegraphics[width=53pt,alt={Fudan University}]{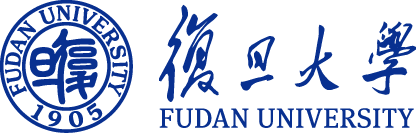}\\\textsuperscript{1}~Fudan University\\\textit{Shanghai, China}}}\quad
    \mbox{\shortstack[c]{\includegraphics[width=62pt,alt={Xi'an Jiaotong University}]{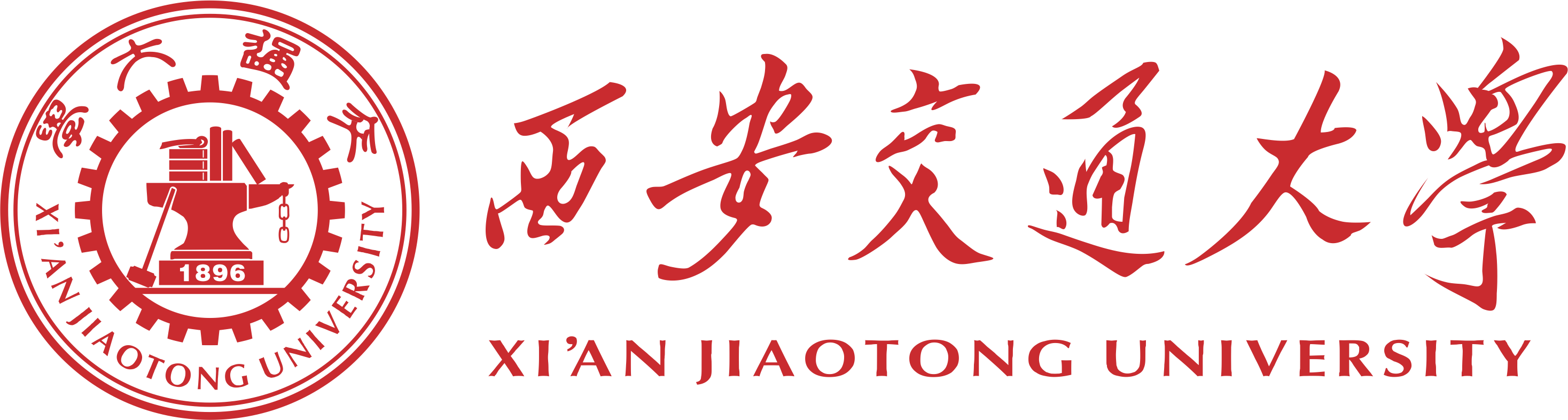}\\\textsuperscript{2}~Xi'an Jiaotong University\\\textit{Xi'an, China}}}\quad
    \mbox{\shortstack[c]{\includegraphics[width=62pt,alt={Jiangsu University}]{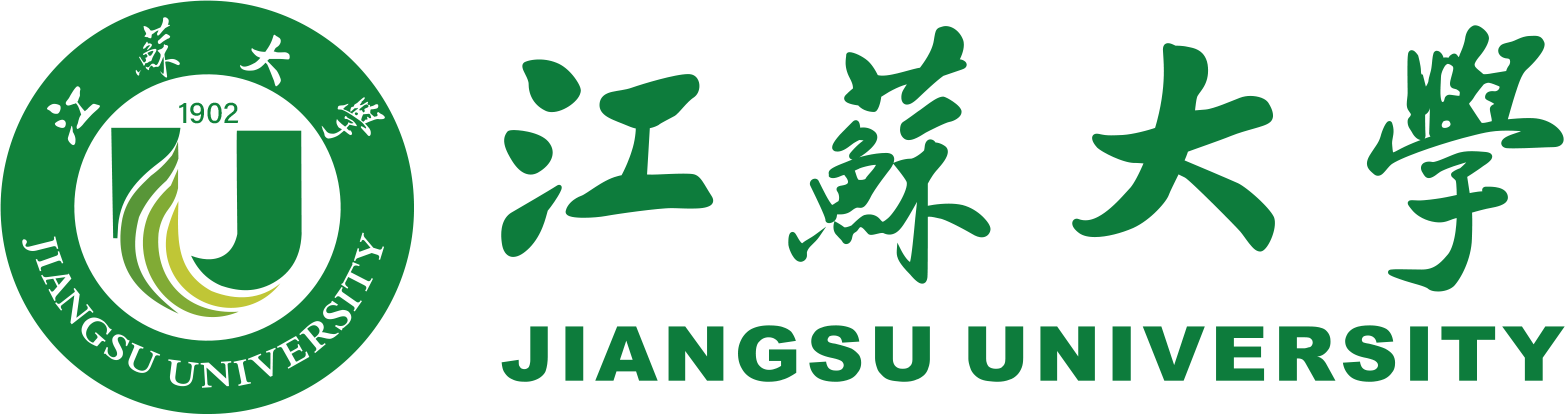}\\\textsuperscript{3}~Jiangsu University\\\textit{Zhenjiang, China}}}\par
    \mbox{\shortstack[c]{\includegraphics[width=66pt,alt={Shanghai Jiao Tong University}]{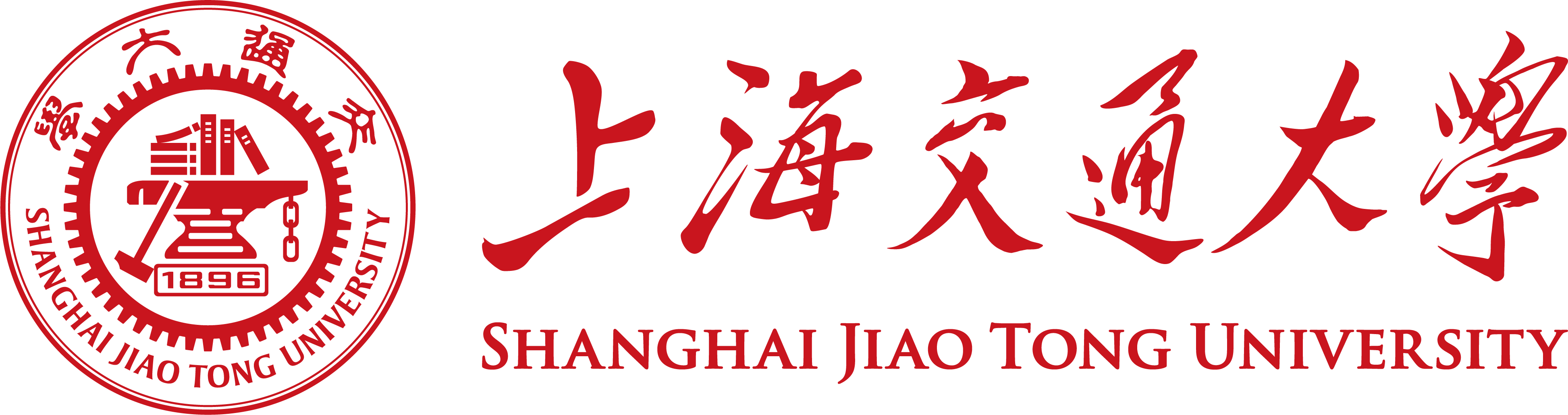}\\\textsuperscript{4}~Shanghai Jiao Tong University\\\textit{Shanghai, China}}}\quad
    \mbox{\shortstack[c]{\includegraphics[width=66pt,alt={Shenzhen University}]{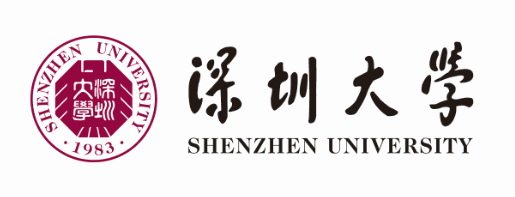}\\\textsuperscript{5}~Shenzhen University\\\textit{Shenzhen, China}}}\quad
    \mbox{\shortstack[c]{\includegraphics[width=67pt,alt={Lynion Intelligence}]{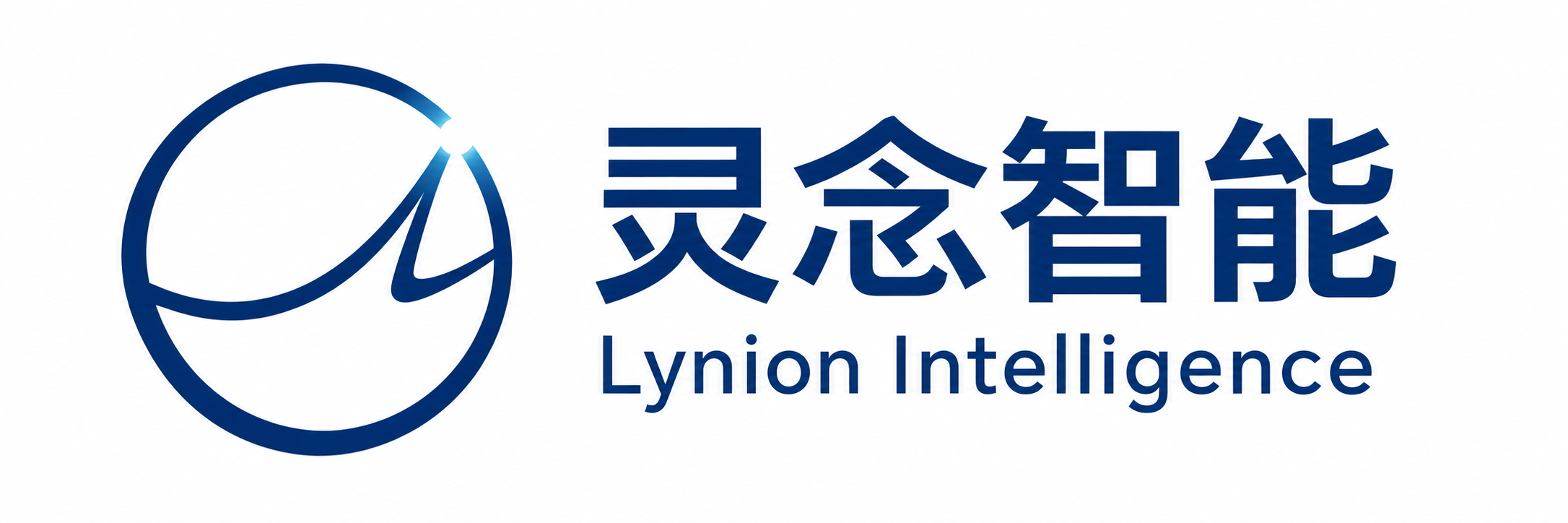}\\\textsuperscript{6}~\IndustryName\\\textit{Shanghai, China}}}\par
    \textsuperscript{\textdagger}~Project leader\qquad
    \textsuperscript{*}~Corresponding authors\par
    \href{mailto:shuang26@m.fudan.edu.cn}{shuang26@m.fudan.edu.cn}\quad
    \href{mailto:Jinghd@stu.xjtu.edu.cn}{Jinghd@stu.xjtu.edu.cn}\quad
    \href{mailto:yifanyuan@szu.edu.cn}{yifanyuan@szu.edu.cn}\quad
    \href{mailto:chenbd@mail.xjtu.edu.cn}{chenbd@mail.xjtu.edu.cn}\par
    \href{\ProjectURL}{\includegraphics[height=13pt,alt={SECI}]{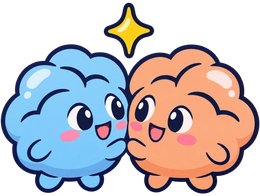}\,Project~Page}\quad
    \href{\CodeURL}{\seciGHmark GitHub~Code}\quad
    \href{\DataURL}{\seciHFmark Hugging~Face~Dataset}
  \end{center}
\else
\thispagestyle{opening}
\pdfbookmark[0]{SECI}{opening}
\hypertarget{firstpage}{}
\newcommand{\markedphrase}[1]{\begingroup
  \sbox0{#1}\rlap{\raisebox{-.11em}{\color{glow}\rule{\wd0}{.19em}}}\usebox0\endgroup}
\newcommand{\person}[2]{\mbox{#1\kern.07em\textsuperscript{\color{blueink}\seciBlack #2}}}
\newcommand{\action}[3]{\tikz[baseline=(btn.base)]{
  \node[inner sep=0pt,minimum width=#1pt,minimum height=22pt,rounded corners=11pt,fill=ink] at (0,-1.3pt) {};
  \node[inner sep=0pt,minimum width=#1pt,minimum height=22pt,rounded corners=11pt,fill=#2,draw=ink,
   text=ink,line width=.8pt,font=\sffamily\seciBlack\fontsize{10}{11}\selectfont] (btn) at (0,0) {#3};}}
\newcommand{\emailto}[1]{\href{mailto:#1}{#1}}
\begingroup
\setlength{\parskip}{0pt}\setlength{\parindent}{0pt}
\vspace*{-22pt}
\noindent\begin{minipage}[c]{.598\linewidth}
  \raggedright\color{ink}\sffamily\seciBlack
  \includegraphics[width=104pt]{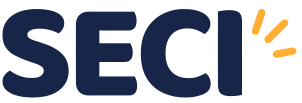}\par\vspace{8pt}
  \fontsize{15.65}{20.2}\selectfont
  Benchmarking \markedphrase{Social Event Fidelity}\\
  in Brain-Conditioned Video\\
  Understanding and Reconstruction\par
\end{minipage}\hfill
\begin{minipage}[c]{.377\linewidth}\includegraphics[width=\linewidth]{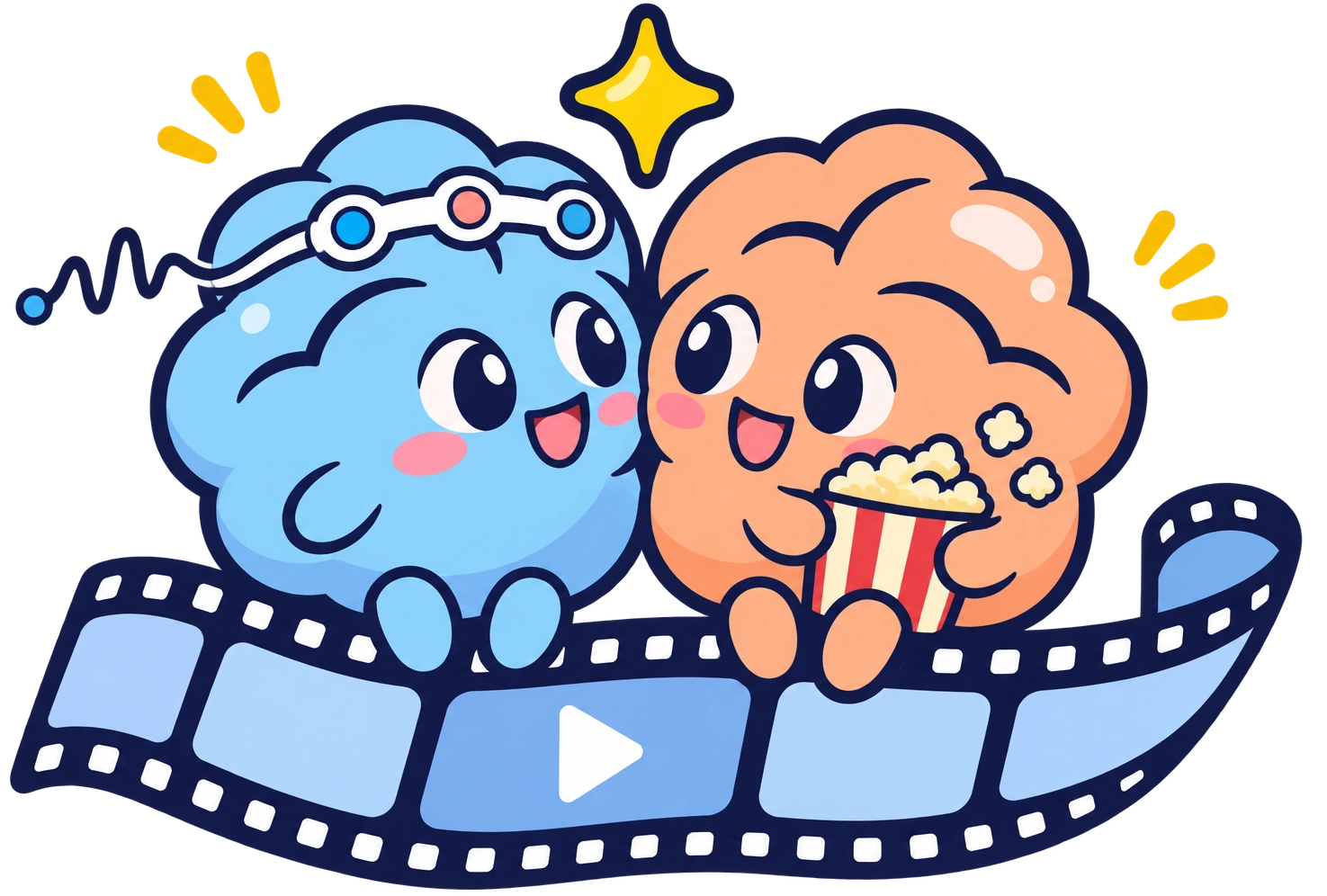}\end{minipage}
\par\vspace{14pt}
\centering\sffamily\color{ink}
{\fontsize{11.1}{16.3}\selectfont\bfseries
  \person{\href{https://hharr1son.github.io/}{Shuai Huang}}{1,6*}\quad
  \person{\href{https://www.researchgate.net/profile/Haodong-Jing}{Haodong Jing}}{2,6\dag *}\quad
  \person{\href{https://scholar.google.com/citations?user=WylY07wAAAAJ}{Jiaqi Zhang}}{3,6}\quad
  \person{Zhehao Xiao}{1,6}\quad
  \person{Yongwei Zheng}{6}\par
  \person{Wenbo Li}{1}\quad
  \person{Shuhui Zheng}{1}\quad
  \person{\href{https://scholar.google.com/citations?user=KbDu6NgAAAAJ}{Chendong Qin}}{4,6}\quad
  \person{Hengyu Zhang}{1}\quad
  \person{\href{https://faculty.xjtu.edu.cn/musaqy/}{Yongqiang Ma}}{2}\par
  \person{\href{https://www.hmshan.io/}{Hongming Shan}}{1}\quad
  \person{\href{https://ai.fudan.edu.cn/zjp/list.htm}{Junping Zhang}}{1}\quad
  \person{\href{https://ai.szu.edu.cn/english/info/1075/1315.htm}{Yifan Yuan}}{5*}\quad
  \person{\href{https://faculty.xjtu.edu.cn/chenbd/}{Badong Chen}}{2*}\par}
\vspace{12pt}
  \begin{minipage}[t]{.31\linewidth}
  \centering\color{ink}
  \makebox[\linewidth][c]{\raisebox{-.5\height}[14pt][14pt]{\includegraphics[height=19.5pt]{fudan.png}}}\par
  \vspace{3pt}{\fontsize{7.9}{9.4}\selectfont\seciBold
    \makebox[\linewidth][c]{\textsuperscript{\color{blueink}1}\,Fudan University}\par}
  {\fontsize{7.4}{9}\selectfont\bfseries\color{muted}Shanghai, China\par}
  \end{minipage}\hfill
  \begin{minipage}[t]{.31\linewidth}
  \centering\color{ink}
  \makebox[\linewidth][c]{\raisebox{-.5\height}[14pt][14pt]{\includegraphics[height=19.3pt]{xjtu.png}}}\par
  \vspace{3pt}{\fontsize{7.9}{9.4}\selectfont\seciBold
    \makebox[\linewidth][c]{\textsuperscript{\color{blueink}2}\,Xi'an Jiaotong University}\par}
  {\fontsize{7.4}{9}\selectfont\bfseries\color{muted}Xi'an, China\par}
  \end{minipage}\hfill
  \begin{minipage}[t]{.31\linewidth}
  \centering\color{ink}
  \makebox[\linewidth][c]{\raisebox{-.5\height}[14pt][14pt]{\includegraphics[height=18.7pt]{ujs.png}}}\par
  \vspace{3pt}{\fontsize{7.9}{9.4}\selectfont\seciBold
    \makebox[\linewidth][c]{\textsuperscript{\color{blueink}3}\,Jiangsu University}\par}
  {\fontsize{7.4}{9}\selectfont\bfseries\color{muted}Zhenjiang, China\par}
  \end{minipage}\par
\vspace{6pt}
  \begin{minipage}[t]{.31\linewidth}
  \centering\color{ink}
  \makebox[\linewidth][c]{\raisebox{-.5\height}[14pt][14pt]{\includegraphics[height=22.8pt]{sjtu.png}}}\par
  \vspace{3pt}{\fontsize{7.9}{9.4}\selectfont\seciBold
    \makebox[\linewidth][c]{\textsuperscript{\color{blueink}4}\,Shanghai Jiao Tong University}\par}
  {\fontsize{7.4}{9}\selectfont\bfseries\color{muted}Shanghai, China\par}
  \end{minipage}\hfill
  \begin{minipage}[t]{.31\linewidth}
  \centering\color{ink}
  \makebox[\linewidth][c]{\raisebox{-.5\height}[14pt][14pt]{\includegraphics[height=31.8pt]{szu.png}}}\par
  \vspace{3pt}{\fontsize{7.9}{9.4}\selectfont\seciBold
    \makebox[\linewidth][c]{\textsuperscript{\color{blueink}5}\,Shenzhen University}\par}
  {\fontsize{7.4}{9}\selectfont\bfseries\color{muted}Shenzhen, China\par}
  \end{minipage}\hfill
  \begin{minipage}[t]{.31\linewidth}
  \centering\color{ink}
  \makebox[\linewidth][c]{\raisebox{-.5\height}[14pt][14pt]{\includegraphics[height=28.5pt]{lynion.png}}}\par
  \vspace{3pt}{\fontsize{7.9}{9.4}\selectfont\seciBold
    \makebox[\linewidth][c]{\textsuperscript{\color{blueink}6}\,\IndustryName}\par}
  {\fontsize{7.4}{9}\selectfont\bfseries\color{muted}Shanghai, China\par}
  \end{minipage}\par
\vspace{9pt}
{\fontsize{8.75}{12.6}\selectfont\bfseries\color{muted}
  \textsuperscript{\dag}\,Project leader\qquad \textsuperscript{*}\,Corresponding authors\par
  \emailto{shuang26@m.fudan.edu.cn}\textsuperscript{*}\enspace{\color{linegray}\textbullet}\enspace
  \emailto{Jinghd@stu.xjtu.edu.cn}\textsuperscript{*}\enspace{\color{linegray}\textbullet}\enspace
  \emailto{yifanyuan@szu.edu.cn}\textsuperscript{*}\enspace{\color{linegray}\textbullet}\enspace
  \emailto{chenbd@mail.xjtu.edu.cn}\textsuperscript{*}\par}
\vspace{14pt}
\href{\CodeURL}{\action{101}{sky}{\raisebox{-2.4pt}{\includegraphics[height=12pt]{github.pdf}}\hspace{4pt}GitHub Code}}\hspace{10pt}%
\href{\DataURL}{\action{148}{peach}{\raisebox{-2.55pt}{\includegraphics[height=13pt]{huggingface.png}}\hspace{4pt}Hugging Face Dataset}}\hspace{10pt}%
\href{\ProjectURL}{\action{108}{pale}{\raisebox{-2pt}{\includegraphics[height=12pt]{seci.png}}\hspace{4pt}Project Page}}%
\par\vspace{15pt}
\noindent\makebox[\linewidth][l]{\color{sky}\rule{36pt}{1.4pt}\color{peach}\rule{15pt}{1.4pt}%
  \color{linegray}\rule{\dimexpr\linewidth-51pt}{.6pt}}\par
\vspace{8pt}
\raggedright{\seciBlack\fontsize{15}{17}\selectfont Abstract\par}
\endgroup
\vspace{2pt}
{\fontsize{11}{14.1}\selectfont\noindent\seciAbstract\par}
\vspace{8pt}
\noindent{\sffamily\fontsize{9.15}{11.5}\selectfont\color{muted}%
  \makebox[\linewidth][s]{{\color{blueink}\seciBlack Keywords}\hspace{7pt}%
  Brain decoding\hfill\textbullet\hfill Video reconstruction\hfill\textbullet\hfill
  Social event fidelity\hfill\textbullet\hfill Temporal event graphs\hfill\textbullet\hfill Benchmark}\par}
\clearpage
\fi
\Needspace{90pt}
\section{Introduction}
\label{sec:introduction}
\begin{figure}[!htbp]
    \centering
    \includegraphics[width=\textwidth]{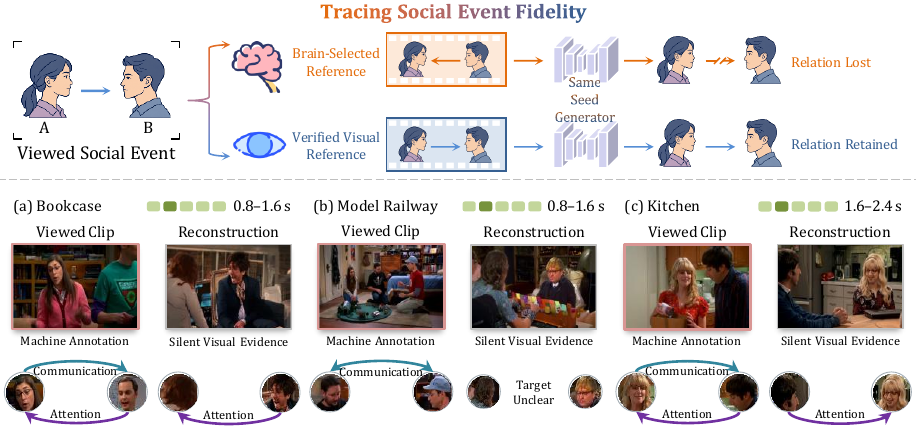}
\caption{\textbf{Tracing social event fidelity in brain-conditioned video reconstruction.} 
Top: schematic comparison of brain-selected and visually verified references under a fixed generator and sampling seed. 
Bottom: representative source and reconstructed scenes with machine-annotated source relations and visually observable interactions in silent reconstructions.}
    \label{fig:seci-motivation}
\end{figure}
By mapping brain activity to visual features, neural decoders can guide diffusion models in reconstructing still images from electroencephalography (EEG) \citep{li2024eegvisual} or functional magnetic resonance imaging (fMRI) \citep{takagi2023highresolution,scotti2024mindeye2}. Recent work extends reconstruction to video, where the decoder must also recover the motion of people and objects \citep{liu2025eegmirror,huang2026need,huang2025mindev,yeung2025reanimating,yang2026semvideo}. In a conversation, the same head turn can have different meanings depending on who is speaking and whom the listener faces. Studies of movie viewing have linked patterns of neural activity to the social content of a scene \citep{leemasson2024multidimensional}. The synchronized EEG and fMRI recordings in CineBrain \citep{gao2026cinebrain} let us test whether a decoder can distinguish the interaction a viewer saw from other plausible interactions in the same setting.

A brief shift of gaze can change the apparent addressee of a remark while affecting only a small region of a few frames. Measures of visual similarity, semantic alignment, and motion quality \citep{radford2021clip,huang2024vbench} do not establish whether a reconstruction preserves that glance. Benchmarks for compositional video generation and social reasoning \citep{sun2025t2vcompbench,peng2026svbench} assess relations more directly. In brain-conditioned video, a correct prediction may still reflect the frequency of an interaction in the training data. To test whether the viewer's response helps identify who looked at whom, we keep the two candidate directions fixed and exchange recordings between clips from the same viewer and episode. We measure how often the decoder changes its choice and whether the matched recording improves accuracy.

These comparisons require a reference that specifies who interacted with whom and when. Gaze and head orientation help identify the apparent recipient of attention \citep{tafasca2023childplay}, while speech and facial expressions provide complementary cues \citep{lee2024social,fang2025emoe}. Even when both actors are identifiable, the direction of a look can be difficult to verify. In the bookcase scene in Fig.~\ref{fig:seci-motivation}a, the machine annotation indicates that the man in green looks at the woman, yet his eyes are outside the frame for much of that interval. The reconstruction itself can also obscure the recipient of attention, as in the model railway example in Fig.~\ref{fig:seci-motivation}b.

We introduce Social, Emotional, and Cognitive Interactions (SECI), a benchmark that augments 8,100 four-second CineBrain clips with actor-centered temporal event graphs. Drawing on visual scene graph research \citep{yang2023pvsg,li2024pixelstographs,wang2024oed,im2024egtr,zhang2024hiker}, we use Qwen2.5-Omni-7B \citep{xu2025qwenomni} to annotate speech, affect, and directed interactions in five consecutive 0.8-second bins per clip. Cognition here refers to overt social attention among the actors on screen. Each relation records its source, recipient, type, time span, and supporting evidence. Independent annotations from two readers on 245 clips let us assess agreement on the interacting pair, the timing of the interaction, and its direction. We link the graphs to 32,400 participant--clip observations before modality filtering, using the same reference for all viewers of a clip. Swapping the source and recipient reverses the interaction while keeping the actors, relation type, and interval fixed.

We develop NeuroSECI to predict these graphs from EEG, fMRI, or both. Separate actor and time queries draw on a shared Transformer encoding of the recordings. The decoder combines their outputs to predict each actor's presence and affect in each time bin. For each ordered pair, it estimates whether the actors interact and, if so, the probability of each relation type. Distinct projections for the source and recipient give separate scores to ``A looks at B'' and ``B looks at A.'' Averaging the scores for each direction over the annotated interval lets us evaluate the decoder's choice before generating any frames.

On held-out episodes, we evaluate five graph decoders, including a controlled refit of NeuroSECI, using EEG, fMRI, or both. Across 497 choices between opposite directions of communication or attention, a baseline using only training-set frequencies achieved 77.46\% accuracy against the machine annotations. Exchanging recordings changed some choices, but none of the five joint EEG--fMRI decoders showed a clear accuracy advantage for matched recordings. We also evaluate graph-conditioned generation and controlled spatial reconstruction with CogVideoX \citep{yang2024cogvideox}. In the latter, we trace a designated look through retrieval and synthesis. For each of 21 targets, we use either the viewer's brain recording or the source footage to select a training clip as visual input, keeping the generator and sampling seed fixed. Two blinded readers jointly confirmed the original actors and gaze direction in nine reconstructions with visually selected inputs and in none with brain-selected inputs. For 11 targets, both readers confirmed the look in the source and the visually selected input. They confirmed it in only eight of the corresponding outputs.

\Needspace{105pt}
\noindent\textbf{Our contributions are as follows.}\par
\begin{itemize}[before={\fontsize{10.8}{12.6}\selectfont},partopsep=0pt,itemsep=2.2pt]
    \item \textbf{Actor-centered social event benchmark.}
    We introduce SECI, a structured benchmark linking
    temporal event graphs for 8,100 video clips to
    32,400 participant--clip observations. By explicitly
    representing actors, affect, speech, and directed
    interactions, SECI enables social event evaluation
    beyond conventional visual similarity. Independent
    annotations and focused human reviews characterize
    agreement on actor identity, event timing, and
    interaction direction.

    \item \textbf{Stimulus-specific neural decoding evaluation.}
    We develop NeuroSECI for multimodal neural event
    graph prediction and systematically compare five
    decoders on held-out episodes. Recording exchanges
    and paired machine and human references distinguish
    stimulus-specific neural information from training
    priors and sensitivity to the scoring reference,
    providing a more informative assessment of social
    event decoding.

    \item \textbf{Stage-wise diagnosis of reconstruction fidelity.}
    We establish a controlled evaluation protocol that
    traces actor-specific gaze through visual retrieval
    and video synthesis. By fixing the generator and
    sampling seed and employing blinded human evaluation,
    we distinguish errors introduced during neural
    retrieval from those arising during synthesis,
    enabling stage-wise assessment of social event
    fidelity in brain-conditioned video reconstruction.
\end{itemize}
\Needspace{90pt}
\section{Related Work}
\label{sec:related_work}

\subsection{Neural Decoding and Visual Reconstruction}

Naturalistic neuroimaging provides complementary perspectives on dynamic sensory and social experiences. The BOLD Moments and EEG Moments datasets characterize spatial and temporal neural responses to shared video stimuli \citep{lahner2024boldmoments,gifford2026emd}, while affective datasets investigate dynamic facial expressions and film-evoked emotions \citep{chen2024nfed,morgenroth2025emofilm}. Simultaneous EEG--fMRI recordings and multimodal encoding benchmarks support the study of audiovisual event processing and generalization across naturalistic stimuli \citep{telesford2023eegfmri,hu2025audiovisual,gifford2025algonauts}. Related studies examine neural representations of social interactions, communication, and mentalization during movie viewing \citep{leemasson2021social,leemasson2024multidimensional}.

Diffusion-based approaches reconstruct images from fMRI through visual latents and semantic embeddings \citep{chen2023mindvis,takagi2023highresolution,ozcelik2023braindiffuser,scotti2023mindeye}, with subsequent advances in cross-subject generalization, data efficiency, and neural representation learning \citep{wang2024mindbridge,quan2024psychometry,scotti2024mindeye2,gu2024surface,xia2024dream,chen2024mindartist}. Video reconstruction extends these efforts to scene dynamics and motion \citep{chen2023mindvideo,sun2024neurocine,lu2024mindanimator,gong2024neuroclips}, incorporating cortical organization, dynamic neural representations, and hierarchical semantic guidance \citep{wang2025neurons,yeung2025reanimating,yang2026semvideo,wei2026cineneuron}. EEG-based approaches further explore guided diffusion, montage-agnostic representations, and generalizable neural decoding \citep{li2024eegvisual,liu2025eegmirror,huang2025mindev,huang2026need}. Building on CineBrain \citep{gao2026cinebrain}, SECI introduces shared temporal event references for evaluating stimulus-specific neural decoding and actor-specific reconstruction fidelity.

\subsection{Social and Affective Video Understanding}

Multimodal emotion recognition integrates facial expressions, speech, and dialogue \citep{waligora2024jmt,savchenko2024emotieffnet,cheng2024emotionllama,guerdelli2025emotion,fang2025emoe}, while emotion cause analysis associates affective responses with contextual events \citep{wang2024semeval,hu2024unimeec,zhang2025ecerc}. Understanding multi-person interactions requires identifying actors and their roles \citep{lee2024social}. Action Genome, VidSitu, and AGQA represent actions, participant roles, and temporal relations \citep{ji2020actiongenome,sadhu2021vidsitu,grunde2021agqa}. Recent scene graph approaches extend structured visual understanding through open-vocabulary prediction, dynamic relation modeling, and robust entity--predicate association \citep{yang2023pvsg,nag2023unbiased,wang2024oed,li2024pixelstographs,im2024egtr,zhang2024hiker,peddi2025impartial,wang2025arn,nguyen2025hyperglm}. SECI integrates these perspectives into actor-centered temporal event graphs, associating affective cues with individuals and directed interactions with ordered actor pairs.

\subsection{Structured Video Generation and Evaluation}

Diffusion- and flow-based models advance video synthesis through improved visual and motion modeling \citep{ho2022videodiffusion,blattmann2023stablevideo,chen2024gentron,yang2024cogvideox,polyak2024moviegen,chen2025goku}, alongside advances in data curation, model scaling, and human feedback \citep{wang2024textfree,chen2024videocrafter2,yuan2024instructvideo,kong2024hunyuan,wanteam2025wan}. Structured conditioning enables explicit control over actors, objects, and their interactions \citep{cong2023ssgvs,liu2025hoigen,wang2025multihuman}. Video evaluation has expanded from distributional similarity and image--text alignment \citep{unterthiner2018fvd,radford2021clip} to motion quality, semantic consistency, and human-aligned assessment \citep{huang2024vbench,liu2024evalcrafter,he2024videoscore,han2025videobench,zhang2025qbench}. Compositional benchmarks additionally examine attribute binding, spatial relations, and social reasoning \citep{li2024genaibench,sun2025t2vcompbench,peng2026svbench}. SECI extends structured video evaluation to brain-conditioned reconstruction through stimulus-matched recording controls and stage-wise assessment of actor-specific interaction fidelity.

\Needspace{90pt}
\section{SECI Benchmark and Method}
\label{sec:method}

\begin{figure}[!htbp]
\centering
\includegraphics[width=\linewidth, height=.84\textheight, keepaspectratio]{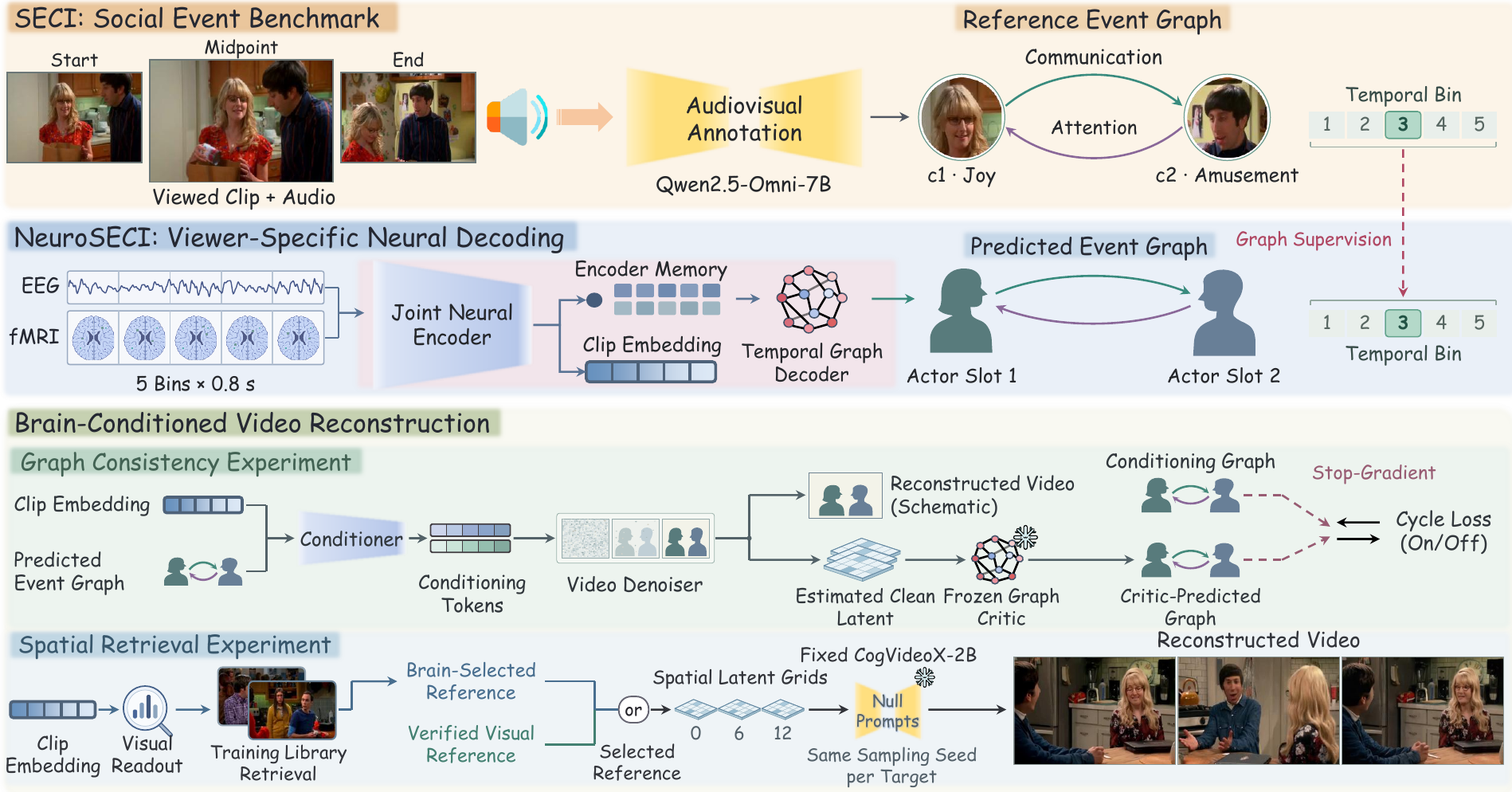}
\caption{\textbf{Overview of SECI and NeuroSECI.} A shared stimulus graph supervises viewer-specific neural predictions (dashed arrow). Graph-conditioned generation uses the predicted graph and clip embedding; spatial reconstruction uses retrieved visual inputs with a fixed generator.}
\label{fig:seci-pipeline}
\end{figure}

SECI links stimulus-level event graphs to viewer-specific neural observations. NeuroSECI predicts these graphs and supports two distinct reconstruction pathways: graph-conditioned generation and fixed-generator spatial reconstruction (Fig.~\ref{fig:seci-pipeline}).

\subsection{Problem Formulation}
SECI extends $N=8{,}100$ four-second CineBrain stimulus clips, linked to 32,400 participant--clip observations before modality filtering. Let $v_n$ denote a stimulus and $\mathcal G_n$ its shared reference graph. Each clip comprises $T=5$ bins of duration $\Delta=0.8$~s:
\begin{equation}
    I_t=[(t-1)\Delta,t\Delta),\qquad t=1,\ldots,T.
    \label{eq:seci-bins}
\end{equation}
For paired EEG and fMRI observations $X_{np}=(X^{\mathrm{eeg}}_{np},X^{\mathrm{fmri}}_{np})$ from viewer $p$, NeuroSECI predicts a soft graph and a unit-length clip embedding:
\begin{equation}
    (\widehat{\mathcal G}_{np},z_{np})=F_\theta(X_{np}),
    \qquad z_{np}\in\mathbb R^{384}.
    \label{eq:seci-neural-task}
\end{equation}
All viewers share $\mathcal G_n$; affect and attention refer to the depicted actors.

\Needspace{86pt}
\subsection{SECI Benchmark Construction}
\label{sec:seci-representation}

\subsubsection{Dataset and Annotation Protocol}

SECI covers 30 episodes from CineBrain seasons 7, 9, and 11, with 270 stimulus clips per episode. We annotate audiovisual evidence in five temporal bins using Qwen2.5-Omni-7B and a shared codebook. A separate Qwen2.5-Omni-3B pass provides parseable descriptions for 8,094 clips.

\begin{figure}[!htbp]
\centering
\includegraphics[width=\linewidth, height=.84\textheight, keepaspectratio]{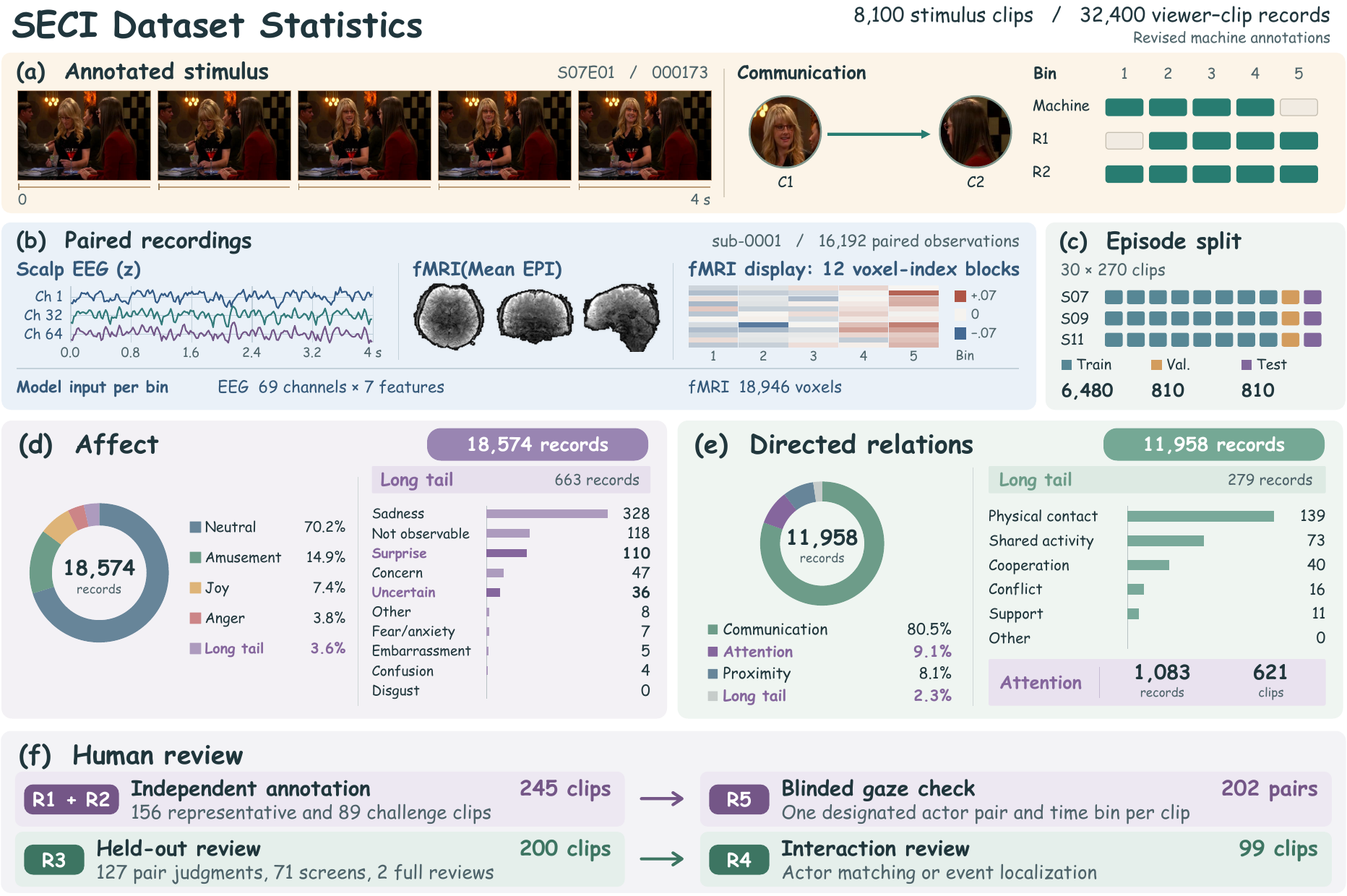}
\caption{\textbf{SECI dataset overview.}
(a) Machine and human annotations of a stimulus.
(b) Paired recordings and model inputs. The mean EPI image comes from the same run. Voxel-index blocks are used for display.
(c) Episode-level splits.
(d,e) Revised machine affect and directed relation distributions.
(f) R5 checked gaze in the sample annotated by R1 and R2. R4 followed up on the held-out clips reviewed by R3. The two samples share 28 clips.}
\label{fig:dataset-overview}
\end{figure}

We validate temporal bounds, actor references, and label vocabularies using zero-based half-open bin intervals (e.g., $[2,4)$ covers bins 3--4). The machine reference contains 8,100 event graphs, 18,191 actor records, 18,574 affect records, 11,958 relation records (including 1,083 attention edges across 621 clips), and 10,201 speech segments. Fig.~\ref{fig:dataset-overview} shows the linked modalities, episode splits, revised machine label distributions, and the samples used for human annotation and review.

\subsubsection{Actor-Centered Temporal Event Graphs}

The event-bearing fields are
\begin{equation}
    \operatorname{events}(\mathcal G_n)
       =(\mathcal V_n,\mathcal A_n,\mathcal R_n,\mathcal S_n),
    \label{eq:seci-event-graph}
\end{equation}
where $\mathcal V_n$, $\mathcal A_n$, $\mathcal R_n$, and $\mathcal S_n$ contain clip-local actors, affect, directed relations, and speech, respectively. Affect records specify actor, span, one of 14 labels, evidence, and optional integer intensity (0--5). The revised vocabulary distinguishes ambiguous visible affect from insufficient evidence. Relations specify source, recipient, span, type, and evidence. The nine types are attention, communication, physical contact, support, conflict, cooperation, proximity, shared activity, and other. We operationalize cognition as overt social attention, using gaze and head or body orientation to identify apparent recipients. Speech may retain speaker, language, and transcript; the graph also retains scene, confidence, and uncertainty fields.

\subsubsection{Structured Supervision Targets}

\begin{figure}[!htbp]
\centering
\includegraphics[width=\linewidth]{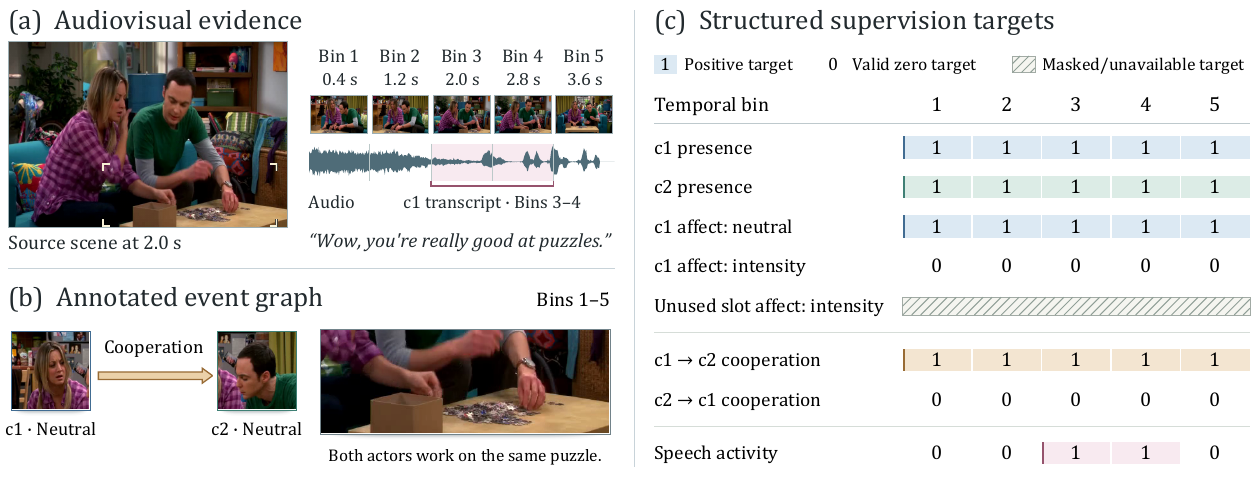}
\caption{\textbf{From audiovisual evidence to structured supervision targets.}
(a) Sampled frames, audio waveform, and annotated speech.
(b) Actor-centered event graph with affect labels, a directed relation, and supporting visual evidence.
(c) Selected supervision targets across five temporal bins.}
\label{fig:seci-event-graph}
\end{figure}

Actors are assigned in annotation order to $M=6$ slots, covering the entire release. Let $y^c$ be actor count, $y^p_{it}$ actor presence, and $y^s_t$ speech activity. Multi-label affect and relation targets are $y^a_{it}\in\{0,1\}^{14}$ and $y^r_{ijt}\in\{0,1\}^{9}$ ($i\ne j$), with $y^e_{ijt}=\mathbf{1}_{\{\sum_k y^r_{ijt,k}>0\}}$ indicating edge presence. The structured target is
\begin{equation}
\iflatexml
    Y_n=\big(y^c,\{y^p_{it},y^a_{it},y^I_{it}\}_{i,t},\{y^e_{ijt},y^r_{ijt}\}_{i\ne j,t},\{y^s_t\}_t\big).
\else
\begin{split}
    Y_n=\big(&y^c,\{y^p_{it},y^a_{it},y^I_{it}\}_{i,t},\\
             &\{y^e_{ijt},y^r_{ijt}\}_{i\ne j,t},\{y^s_t\}_t\big).
\end{split}
\fi
    \label{eq:seci-targets}
\end{equation}
For the set $\mathcal I_{it}$ of recorded intensity values, we retain the maximum and mask missing entries:
\begin{equation}
    m^I_{it}=\mathbf{1}_{\{\mathcal I_{it}\ne\varnothing\}},\quad
    y^I_{it}=\max\mathcal I_{it}\ \text{if }m^I_{it}=1.
    \label{eq:seci-intensity}
\end{equation}
A recorded zero remains valid; missing intensity, including that of empty slots, is masked (Fig.~\ref{fig:seci-event-graph}).

\subsubsection{Human Review on Held-Out Episodes}
\label{sec:hv-subset}
Machine-generated event graphs cover all 8,100 clips. R1 and R2 provided complete independent annotations for 245 shared clips. For focused review, we sampled 200 of the 810 held-out clips using the revised machine labels. The sample comprised 50 clips with attention, 110 with communication but no attention, and 40 with neither. R3 reviewed directed interactions in this sample, and R4 checked actor identities or localized interactions in 99 of the clips (Section~\ref{sec:hv-protocol}). Separately, R5 conducted a blinded gaze audit for one designated actor pair and time bin in 202 of the 245 jointly annotated clips.

\Needspace{86pt}
\subsection{NeuroSECI: Neural Event Graph Prediction}

\subsubsection{Multimodal Neural Encoding}
\label{sec:neuroseci-encoder}

For each EEG recording row and temporal bin, we compute the mean, standard deviation, and five log-spectral features $\log(1+P)$, with $P$ the mean squared Fourier magnitude in bands bounded by $\{1,4,8,13,30,80\}$~Hz. The standard input uses the first 69 recording rows (64 scalp channels), giving $X^{\mathrm{eeg}}\in\mathbb R^{5\times483}$; the scalp-only control zeros the five additional positions per statistic. The released fMRI vectors give $X^{\mathrm{fmri}}\in\mathbb R^{5\times18{,}946}$. Features are standardized using participant-specific training statistics.

Each modality $m\in\{\mathrm{eeg},\mathrm{fmri}\}$ is projected to $d=384$ dimensions:
\begin{equation}
    P_m(x)=\operatorname{GELU}\!\left(W_m
    \operatorname{LN}(x)+b_m\right).
    \label{eq:seci-projection}
\end{equation}
Modality and position embeddings form the tokens
\begin{equation}
    e_{mt}=P_m(x_{mt})+\mu_m+\pi_{mt},
    \label{eq:seci-token}
\end{equation}
where $\mu_m$ and $\pi_{mt}$ are modality and position embeddings. The learned clip token $e_c$ includes its type and position embeddings. The encoder computes
\begin{equation}
\begin{split}
    H &= \operatorname{Enc}_{\theta}
    ([e_c;e_{\mathrm{eeg},1:T};e_{\mathrm{fmri},1:T}]),\\
    H&=[h_c;H_{\mathrm{eeg}};H_{\mathrm{fmri}}]
      \in\mathbb{R}^{11\times384}.
\end{split}
    \label{eq:seci-memory}
\end{equation}
The encoder uses three transformer layers with eight heads each. Training drops entire modality blocks while retaining at least one. The decoders read $H$; the clip state $h_c$ supplies two normalized projections:
\begin{equation}
\begin{aligned}
    z_{np} &= \operatorname{norm}(W_z h_c+b_z)\in\mathbb R^{384},\\
    \widehat d_{np} &= \operatorname{norm}(W_d h_c+b_d)\in\mathbb R^{512},
\end{aligned}
    \label{eq:seci-clip-projections}
\end{equation}
where $\operatorname{norm}$ is $\ell_2$ normalization. The neural embedding $z_{np}$ supports cross-viewer alignment and generation; $\widehat d_{np}$ supports graph-description retrieval. The pooled fMRI variant uses two tokens: temporal mean and standard deviation.

Frozen CBraMod, EEGPT, and LaBraM provide 200-, 2,048-, and 400-dimensional clip embeddings, respectively, projected as EEG tokens. The CBraMod adapter adds a trainable residual mapping.

\subsubsection{Hierarchical Event Graph Decoding}
\label{sec:neuroseci-decoder}

Two separate two-layer decoders process six learned actor queries $Q_a$ and five learned time queries $Q_u$ using the shared memory:
\begin{equation}
    A=D_a(Q_a,H),\qquad U=D_u(Q_u,H),
    \label{eq:seci-queries}
\end{equation}
For $A=\{a_i\}_{i=1}^{M}$ and $U=\{u_t\}_{t=1}^{T}$, the actor--time state is
\begin{equation}
    h_{it}=f_{\theta}(a_i+u_t).
    \label{eq:seci-actor-time}
\end{equation}
Affine heads predict presence, affect, and intensity:
\begin{equation}
\begin{aligned}
    \widehat p_{it}&=\sigma(g_p(h_{it})),\\
    \widehat a_{it}&=\operatorname{softmax}(g_a(h_{it})),\\
    \widehat \iota_{it}&=g_I(h_{it}).
\end{aligned}
    \label{eq:seci-actor-heads}
\end{equation}
Intensity is linear and clipped to $[0,5]$ at evaluation. The clip and time states predict actor count (seven classes) and speech activity:
\begin{equation}
    \widehat c=\operatorname{softmax}(g_c(h_c)),\qquad
    \widehat s_t=\sigma(g_s(u_t)).
    \label{eq:seci-global-heads}
\end{equation}

\begin{figure}[!htbp]
\centering
\includegraphics[width=\linewidth, height=.84\textheight, keepaspectratio]{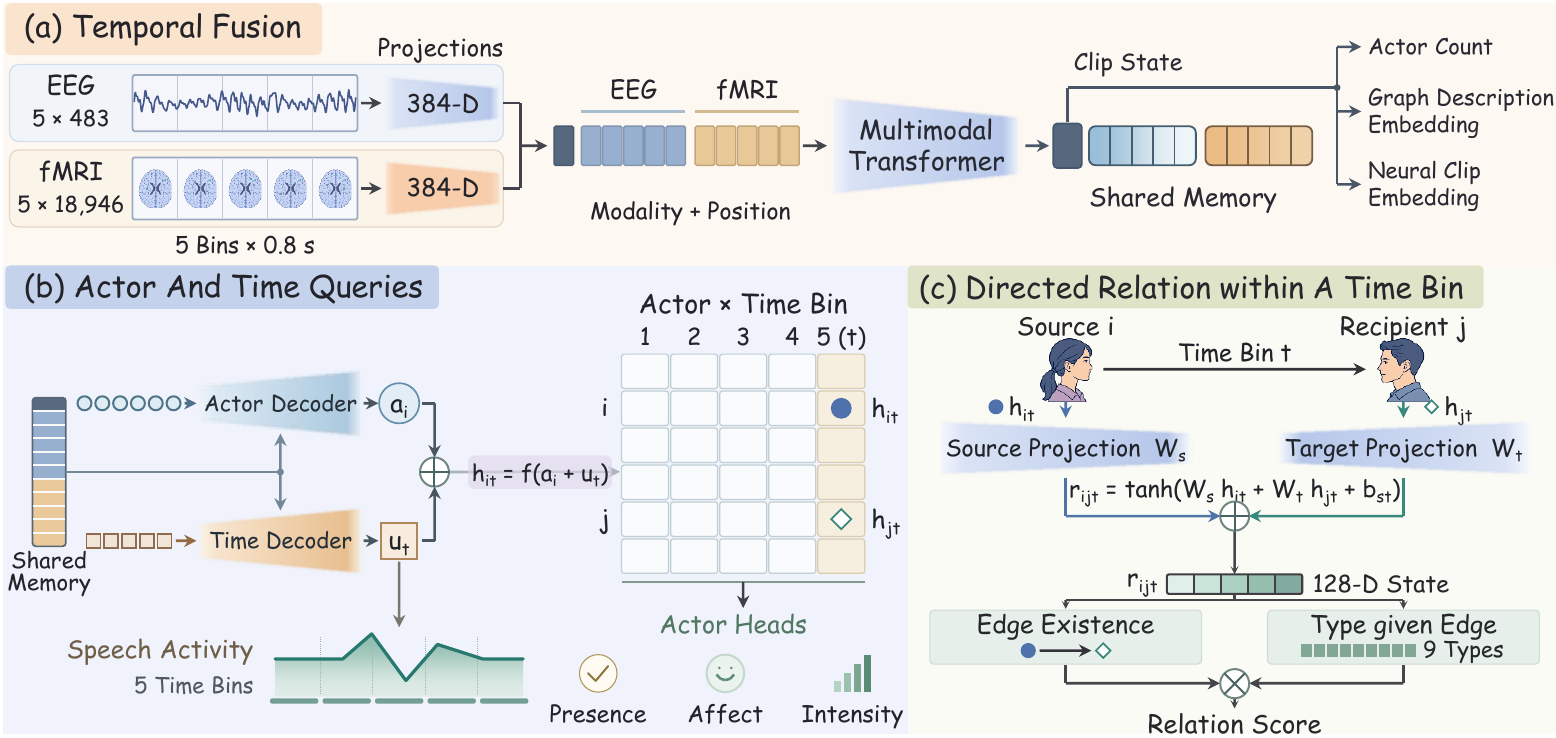}
\caption{\textbf{Hierarchical event graph decoding in NeuroSECI.} (a) Joint encoding of modality and clip tokens. (b) Actor and time queries form states for structured prediction. (c) Source and recipient projections yield a 128-dimensional directed relation state for edge existence and conditional type prediction.}
\label{fig:neuroseci-graph-decoder}
\end{figure}

For $i\ne j$, distinct source and recipient projections define a directed relation state:
\begin{equation}
    r_{ijt}=\tanh\!\left(W_{\mathrm{s}}h_{it}
                 +W_{\mathrm{t}}h_{jt}+b_{\mathrm{st}}\right)
                 \in\mathbb{R}^{128}.
    \label{eq:seci-relation}
\end{equation}
Edge existence and conditional type heads factorize the relation score:
\begin{equation}
\begin{aligned}
    \widehat e_{ijt}&=\sigma(g_e(r_{ijt})),\\
    \widehat \rho_{ijt}&=\operatorname{softmax}(g_r(r_{ijt})),\\
    \widehat p^{(k)}_{ijt}&=\widehat e_{ijt}\,
                            \widehat \rho_{ijt}^{(k)} .
\end{aligned}
    \label{eq:seci-relation-heads}
\end{equation}
A relation is predicted when its type-specific joint score and both actors' presence scores pass their validation thresholds (Fig.~\ref{fig:neuroseci-graph-decoder}).

\subsubsection{Learning Objectives}
\label{sec:seci-learning}

NeuroSECI jointly predicts actor count, presence, affect, intensity, edge existence, relation type and speech. Affect and relation-type losses use smoothed distributions over the annotated labels. Relation type and intensity are supervised only where the corresponding labels are available. Auxiliary losses train separate projections of the clip state for graph-description retrieval and for alignment across viewers of the same stimulus. An input-dependence penalty favors stronger evidence for the observed target with the recording than with zero input. The full objective is
\begin{equation}
    \mathcal L_{\mathrm{NeuroSECI}}
    =\mathcal L_{\mathrm{graph}}+\mathcal L_{\mathrm{desc}}
     +0.15\mathcal L_{\mathrm{view}}+0.20\mathcal L_{\mathrm{dep}} .
    \label{eq:seci-total}
\end{equation}
Appendix~\ref{sec:loss-details} gives the component losses and graph-task weights.

\subsection{Brain-Conditioned Video Reconstruction}

The two reconstruction pathways serve complementary purposes: graph-conditioned generation evaluates the effect of graph consistency training, while neural-guided spatial reconstruction examines the role of visual input selection under fixed synthesis conditions.

\subsubsection{Graph-Conditioned Video Generation}
\label{sec:seci-graph-generation}

We encode stimulus frames with the CogVideoX VAE, using the scaled posterior mode $Z_0$. The frozen neural predictor supplies the clip embedding and soft graph to a trainable conditioner:
\begin{equation}
    c=C_\psi(z_{np},\widehat{\mathcal G}_{np}).
    \label{eq:seci-condition}
\end{equation}
Conditioning tokens encode clip-level information, actor states, and directed relations. Both backbones use velocity prediction. At diffusion step $\nu$, let $a_\nu=\sqrt{\bar\alpha_\nu}$, $b_\nu=\sqrt{1-\bar\alpha_\nu}$, and $\varepsilon$ be standard Gaussian noise. Then
\begin{equation}
\begin{aligned}
    Z_\nu &= a_\nu Z_0+b_\nu\varepsilon, &
    u_\nu &= a_\nu\varepsilon-b_\nu Z_0,\\
    \widehat u_\nu &= D_\phi(Z_\nu,\nu,c), &
    \widehat Z_0 &= a_\nu Z_\nu-b_\nu\widehat u_\nu .
\end{aligned}
    \label{eq:seci-velocity}
\end{equation}
The diffusion loss is $\mathcal L_{\mathrm{diffusion}}=\operatorname{MSE}(\widehat u_\nu,u_\nu)$.

A graph critic $K_\omega$, pretrained on latents from 6,480 training clips, predicts the seven graph quantities in Eq.~\eqref{eq:seci-targets}. With its weights frozen, the cycle loss is
\begin{equation}
    \mathcal{L}_{\mathrm{cycle}}
    =\mathcal{D}_{\mathrm{graph}}\!
      \left(K_{\omega}(\widehat Z_0),
            \operatorname{sg}(\widehat{\mathcal{G}})\right),
    \label{eq:seci-cycle}
\end{equation}
Here $\mathcal D_{\mathrm{graph}}$ sums seven consistency terms against neural soft targets. Presence probabilities weight affect and normalized intensity, and edge probabilities weight conditional relation type over distinct ordered pairs. The video objective is
\begin{equation}
    \mathcal L_{\mathrm{video}}=\mathcal L_{\mathrm{diffusion}}
      +\lambda\mathcal L_{\mathrm{cycle}}.
    \label{eq:seci-video-loss}
\end{equation}
We compare $\lambda\in\{0,0.03\}$. Gradients pass through the frozen critic to the conditioner and rank-eight LoRA adapters on joint-attention query, key, value, and output projections; backbone weights remain fixed. Condition dropout learns a null embedding used for spatial reconstruction. Training configurations are given in Section~\ref{sec:seci-recon-protocol}.

\subsubsection{Neural-Guided Spatial Reconstruction}
\label{sec:seci-spatial-generation}

For training clip $j$, we define a normalized DINOv2 descriptor:
\begin{equation}
    \mathbf{v}_j=\operatorname{norm}\!\left(
              \frac{1}{5}\sum_{k=1}^{5}\operatorname{norm}(\Phi(f_{jk}))\right)
              \in\mathbb{R}^{768},
    \label{eq:seci-visual-descriptor}
\end{equation}
Here $\Phi(f_{jk})$ is the DINOv2-base CLS feature at relative frame position 0, 25, 50, 75, or 100\%. A fine-tuned copy of the neural encoder and linear head produce a normalized visual query from $z^{\mathrm{vis}}_{np}$:

\begin{equation}
    q_{np}=\operatorname{norm}(W_vz^{\mathrm{vis}}_{np}+b_v).
    \label{eq:seci-readout}
\end{equation}
The readout minimizes cosine distance to the viewed training clip, within-batch contrastive loss with same-clip positives, and frozen graph-teacher distillation:
\begin{equation}
    \mathcal{L}_{\mathrm{readout}}
      =\mathcal{L}_{\mathrm{visual}}
       +0.5\mathcal{L}_{\mathrm{contrast}}
       +0.1\mathcal{L}_{\mathrm{distill}}.
    \label{eq:seci-readout-loss}
\end{equation}

Distillation averages six terms: KL divergence for count, affect, and conditional type, and squared probability differences for presence, edge existence, and speech.

To penalize frequently retrieved clips, let $\mathcal T_{10}(j,p)$ be the ten calibration queries of viewer $p$ most similar to clip $j$. We define
\begin{equation}
    b_{jp}=\frac{1}{10}
      \sum_{q\in\mathcal{T}_{10}(j,p)}q^{\top}\mathbf{v}_j .
    \label{eq:seci-retrieval-penalty}
\end{equation}
For eligible training library $\mathcal B$, retrieval is
\begin{equation}
    j^{*}(X_{np};\alpha_p)
       =\arg\max_{j\in\mathcal{B}}
          \left(q_{np}^{\top}\mathbf{v}_j-\alpha_p b_{jp}\right).
    \label{eq:seci-retrieval}
\end{equation}
The original rule uses $\alpha_p=0$; the adjusted rule calibrates a positive coefficient per viewer. The latter supplies the rendered held-out test videos; a role-based ridge readout is evaluated separately by candidate rank (Section~\ref{sec:look-protocol}).

\begin{figure}[!htbp]
\centering
\includegraphics[width=\linewidth, height=.84\textheight, keepaspectratio]{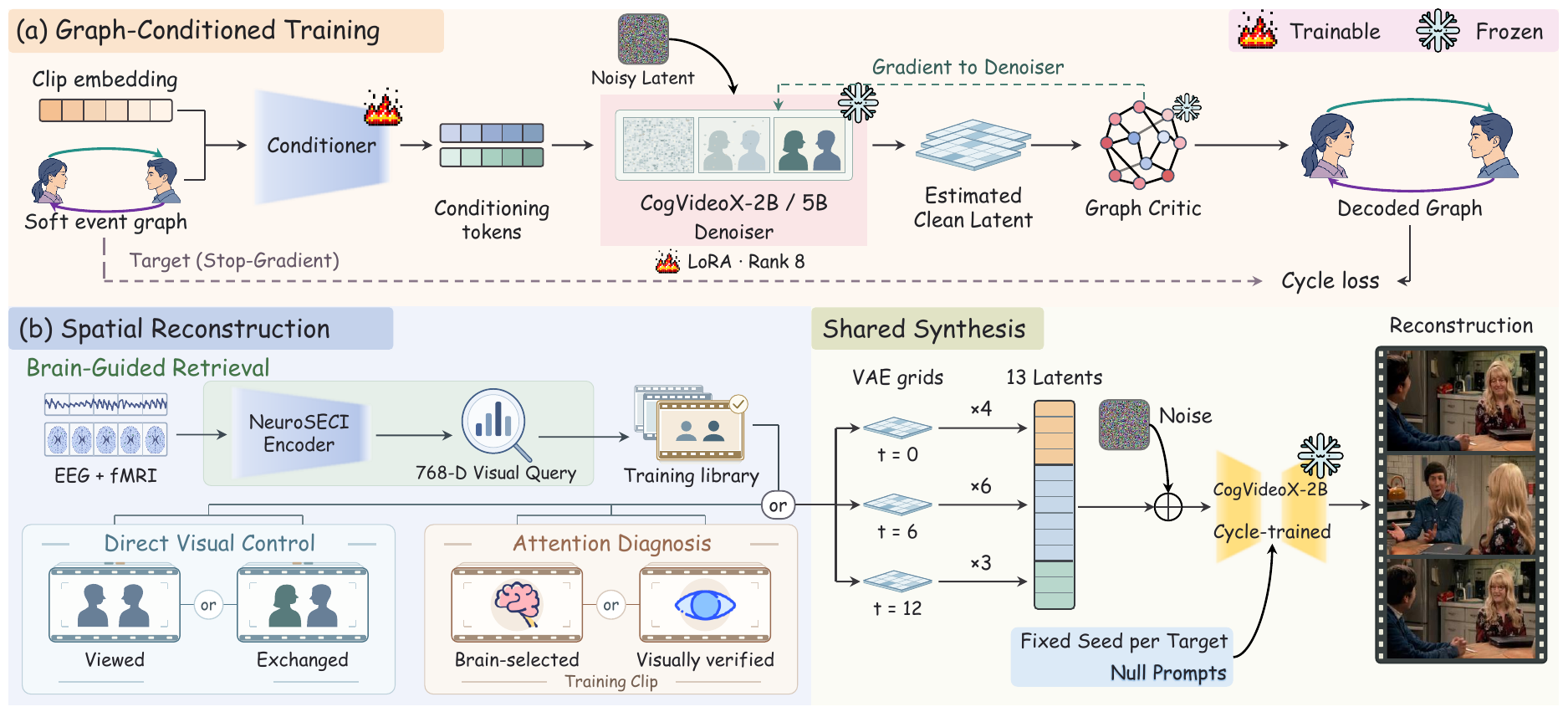}
\caption{\textbf{Graph-conditioned training and controlled spatial reconstruction.}
(a) Graph consistency training with a frozen critic and detached neural targets.
(b) Spatial reconstruction from retrieved or directly supplied visual inputs using a fixed CogVideoX-2B, null prompts, and a fixed seed per target. Model-assisted screening selected the visual examples.}
\label{fig:neuroseci-recon-paths}
\end{figure}

From a selected clip we extract CogVideoX spatial grids $G_0^{(j)},G_6^{(j)},G_{12}^{(j)}$ at latent indices 0, 6, and 12:
\begin{equation}
    Z_{\mathrm{sp}}^{(j)}=
        [\operatorname{rep}_4(G_0^{(j)});
         \operatorname{rep}_6(G_6^{(j)});
         \operatorname{rep}_3(G_{12}^{(j)})],
    \label{eq:seci-spatial-latent}
\end{equation}
where $\operatorname{rep}_k$ repeats a grid across $k$ positions, yielding 13 latent positions. The fixed cycle-trained CogVideoX-2B denoises this noised initialization with learned null embeddings for both prompts:
\begin{equation}
    \widehat v_{n\leftarrow j}
       =R_{\phi^*}(Z_{\mathrm{sp}}^{(j)};\xi_n,c_{\varnothing}),
    \label{eq:seci-spatial-output}
\end{equation}
Here $\xi_n$ is the fixed within-target seed and $c_{\varnothing}$ is null conditioning. Matched and exchanged recordings vary the selected donor; direct visual controls specify the donor independently (Fig.~\ref{fig:neuroseci-recon-paths}).

\Needspace{90pt}
\section{Experimental Protocols}
\label{sec:experiments}

We evaluate annotation reliability, stimulus-specific decoding, and actor-specific reconstruction fidelity. Model selection and calibration use only training and validation data. Supplementary tables and figures carry an S prefix and appear in the appendices.

\subsection{Dataset Splits and Implementation Details}
\label{sec:seci-implementation}

Episodes 1--8, 9, and 10 of each season form the training, validation, and test sets, respectively (Fig.~\ref{fig:dataset-overview}c). All viewers share the stimulus split. We align recordings by participant, acquisition run, episode, and clip position, pairing EEG and fMRI by participant and stimulus. Eligibility follows the released modality manifests and requires all five bins. Paired testing covers unseen episodes from three training participants. Table~\ref{tab:method-data} in Appendix~\ref{sec:dataset-statistics} reports the detailed stimulus, recording, and annotation counts.

We train the original temporal fusion model with AdamW, balanced group sampling and modality dropout. We select its checkpoint on validation data using
\begin{equation}
    S_{\mathrm{val}}=
    0.4F^{a}_{\mathrm{macro}}+0.4F^{r}_{\mathrm{macro}}+0.2F^{e}_{1},
    \label{eq:seci-val-score}
\end{equation}
where the terms are top-one affect and relation-type macro F1 over supported classes, and edge-existence F1 on co-present ordered pairs. We then select thresholds by validation F1. Engineered EEG-only checkpoints minimize validation loss. Appendix~\ref{sec:fit-details} gives the hyperparameters and settings for the channel controls and component ablations.

\Needspace{86pt}
\subsection{Annotation Reliability and Reference Validation}
\label{sec:seci-annotation-eval}

\subsubsection{Independent Human Annotation}
R1 and R2 were each assigned 600 clips, including 400 representative and 200 challenge clips. They independently annotated a common set of 200 representative and 100 challenge clips. Each reader's remaining 200 representative and 100 challenge clips were assigned only to that reader. The 1,200 assignments covered 900 distinct clips, of which 600 were representative and 300 were challenge clips. Of the 90 distinct test clips in this sample, 29 were assigned to both readers. Representative clips were stratified by season, split, visible person count, speech and parsing status. Challenge sampling favored multi-actor scenes or uncertain descriptions. Both readers returned all assigned clips and used the same codebook without seeing the machine labels or sampling groups. Schema validation repairs unambiguous formatting errors using R2's clarification of time units and missing fields, converts seconds only when both endpoints align with the 0.8-second grid, and excludes incomplete records, unresolved conflicts, invalid labels, or invalid spans.

After validation, R1 and R2 retained 593 and 470 complete records, respectively, with complete records from both readers for 245 of the 300 shared clips (156 representative and 89 challenge). We score actor counts, event presence and label sets independently of each reader's actor numbering. For directed attention, we use the frozen correspondence between the readers' actor identifiers (Appendix~\ref{sec:updated-controls}). We compare unordered pairs first within a clip and then within a bin. We next compare ordered pairs within a bin, scoring both the mapped decisions and all decisions. In the strict score, an event with an unmapped endpoint contributes to its reader's positive count. Direction agreement is the fraction of identical choices among shared pair--bins with one direction from each reader. For each stratum, we obtain 95\% percentile intervals from 20,000 bootstrap samples of whole clips, keeping both annotations and all five bins together. These intervals describe variation across the sampled clips for the two readers.

For a separate blinded gaze check, we selected one 0.8-second bin per jointly annotated clip. We used source frames to identify a pair, prioritizing visibility, and fixed the actors and bin before collecting answers. The fifth reader (R5) watched the clip with the target bin highlighted and the actors identified as A and B. The response options were A looking at B, B looking at A, both directions during the bin, neither direction, and insufficient evidence. R5 saw no earlier judgments or model outputs. The research team used appearance to link the displayed actors to each original reader's identifiers before scoring. An earlier annotation with neither direction recorded is kept separate from an explicit judgment of no gaze.

\subsubsection{Reference Normalization and Rare-Affect Audit}
\label{sec:affect-audit-method}
Normalization clears the placeholder ``not\_observable'' from 7,973 clip-level uncertainty lists; 127 are already empty. Separately, 104 actor-level affect records in 77 clips labelled \emph{uncertain} cite generic missing evidence; the revised reference assigns \emph{not observable} with low confidence. Primary graph benchmarks retain the original reference; revision effects are evaluated using identical frozen predictions.

A model-assisted audit of 421 clips covers machine-labelled examples, high-scoring alarms, and visually selected cases. Surprise requires a new reaction by the same actor; uncertainty requires evidence for at least two plausible affect labels in the bin. Binary comparisons require resolved identity and sufficient evidence; strict comparisons exclude credits and transitions. Class-balanced logistic readouts use full-frame DINOv2, target-face, or fused neural features with training-set standardization and eight whitened principal components. Visual features summarize three frames per bin; neural features average across viewers and readout scores across three frozen seeds. The strict uncertainty fit uses 19 positive and 87 negative clips from 18 training episodes, with a zero decision boundary on selected held-out clips.

\subsubsection{Focused Review of Directed Interactions}
\label{sec:hv-protocol}
R1 and R2 each provided a record for every sampled clip. We retained eligible earlier annotations and collected missing records independently. For each clip we fixed one question from the two records before examining model predictions. When a reader had recorded directed attention or communication between two identifiable actors present in the same bin, R3 reviewed one such pair, relation and 0.8-second bin. R3 saw the footage and the actors' appearance descriptions. The proposed direction and model predictions were hidden. R3 could select either direction, both directions, neither direction, unclear direction, or unidentifiable actors. If neither record yielded an eligible pair, R3 instead screened the full clip for any clearly directed attention or communication. Two clips with earlier full adjudications were retained separately (Appendix~\ref{sec:hv-provenance}).

R4 reviewed 99 clips selected from the same 200 before the follow-up scores were computed. In 56 clips, R4 used the footage to match two named actors to graph slots, with options for a missing or unclear match. The direction and time bin remained those of the original question. In 43 positive whole-clip screens, R4 selected the earliest bin with a clear interaction, giving attention priority when both relation types were clear in that bin. R4 identified the actors and direction before mapping them to the graph slots. The task displayed no model predictions. We applied the original checkpoints, thresholds, co-presence masks and recording exchanges to each eligible query (Appendix~\ref{sec:r4-followup}).

\Needspace{86pt}
\subsection{Stimulus-Specific Neural Decoding}
\label{sec:seci-stimulus-specific}

\subsubsection{Architecture and Modality Comparison}
\label{sec:bench-protocol}
All five decoders use the same viewer--clip pairs. The episode split contains 6,480 training stimuli. The frozen decoding manifest omits six whose descriptions did not parse in the early 3B annotation pass. These six clips account for eight otherwise eligible viewer--clip pairs, and all six appear in the released event graphs. Among the 6,474 training clips retained, 2,156 contribute one eligible viewer, 2,158 contribute two and 2,160 contribute three, giving 12,952 paired observations. The validation and test splits each contain 810 clips and 1,620 paired observations.

Each of the five bins has 483 EEG features from the 69 released signal rows. A fixed signed hash projection maps all 18,946 fMRI voxels to 483 features per bin. We standardize each modality by viewer, bin and feature using training recordings. The joint condition supplies both feature vectors for each bin.

Logistic regression and a two-layer multilayer perceptron (MLP) read one bin at a time. A temporal convolutional network (TCN) applies two width-three convolutions, and a two-layer Transformer attends across all five bins. The fifth decoder is a NeuroSECI refit with its hierarchical actor and relation decoder. All five use the same supervision for presence, speech, affect, edge existence and relation type. We fit three seeds per architecture and input with AdamW, batch size 256, learning rate $5\times10^{-4}$ and weight decay 0.01. The maximum is 20 epochs with patience five. Equation~\eqref{eq:seci-val-score} selects the checkpoint and the same validation grid sets decision thresholds. Human labels enter only at evaluation. We use the term \emph{controlled refit} for this NeuroSECI configuration. The original NeuroSECI checkpoints retain their full-width fMRI inputs and auxiliary objectives in all earlier graph, human-reference and reconstruction analyses.

\subsubsection{Training-Frequency Baseline and Recording Exchange}
Let $m$ index training observations, $\ell$ index actor slots or ordered actor pairs and bins, and $y_{m\ell k}$ indicate label $k$. A signal-free baseline with validity mask $M_{m\ell}$ estimates
\begin{equation}
    \widehat p_{\ell k}=
    \frac{\sum_m M_{m\ell}y_{m\ell k}}{\sum_m M_{m\ell}},
    \label{eq:seci-prior}
\end{equation}
with zero for empty denominators. The mask selects annotated affect entries or reference co-present ordered distinct pairs (including absent edges). The baseline also predicts count, presence, and speech frequencies, mean annotated intensity, and the normalized mean training description vector. Thresholds and scoring follow the neural protocol.

We circularly shift frozen paired predictions within six viewer--episode sequences of 270 clips, fixing references, checkpoints, and thresholds. Each of 100 draws independently assigns each sequence an offset in $[4,266]$ clips. For higher-is-better score $S$,
\begin{equation}
    \Delta_{\mathrm{match}}(S)=
    S_{\mathrm{id}}-\frac{1}{100}\sum_{b=1}^{100} S_{\pi_b},
    \label{eq:seci-matched-advantage}
\end{equation}
where $S_{\mathrm{id}}$ and $S_{\pi_b}$ are matched and exchanged scores (reverse the sign for errors). Three checkpoints share the draws; results average over seeds (Appendix~\ref{sec:graph-exchange}).

\subsubsection{Controlled Choices Between Social Events}
Using the revised reference, we construct 497 test direction choices by reversing one communication or attention edge per clip (fixed hash), with actors, type, and interval unchanged and no annotated reverse edge in that interval. For source $i$, recipient $j$, type $k$, and bins $\mathcal I$, the score is
\begin{equation}
    s(i,j,k,\mathcal{I})=
    \frac{1}{|\mathcal{I}|}\sum_{t\in\mathcal{I}}
    \widehat e_{ijt}\widehat\rho^{(k)}_{ijt}.
    \label{eq:seci-direction-choice}
\end{equation}
We compare both orders, assign half credit to ties, average accuracy over eligible viewers within clip, and compare matched recordings with all 263 admissible circular shifts. The direction prior counts bin occupancy by ordered actor pair and relation in distinct training clips. We also measure how often an exchange changes the preferred order, counting a change to or from a tie. For both measures we average over shifts within viewer and over viewers within clip before averaging over clips and seeds. A separate timing task edits one bin on 18 clips (Appendix~\ref{sec:benchmark-readouts}).

Hard choices pair visually similar clips from the same minute with equal actor counts and bin-level speech, differing in affect or relation type while holding the other label set fixed. The 21 affect and ten relation pairs yield 62 queries over 60 clips. Neural readouts rank the alternatives. Independently, blinded R1 and R2 view one original clip at a time and choose a description or mark them indistinguishable. Trial and candidate orders are independently randomized; we score agreement with machine keys and three-way agreement after undoing randomization (Appendix~\ref{app:human-blind-final}).

\Needspace{86pt}
\subsection{Controlled Video Reconstruction}
\label{sec:seci-recon-protocol}

\subsubsection{Graph Consistency and Backbone Comparisons}
With corrected intensity inputs, CogVideoX-2B compares $\lambda=0$ and $0.03$ from the same checkpoint for 500 updates at $10^{-4}$. On 32 consecutive S07E10 clips, paired outputs share participant, seed, 50 denoising steps, guidance scale 3, and a zero negative-prompt embedding. The separate backbone study uses earlier intensity inputs, 2,000 updates, and training seed 17; all 27 S07E10 clips with complete 2B/5B $\times$ cycle-on/off outputs (108 videos) are included, matching participant and sampling settings within target. These 27 clips also occur in the 32-clip comparison.

\subsubsection{Spatial Retrieval and Fixed-Generator Controls}
We split validation clips by identifier into calibration and diagnostic sets of 405 each. The visual readout maximizes calibration R@10, breaking ties by R@1. Two-way calibration-half exchange selects participant-specific $\alpha\in\{0.25,0.50,0.75,1.00\}$ by mean retrieved-to-target similarity (Eq.~\eqref{eq:seci-retrieval}); the final penalty uses the full calibration set. The validation retrieval library and target pool require a description, a visible person, and start times in $[6,17)$ minutes, excluding openings, titles, and theme music.

All spatial comparisons use the fixed decoder, null prompts, and within-target seed of Section~\ref{sec:seci-spatial-generation}. Noise strength 0.35 yields 17 denoising steps on a 50-step schedule and 49 output frames ($720\times480$, 12~fps). We compare three spatial input protocols:
\begin{itemize}
    \item \textit{Validation recording exchange.} Eight diagnostic clips per participant (excluding visual controls) yield 24 targets in twelve within-viewer, within-episode pairs. Matched/exchanged recordings crossed with original/adjusted retrieval give four outputs per target, ranked against all 24 sources by DINOv2 similarity.
    \item \textit{Direct visual control.} Eight separate validation targets receive spatial grids from the viewed clip or the next clip in a fixed circular ordering.
    \item \textit{Held-out attention diagnosis.} Matched/exchanged retrieval and visually selected inputs are compared on separate test targets (Section~\ref{sec:look-protocol}).
\end{itemize}

Fig.~\ref{fig:seci-motivation} uses cycle-on/off 5B outputs in (a,b) and adjusted 2B spatial retrieval in (c). Source relations are from the released graph in the displayed bin; reconstruction arrows require an identifiable recipient from head orientation or gestures across three frames. Portraits identify actors within each video; the cropped bookcase actor uses a portrait from later in the same source clip.

\Needspace{86pt}
\subsection{Actor-Specific Gaze Preservation}
\label{sec:look-protocol}

\subsubsection{Locked Source Events and Visual Intervention}
After auditing existing reconstructions (Appendix~\ref{sec:attention-target-audit}), we select 24 previously unreconstructed test clips (eight per episode) with two identifiable people in an uninterrupted shot. Two masked model-assisted readings must confirm the same directed look in at least two of three frames at 15\%, 50\%, and 85\% of a bin. One event $(i_n,j_n,t_n)$ is locked per clip before generation; exchange pairs share viewer and episode.

The adjusted visual rule and a ridge readout of time-resolved appearance and attention-role descriptions from frozen neural features rank all 3,949 eligible training clips from the recording alone. The ridge readout is assessed by rank; rendered matched/exchanged videos use adjusted retrieval. Searching the same library using source footage, two masked model-assisted readings identify a candidate with both source actors and the designated direction in the same bin for 21 targets. Candidates are fixed before inspecting neural ranks. Their spatial grids replace brain-selected grids under identical decoder, prompts, and seeds; outputs follow the same three-frame criterion (Appendix~\ref{app:verified-donors}).

\subsubsection{Blinded Human Evaluation}
R1 and R2 each lock a source judgment before comparing anonymized videos. Judgments are checked against source backups, retaining the prespecified direction as the scoring key. Identical material is shown once per target and reader. Confirmation requires both source actors in the same shot and the designated direction in at least two of three frames (mutual gaze qualifies). With $I_n^{(r)}(w)\in\{0,1\}$ denoting reader $r$'s confirmation, joint preservation over a common target set $\mathcal T$ is
\begin{equation}
    P_{\mathrm{gaze}}=
    \frac{1}{|\mathcal{T}|}\sum_{n\in\mathcal{T}}
    I_n^{(1)}(w_n)I_n^{(2)}(w_n).
    \label{eq:seci-gaze-preservation}
\end{equation}
Uncertain responses remain in the denominator. Recording exchange uses all 24 targets; the visual intervention uses the same 21 screening-positive targets in both conditions. Sensitivity analysis restricts the latter to 11 targets with joint human confirmation in both source and visual input.

\subsubsection{Identity-Controlled Direction Comparisons}
Identity-controlled choices use training clips with the same source actors and opposite unilateral looks in the locked bin. Two masked model-assisted readings must confirm the source direction at screening and rereading, excluding return looks; candidates follow the same criterion. Pairs are fixed before neural scoring, favoring nearby moments within a training episode. Six targets qualify, four with only the two actors in the same setting and clothing. Frozen whole-clip scores rank identical alternatives with matched/exchanged recordings. The graph control reverses a single attention edge with actors and bin fixed (Appendix~\ref{app:fixed-dyad}).

\Needspace{86pt}
\subsection{Evaluation Metrics and Statistical Analysis}
\label{sec:seci-evaluation-metrics}

\subsubsection{Graph and Video Metrics}
Test predictions are scored per recording against shared references. Unlike the supported-class top-one validation score, test macro F1 uses independently thresholded labels and all $K=14$ affect or $K=9$ relation classes:
\begin{equation}
    F_{\mathrm{macro}}=\frac{1}{K}\sum_{k=1}^{K}
    \frac{2\mathrm{TP}_k}{2\mathrm{TP}_k+\mathrm{FP}_k+\mathrm{FN}_k},
    \label{eq:seci-macro-f1}
\end{equation}
with zero for an empty denominator. We report pooled relation F1 and intensity MAE on annotated values (0--5). Relations use identical predictions and thresholds under reference co-present and all-ordered-distinct-pair evaluation. For sets $P_{npi}$ and $A_{ni}$ of predicted and annotated presence bins,
\begin{equation}
    \operatorname{IoU}_{\mathrm{presence}}=
    \frac{1}{|\mathcal{U}|}\sum_{(n,p,i)\in\mathcal{U}}
    \frac{|P_{npi}\cap A_{ni}|}{|P_{npi}\cup A_{ni}|},
    \label{eq:seci-presence-iou}
\end{equation}
where $\mathcal U$ contains recording--slot pairs with nonempty unions. Description retrieval ranks the 810 test candidates by cosine similarity.

Visual correspondence uses DINOv2-base CLS features $\Phi$ at five corresponding frame positions from start to end:
\begin{equation}
    S_{\mathrm{vis}}(\widehat v,v)=\frac{1}{5}\sum_{k=1}^{5}
    \frac{\Phi(\widehat f_k)^\top\Phi(f_k)}
    {\|\Phi(\widehat f_k)\|_2\|\Phi(f_k)\|_2}.
    \label{eq:seci-visual-score}
\end{equation}
This metric is distinct from actor-specific gaze preservation (Eq.~\eqref{eq:seci-gaze-preservation}).

\subsubsection{Paired Statistical Inference}
Architecture comparisons use paired ten-clip block resampling within test episodes. Exploratory direction tests use block sign tests with Holm adjustment. Cycle comparisons use a moving-block bootstrap, and validation retrieval uses exact sign flips across exchange pairs. For joint gaze confirmation, we use exact two-sided McNemar tests and resample targets within episodes for paired intervals. The intervals characterize the sampled episodes and, for human judgments, the participating readers. Appendix~\ref{sec:inference-details} gives the full resampling and sensitivity analyses.

\Needspace{90pt}
\section{Results}
\label{sec:results}

\Needspace{86pt}
\subsection{Annotation Reliability and Reference Quality}

\subsubsection{Human Annotation Agreement}

Among the 156 representative clips with two valid records (Table~\ref{tab:human-agreement}), the readers agreed on whether a scene contained at least two actors in 96.8\% of clips and on the exact count in 72.4\%. Their relation label sets matched in 406 of 780 bins. In 320 of those 406 bins, neither reader marked a relation. Affect labels also varied by reader. R1 marked concern in 163 bins and R2 marked it in one other bin.

R1 and R2 both marked attention in 48 representative bins, out of 144 marked by R1 and 154 by R2. Among actors whose identities could be matched, agreement on which two people interacted was 0.396 F1 at the clip level and 0.301 when the interaction also had to fall in the same bin. With the direction specified and all decisions included, 33 directed events matched, yielding 0.179 F1. The challenge sample showed the same ordering (Table~\ref{tab:human-agreement}). An actor pair could contribute several bins. Only 14 representative and seven challenge clips contained a shared pair--bin with one direction from each reader. Within those cases the readers agreed on 21 of 31 and 11 of 13 directions, respectively (Table~\ref{tab:attention-counts}).

\begin{figure}[!htbp]
\centering
\includegraphics[width=.95\linewidth, height=.84\textheight, keepaspectratio]{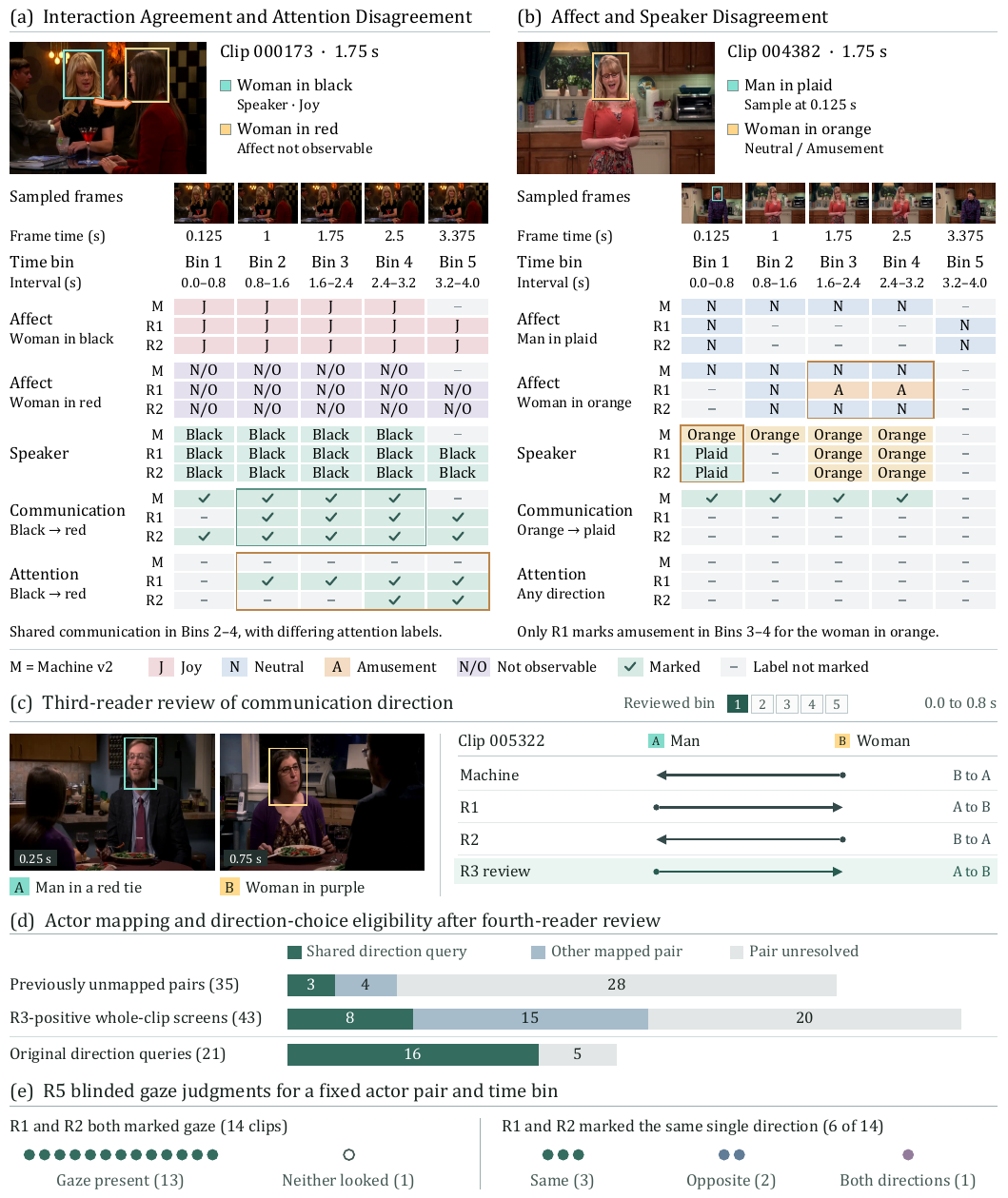}
\caption{\textbf{Human annotation and review of directed interactions.}
(a,b) Machine, R1 and R2 annotations across five bins in two representative clips.
(c) Arrows show the actor and recipient for the communication event reviewed by R3 in one held-out bin. (d) R4 checked actor identities or localized interactions in 99 held-out clips. (e) R5 judged gaze with the pair and bin fixed. Of the 14 queries on which R1 and R2 both recorded gaze, six had the same single direction in both records.}
\label{fig:human-annotation-cases}
\end{figure}

The blinded gaze check supplied a pair on 202 of the 245 clips. Both actors could be linked to both original annotations on 146. R5 saw gaze in 13 of the 14 cases where R1 and R2 had both marked attention between the pair in the designated bin (Fig.~\ref{fig:human-annotation-cases}e). Where neither had recorded an edge, R5 identified gaze in 30 of 62 cases, judged that neither actor looked at the other in 30, and left two unclear. Six cases had the same single direction from both original readers. R5 chose that direction in three, the opposite direction in two and both directions in one. In the two cases where the original readers had marked opposite single directions, R5 saw both directions (Table~\ref{tab:r5-gaze}).

\begin{table}[!htbp]
\centering
\caption{\textbf{Independent annotation agreement on 245 jointly valid clips.} R1 and R2 independently scored five bins per clip.}
\label{tab:human-agreement}
\seciTeal\seciTableStyle
\setlength{\tabcolsep}{5pt}
\begin{tabularx}{\textwidth}{>{\raggedright\arraybackslash}X l rr rr}
\toprule
\rowcolor{seciHead}
\textbf{Annotation target} & \textbf{Scoring unit} &
\multicolumn{2}{c}{\textbf{Representative}} &
\multicolumn{2}{c}{\textbf{Challenge}} \\
\rowcolor{seciHead}
& & \multicolumn{2}{c}{156 clips, 780 bins} &
\multicolumn{2}{c}{89 clips, 445 bins} \\
\midrule
\rowcolor{seciGroup}
\multicolumn{2}{l}{\textbf{Actor counts and event presence}} &
Agreement & $\kappa$ & Agreement & $\kappa$ \\
Exact actor count & Clip & 0.724 & 0.574 & 0.753 & 0.595 \\
Two or more actors & Clip & 0.968 & 0.879 & 0.966 & 0.861 \\
Speech present & Bin & 0.801 & 0.531 & 0.816 & 0.568 \\
Any relation present & Bin & 0.721 & 0.446 & 0.717 & 0.428 \\
\midrule[0.3pt]
\rowcolor{seciGroup}
\multicolumn{2}{l}{\textbf{Label sets pooled across actors}} &
Exact & Positive F1 & Exact & Positive F1 \\
Affect labels & Bin & 0.288 & 0.456 & 0.371 & 0.589 \\
Relation types & Bin & 0.521 & 0.403 & 0.357 & 0.345 \\
\midrule[0.3pt]
\rowcolor{seciGroup}
\multicolumn{2}{l}{\textbf{Agreement on attention}} &
Estimate & 95\% CI & Estimate & 95\% CI \\
Attention presence, F1 & Bin & $0.322$ & ${[}0.205, 0.431{]}$ & $0.250$ & ${[}0.120, 0.379{]}$ \\
Attention presence, $\kappa$ & Bin & $0.162$ & ${[}0.036, 0.288{]}$ & $-0.040$ & ${[}-0.197, 0.128{]}$ \\
Interacting pair, F1 & Mapped pair, whole clip & $0.396$ & ${[}0.250, 0.532{]}$ & $0.313$ & ${[}0.161, 0.462{]}$ \\
Interacting pair, F1 & Mapped pair and bin & $0.301$ & ${[}0.183, 0.410{]}$ & $0.232$ & ${[}0.104, 0.365{]}$ \\
Directed attention, F1 & Mapped endpoints and bin & $0.199$ & ${[}0.107, 0.287{]}$ & $0.175$ & ${[}0.075, 0.279{]}$ \\
Strict directed attention, F1 & All directed decisions & $0.179$ & ${[}0.095, 0.260{]}$ & $0.156$ & ${[}0.065, 0.252{]}$ \\
Direction agreement & Shared pair and bin & $0.677$ & ${[}0.360, 0.929{]}$ & $0.846$ & ${[}0.500, 1.000{]}$ \\
\bottomrule
\end{tabularx}
\par\smallskip{\raggedright\footnotesize F1 counts positive decisions. Pair scores pool the two directions. Strict F1 retains unmapped endpoints. Direction agreement counts shared pair--bins with one direction per reader. Intervals resample whole clips within each stratum. Table~\ref{tab:r5-gaze} reports the separate fixed-pair check.\par}
\end{table}

Panels (a) and (b) of Fig.~\ref{fig:human-annotation-cases} illustrate agreement and disagreement in the independent annotations. In the bar scene, the revised machine annotation and both human annotations identify the woman in black as the speaker, assign joy in the first four bins, and mark the other woman's affect as not observable. All three record communication from the woman in black to the woman in red from 0.8 to 3.2 seconds, while R1 and R2 mark attention in that direction from 0.8 and 2.4 seconds, respectively. The machine annotation contains no corresponding attention edge. In the kitchen scene, all three identify the woman in orange as speaking from 1.6 to 3.2 seconds. R1 assigns amusement based on raised eyebrows and a slight smile; R2 and the machine assign neutral, although the machine evidence also mentions a smile.

\Needspace{75pt}
\subsubsection{Temporal Coverage of the Reference}

Among the 156 representative clips, machine affect coverage decreased from 144 clips in the fourth bin to 82 in the fifth, compared with 150 and 151 for R1 and 154 and 144 for R2. The decline was present in the original machine responses despite the inclusion of the fifth bin by the frame sampler for all 8,100 clips. Restricting evaluation to the first four bins increased machine-to-human agreement on affect and relation types, while frozen-model relation macro F1 changed from 0.0903 to 0.0910 (Tables~\ref{tab:final-bin-audit} and~\ref{tab:four-bin-replay}).

\subsubsection{Human Judgments of Directed Events}
\label{sec:hv-quality}
Of R3's 198 focused judgments, 127 concerned a specified pair and bin. Among 55 attention judgments, R3 recorded 40 single directions, six mutual looks, eight cases with neither direction, and one unclear case. Among 72 communication judgments, 56 were unidirectional, two were bidirectional, and 14 contained neither direction. In the first bin of clip 005322, R3 and R1 judged that the man addressed the woman, while R2 and the machine recorded the reverse (Fig.~\ref{fig:human-annotation-cases}c). The 96 single-direction judgments provide candidate targets for direction choice.

Of 71 whole-clip screens, R3 found a clearly directed interaction in 43 clips and none in 28. In 42 of the 43 positive screens, the reader records yielded no directed event proposal. A positive screen identifies an interaction somewhere in the clip without specifying the participants or bin. R4 located an interaction in 41 of these clips and left two unclear. Both actors could be linked to graph slots in 23 of the 43. Among 21 earlier single-direction queries submitted for an identity check, R4 confirmed both slots in 16 and left five unresolved. Fig.~\ref{fig:human-annotation-cases}d shows how actor matching and direction eligibility differed between the follow-up groups.

\Needspace{86pt}
\subsection{Stimulus-Specific Neural Decoding}

\subsubsection{Benchmarking Neural Architectures and Modalities}
\label{sec:bench-results}
Table~\ref{tab:graph} compares five decoders trained on the same inputs and targets with a training-frequency prior. With joint EEG and fMRI, all five decoders improved on the prior for actor-presence timing. The MLP had the highest mean IoU (0.6594), and its score was nearly unchanged after recording exchange (0.6591). For directed relations, the Transformer had the highest pooled F1 (0.3674), but none of the five joint decoders exceeded the prior when the nine relation classes received equal weight (macro F1, 0.0897). Logistic regression had the highest mean affect macro F1 (0.0987). Table~\ref{tab:bench-by-seed} gives the individual seed scores.

\begin{table}[!htbp]
\centering
\caption{\textbf{Graph prediction across neural architectures and input modalities.} All systems are evaluated on the same 1,620 held-out recordings from 810 clips. The first three numeric columns compare directed relation macro F1 across inputs. The final three report pooled relation prediction, affect prediction and actor-presence timing with both modalities.}
\label{tab:graph}
\seciPurple\seciTableStyle
\setlength{\tabcolsep}{3.3pt}
\begin{tabularx}{\textwidth}{>{\raggedright\arraybackslash}Xrrrrrr}
\toprule
\rowcolor{seciHead} & \multicolumn{3}{c}{\textbf{Relation macro F1 by input}} & \multicolumn{3}{c}{\textbf{Joint EEG and fMRI}} \\
\rowcolor{seciHead}\textbf{Decoder} & \textbf{EEG} & \textbf{fMRI} & \textbf{Both} & \textbf{Rel. micro F1} & \textbf{Affect macro F1} & \textbf{Time IoU} \\
\midrule
Training prior & $0.0897$ & $0.0897$ & $\mathbf{0.0897}$ & $0.3583$ & $0.0949$ & $0.5674$ \\
\rowcolor{seciBand}Logistic reg. & $0.0895\mathord{\pm}0.0003$ & $0.0816\mathord{\pm}0.0026$ & $0.0845\mathord{\pm}0.0006$ & $0.3358\mathord{\pm}0.0180$ & $\mathbf{0.0987}\mathord{\pm}0.0013$ & $0.6527\mathord{\pm}0.0036$ \\
MLP & $0.0895\mathord{\pm}0.0021$ & $0.0889\mathord{\pm}0.0022$ & $0.0880\mathord{\pm}0.0007$ & $0.3592\mathord{\pm}0.0181$ & $0.0963\mathord{\pm}0.0010$ & $\mathbf{0.6594}\mathord{\pm}0.0091$ \\
\rowcolor{seciBand}TCN & $\mathbf{0.0903}\mathord{\pm}0.0012$ & $0.0884\mathord{\pm}0.0009$ & $0.0858\mathord{\pm}0.0066$ & $0.3652\mathord{\pm}0.0348$ & $0.0982\mathord{\pm}0.0015$ & $0.6072\mathord{\pm}0.0561$ \\
Transformer & $0.0885\mathord{\pm}0.0022$ & $\mathbf{0.0937}\mathord{\pm}0.0024$ & $0.0892\mathord{\pm}0.0035$ & $\mathbf{0.3674}\mathord{\pm}0.0398$ & $0.0953\mathord{\pm}0.0026$ & $0.6211\mathord{\pm}0.0425$ \\
\rowcolor{seciBand}NeuroSECI refit & $0.0865\mathord{\pm}0.0065$ & $0.0887\mathord{\pm}0.0038$ & $0.0889\mathord{\pm}0.0019$ & $0.3177\mathord{\pm}0.0309$ & $0.0938\mathord{\pm}0.0047$ & $0.5907\mathord{\pm}0.0400$ \\
\bottomrule
\end{tabularx}
\end{table}

Adding EEG to fMRI raised relation macro F1 for logistic regression by 0.0029 (paired 95\% interval 0.0010 to 0.0055) and lowered it for the Transformer by 0.0045 (interval $-0.0084$ to $-0.0007$). The other three intervals included zero. With joint input, neither temporal convolution nor self-attention showed a clear advantage over the per-bin MLP on this metric.

\subsubsection{Recording Dependence and Controlled Social Choices}

On 497 direction choices, joint logistic regression changed its answer in 13.84\% of exchanges, yet no joint decoder had a clear accuracy advantage with matched recordings (Table~\ref{tab:bench-exchange-full}).

\begin{figure}[!htbp]
\centering
\includegraphics[width=\linewidth]{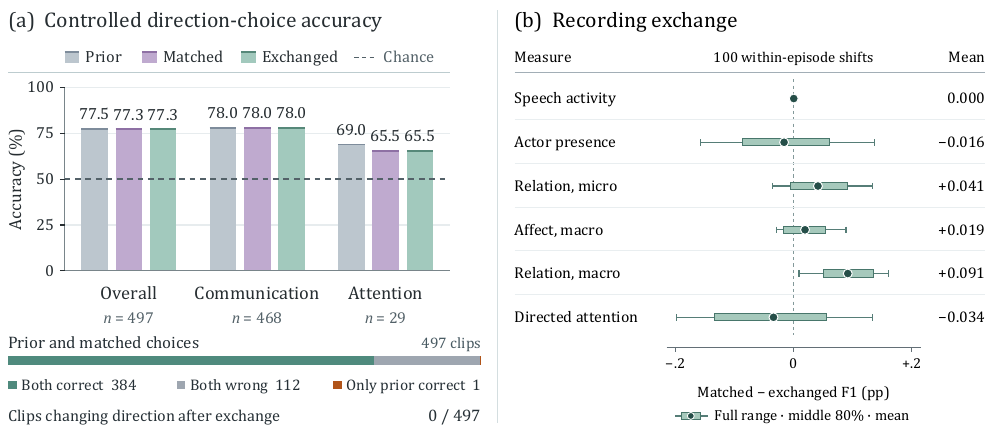}
\caption{\textbf{Direction choice and recording exchange for the original frozen NeuroSECI model.}
(a) Direction-choice accuracy by relation and agreement between the decoder and the training prior on the same 497 clips. Exchanged accuracy averages 263 eligible shifts.
(b) Matched minus exchanged F1 in percentage points over 100 recording exchanges and three checkpoints. Relation scores use co-present actor pairs.}
\label{fig:graph-score-control}
\end{figure}

The original frozen NeuroSECI model scored 77.26\% under both recording assignments, compared with 77.46\% for the prior. It agreed with the prior on all 468 communication clips and on 28 of 29 attention clips. None of the 263 shifts changed a choice for any viewer or seed (Fig.~\ref{fig:graph-score-control}a). The original model's graph scores also changed little under the 100 exchanges used for F1 (Fig.~\ref{fig:graph-score-control}b and Table~\ref{tab:graph-frozen}). Appendix~\ref{sec:event-choice-details} reports its timing and similar-scene choices.

\begin{table}[!htbp]
\centering
\caption{\textbf{Effect of the scoring reference on the original frozen NeuroSECI model.} Each machine and human comparison uses the same predictions, actors, relation and time bin.}
\label{tab:hv-replay}
\seciTeal\seciTableStyle
\setlength{\tabcolsep}{6pt}
\begin{tabularx}{\textwidth}{>{\raggedright\arraybackslash}X ll rrrr}
\toprule
\rowcolor{seciHead}\textbf{Task} & \textbf{Reference} & \textbf{Sample} & \textbf{Prior} & \textbf{Matched} & \textbf{Exchanged} & \textbf{$\Delta$} \\
\midrule
\rowcolor{seciGroup}\multicolumn{7}{l}{\textbf{Original shared actor-pair queries reviewed by R3}} \\
Direction choice (\%) & Machine & 21 clips & 80.95 & 76.19 & 76.19 & $0.00$ \\
\rowcolor{seciBand}  & R3 & 21 clips & 52.38 & 57.14 & 57.14 & $0.00$ \\
Directed attention F1 & Machine & 37 clips & 0.2222 & 0.1724 & 0.1815 & $-0.0091$ \\
\rowcolor{seciBand}  & R3 & 37 clips & 0.4706 & 0.5235 & 0.5224 & $+0.0011$ \\
Directed communication F1 & Machine & 34 clips & 0.5867 & 0.6427 & 0.6401 & $+0.0026$ \\
\rowcolor{seciBand}  & R3 & 34 clips & 0.6207 & 0.5935 & 0.5829 & $+0.0106$ \\
\midrule
\rowcolor{seciGroup}\multicolumn{7}{l}{\textbf{Queries with actor identities checked by R4}} \\
Direction choice (\%) & Machine & 27 clips & 85.19 & 85.19 & 85.19 & $0.00$ \\
\rowcolor{seciBand} & Human$^{a}$ & 27 clips & 59.26 & 59.26 & 59.26 & $0.00$ \\
Localized event F1 & Machine & 21 clips & 0.4944 & 0.4891 & 0.4867 & $+0.0024$ \\
\rowcolor{seciBand}  & R4 & 21 clips & 0.6780 & 0.6864 & 0.6867 & $-0.0003$ \\
\bottomrule
\end{tabularx}
\par\smallskip{\raggedright\footnotesize $^{a}$The 27 queries include 19 interactions judged by R3 with identities verified by R4 and eight interactions localized by R4 (Appendix~\ref{sec:r4-followup}).\par}
\end{table}

R1 and R2 also judged which description belonged to the source clip in each hard pair. On 42 affect queries, R1 and R2 selected the source description 25 and 20 times, respectively; on 20 relation queries, the counts were eight and seven. Agreement, including indistinguishable responses, occurred on 29 affect and 12 relation queries. Both readers endorsed both source descriptions for one affect pair and no relation pair (Table~\ref{tab:hard-human-final}).

Recording sensitivity was more apparent for coarse visual targets. A linear fMRI readout achieved an AUROC of 0.624 for multiple-actor detection, compared with 0.596 after exchange; the 95\% interval for the difference included zero. A separate fMRI readout detected frame-to-frame visual change in narrative clips (Appendix~\ref{sec:benchmark-readouts}). Against the independent held-out labels from R1 and R2, matched recordings increased multiple-actor AUROC by 0.050--0.141 across the four annotator and sample-group comparisons, the smallest containing 17 clips. The largest absolute changes for speech and relation presence were 0.019 and 0.009 (Table~\ref{tab:human-replay}).

\subsubsection{Evaluation on Human-Reviewed Interactions}
\label{sec:hv-replay}
For 21 clips, the machine reference and R3 each specified one direction for the same actors, relation and bin. They agreed on 13 and chose opposite directions on eight. The original frozen NeuroSECI decoder agreed with the machine in 16 cases and with R3 in 12 (Table~\ref{tab:hv-replay}). The paired difference was $-19.0$ percentage points (95\% interval $-43.5$ to $+5.3$). Exchanging recordings left every direction choice unchanged in these clips.

The paired F1 analysis also included judgments of both directions or neither direction. For attention, R3 marked 34 of 74 possible directions positive, compared with six in the machine reference. Across attention and communication together, the R3-scored matched advantage was 0.0056 F1 (95\% interval $-0.0005$ to 0.0124). The paired interval for communication was positive (0.0009 to 0.0215) in this exploratory subgroup comparison. Appendix~\ref{sec:hv-dual-details} gives the paired intervals and sensitivity analyses.

The fourth-reader follow-up added 11 strict direction queries. Three came from R3 questions whose actors had previously lacked a mapping, and eight from interactions first localized by R4. Together with the 16 earlier queries whose identities R4 confirmed, these yielded 27 with a single machine and human direction for the same pair and bin. The prior, matched recordings and exchanged recordings each agreed with the human direction in 16 of 27 cases and with the machine direction in 23 of 27 (Table~\ref{tab:hv-replay}). Across all eligible viewers and three seeds, none of the 263 admissible exchanges changed a direction choice. A separate F1 analysis scored both directions of each pair. In the 21 newly localized clips eligible for this F1 analysis, matched F1 rose from 0.4891 against machine labels to 0.6864 against R4, a paired difference of 0.1973 (95\% interval 0.0491 to 0.3613). The R4-scored matched-minus-exchanged difference was $-0.0003$ (95\% interval $-0.0086$ to $0.0086$). Appendix~\ref{sec:r4-followup} reports the follow-up groups separately.

On the 27 actor-verified direction queries, joint logistic regression scored 9.01 percentage points higher with matched recordings. This exploratory difference did not survive Holm correction ($p=0.514$). Tables~\ref{tab:bench-human-direction} and~\ref{tab:bench-human-dyad} give the direction and directed-event results for all decoders.

\subsubsection{Encoder, Modality, and Component Comparisons}

With the same graph decoder and 64 scalp channels, relation macro F1 ranged from 0.0854 to 0.0892 across three pretrained EEG encoders, compared with 0.0878 for engineered features (Appendix~\ref{sec:eeg-encoder-supp}). In the original full-width fMRI models, adding engineered EEG increased mean relation macro F1 from 0.0843 to 0.0903, with gains in two of three seeds. Mean relation micro F1 fell from 0.3968 to 0.3767 and temporal presence IoU from 0.5969 to 0.5634. Removing alignment or input-dependence regularization improved temporal IoU but reduced relation macro F1 in a single-seed comparison (Appendix~\ref{sec:fusion-extra}).

\begin{figure}[!htbp]
\centering
\includegraphics[width=.97\linewidth, height=.84\textheight, keepaspectratio]{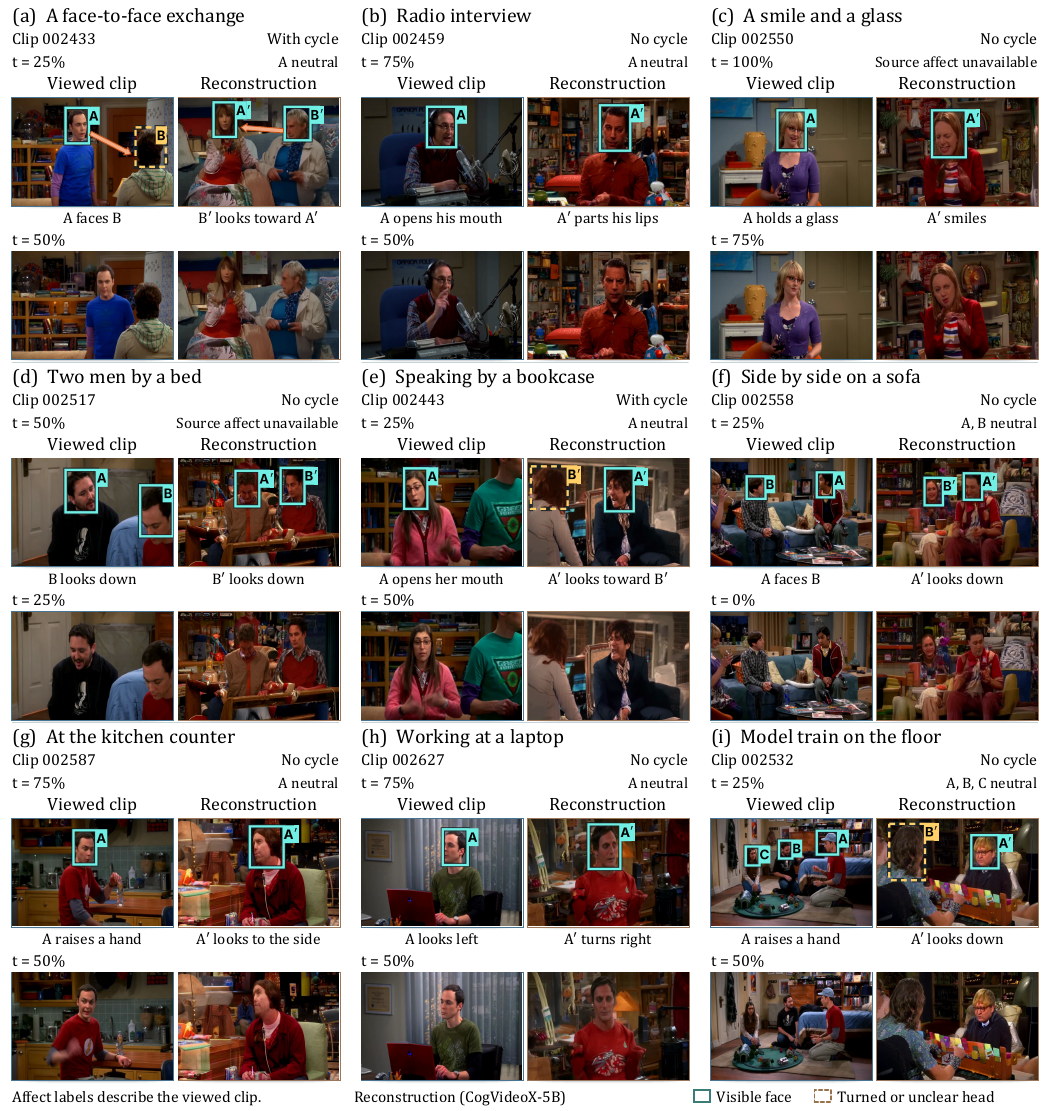}
\caption{\textbf{Social event fidelity in CogVideoX-5B reconstructions.}
Paired frames illustrate actor appearance and interaction differences.
Actor labels are frame-local, and affect labels refer to the viewed clips.}
\label{fig:recon-5b}
\end{figure}

\subsubsection{Reference Sensitivity and Rare-Affect Readouts}
\label{sec:rare-affect-results}

Review reassigned 104 of the 140 uncertainty records to \emph{not observable} because they described missing evidence. With predictions fixed, the mean affect macro F1 of the three temporal NeuroSECI checkpoints remained 0.0942. Six of 32 checkpoint and modality configurations showed a decrease, at most 0.00224. Appendix~\ref{sec:reference-replay} gives the reference comparison, and Appendix~\ref{sec:rare-affect-supp} reports the rare-affect readouts.

\begin{figure}[!htbp]
\centering
\includegraphics[width=\linewidth, height=.84\textheight, keepaspectratio]{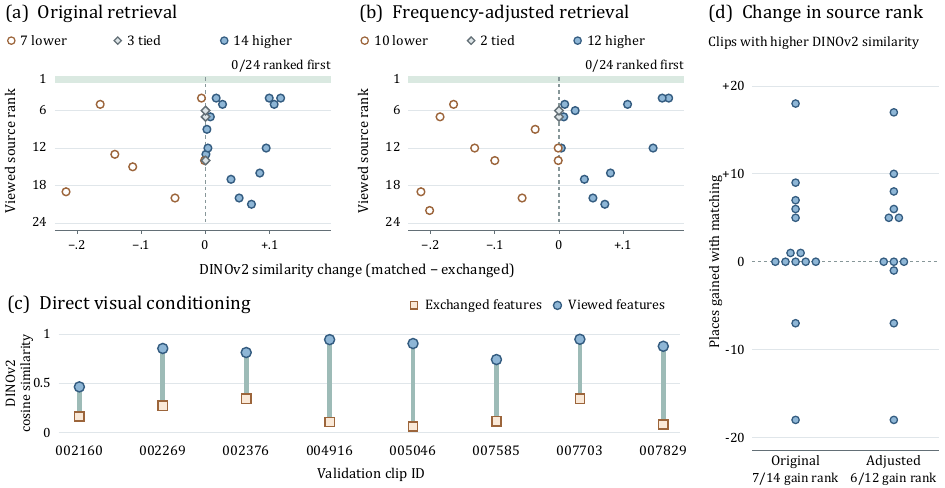}
\caption{\textbf{Visual similarity and source identification.}
(a,b) Matched-minus-exchanged DINOv2 similarity and viewed-source rank for 24 validation targets under two retrieval rules.
(c) Visual similarity under direct conditioning with viewed and exchanged spatial features for eight separate validation clips. (d) Change in viewed-source rank among targets with higher matched similarity.}

\label{fig:recon-ranks}
\end{figure}

\begin{figure}[!htbp]
\centering
\includegraphics[width=\linewidth, height=.84\textheight, keepaspectratio]{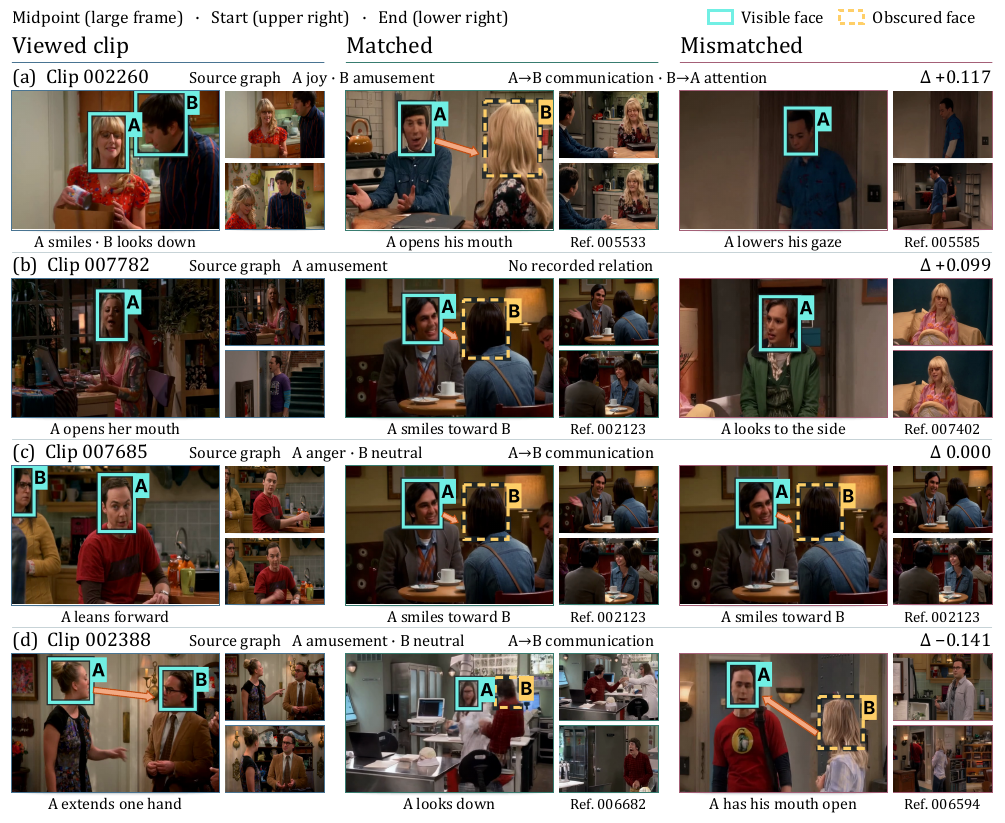}
\caption{\textbf{Spatial reconstruction from matched and exchanged recordings.} CogVideoX-2B uses the original retrieval rule. Actor labels are frame-local; affect and relation labels refer to the viewed clips.}
\label{fig:recon-scenes}
\end{figure}

\Needspace{86pt}
\subsection{Visual Reconstruction Fidelity}

\subsubsection{Graph-Conditioned Generation}

With corrected intensity inputs, graph consistency training increased DINOv2 similarity for 26 of 32 consecutive S07E10 test clips on the 2B backbone, with a mean gain of 0.0331 (95\% CI 0.0134 to 0.0505, Table~\ref{tab:cycle}). \seciHFdir{resources/online-02}{Online Resource~2} indexes the evaluation frames for 18 clips.

\begin{table}[htbp]
\centering
\caption{\textbf{Visual effect of cycle training.} $\Delta$ = on minus off; 95\% within-episode bootstrap intervals use four-clip blocks.}
\label{tab:cycle}
\seciTeal
\seciTightTable
\setlength{\tabcolsep}{12pt}
\begin{tabularx}{\linewidth}{>{\raggedright\arraybackslash}Xrrrr}
\toprule
\rowcolor{seciHead}
\textbf{Metric / model} & \textbf{Off} & \textbf{On} & \textbf{$\Delta$} & \textbf{95\% CI} \\
\midrule
\rowcolor{seciGroup} \multicolumn{5}{l}{\textbf{2B: corrected intensity (32 clips)}} \\
DINOv2 cos. & 0.1555 & 0.1886 & $+0.0331$ & \seciCI{[+0.0134,}{+0.0505]} \\
Latent cos. & 0.7083 & 0.7256 & $+0.0174$ & \seciCI{[+0.0126,}{+0.0226]} \\
Latent MSE & 0.9114 & 0.8478 & $-0.0635$ & \seciCI{[-0.0786,}{-0.0494]} \\
\rowcolor{seciGroup} \multicolumn{5}{l}{\textbf{Archive: DINOv2 (27 clips)}} \\
CogVideoX-2B & 0.1766 & 0.2052 & $+0.0286$ & \seciCI{[+0.0120,}{+0.0442]} \\
CogVideoX-5B & 0.2477 & 0.2489 & $+0.0012$ & \seciCI{[-0.0200,}{+0.0232]} \\
\bottomrule
\end{tabularx}
\end{table}

In the earlier 27-clip comparison, cycle training improved similarity on 20 clips for 2B and 13 for 5B. Mean gains were 0.0286 and 0.0012, respectively. The 5B backbone had higher mean similarity under both cycle settings (\seciHFdir{resources/online-04}{Online Resource~4}). The visual evaluator gave maximum affect and interaction ratings even for exchanged references (Appendix~\ref{sec:visual-judge}). Fig.~\ref{fig:recon-5b} shows what these scores capture in individual 5B reconstructions. In panel (d), the man on the right looks down in both frames. In panel (f), two people remain side by side. One faces the other in the viewed frame and looks down in the reconstruction.

\subsubsection{Spatial Retrieval and Source Identification}
\label{sec:recon-control}

With the sampling seed fixed per target, directly supplying spatial features from eight validation clips yielded mean viewed-source similarity of 0.822, compared with 0.189 after exchanging the features. In both conditions every output was closest to the clip supplying its features (Fig.~\ref{fig:recon-ranks}c).

With neural retrieval, matched recordings yielded higher similarity than exchanged recordings for 14 of 24 validation targets under the original rule and 12 of 24 under the frequency-adjusted rule. The viewed source never ranked first with matched recordings, and its median rank was 12 under both rules (Table~\ref{tab:recon-control}). Among targets with higher matched similarity, only seven of 14 under the original rule and six of 12 under the adjusted rule also improved in source rank (Fig.~\ref{fig:recon-ranks}d). Neither rule showed a clear matched-recording advantage across the 12 exchange pairs (exact sign-flip $p=0.938$ and $p=0.503$, respectively).

\begin{table}[htbp]
\centering
\caption{\textbf{Recording sensitivity in spatial reconstruction.} 24 validation targets; $\Delta$ = matched minus exchanged DINOv2 similarity.}
\label{tab:recon-control}
\seciTeal
\seciTableStyle
\setlength{\tabcolsep}{19pt}
\begin{tabularx}{\linewidth}{>{\raggedright\arraybackslash}Xrr}
\toprule
\rowcolor{seciHead}
\textbf{Measure} & \textbf{Original} & \textbf{Adjusted} \\
\midrule
DINOv2: matched & 0.28360 & 0.27026 \\
DINOv2: exchanged & 0.28236 & 0.27940 \\
\rowcolor{seciBand} $\Delta$ similarity & $+0.00124$ & $-0.00914$ \\
\midrule[0.3pt]
Top-1: matched & 0/24 & 0/24 \\
Top-1: exchanged & 1/24 & 1/24 \\
\bottomrule
\end{tabularx}
\end{table}

Fig.~\ref{fig:recon-scenes} shows how source similarity and interaction fidelity can diverge under the original retrieval rule. In panel (a), the reconstruction retains two people in a kitchen but replaces an action over a paper bag with a seated conversation. In panel (c), matched and exchanged recordings select the same training clip and yield identical outputs with the same seed. In panel (d), exchanging the recording raises the viewed source from rank 13 to rank 1. \seciHFdir{resources/online-03}{Online Resource~3} lists the donor IDs and ranks for these four cases.

\begin{figure}[!htbp]
\centering
\includegraphics[width=\linewidth, height=.84\textheight, keepaspectratio]{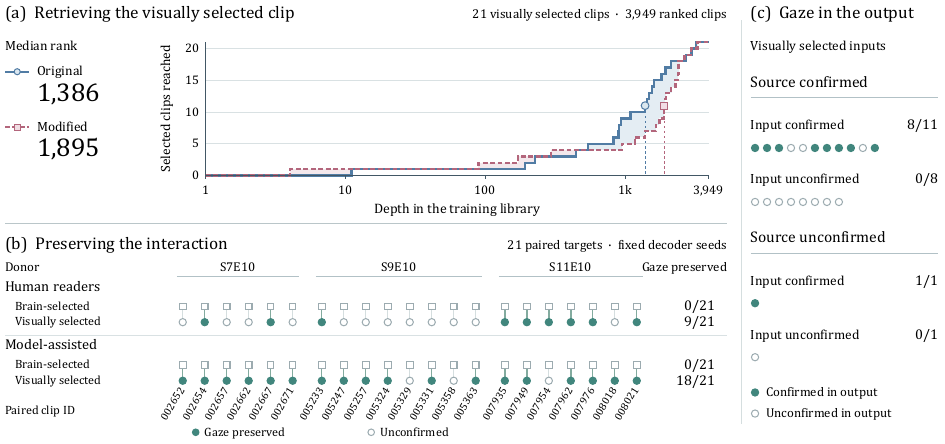}
\caption{\textbf{Tracing actor-specific gaze fidelity through retrieval and synthesis.}
(a) Retrieval ranks of 21 training examples identified by model-assisted visual screening.
(b) Joint gaze confirmation by R1 and R2 and a separate model-assisted assessment on the same 21 targets. (c) Joint output judgments grouped by whether the readers confirmed the designated gaze in the viewed source and the visual input. A positive judgment requires both source actors and the designated gaze direction.}
\label{fig:verified-visual-input}
\end{figure}

\Needspace{130pt}
\subsection{Stage-Wise Diagnosis of Social Event Fidelity}
\label{sec:directed-video-result}

While the preceding experiments assess visual correspondence and source identification, we now examine whether actor-specific social interactions survive retrieval and synthesis.

\subsubsection{Actor-Specific Attention Preservation}

We evaluate whether the source actor looks at the same recipient during the same temporal bin in the reconstruction. Among the 24 validation clips, four contained machine annotations providing 30 candidate actor--recipient--bin combinations. Two model-assisted source readings confirmed two combinations; both retrieval rules preserved the same one with matched recordings and neither with exchanged recordings. Four labelled combinations were verifiable in the earlier 200-clip 2B archive (Table~\ref{tab:recon-attention-target}).

The dedicated held-out evaluation fixes one clearly visible directed look per clip across 24 additional clips from three test episodes. A masked model-assisted reread confirmed 22 of the 24 source looks. At the designated time, a directed look was visible in 13 of 24 reconstructions under each recording condition. The readings identified both source actors in two matched reconstructions and one exchanged reconstruction. The designated look was preserved in 0/24 clips under each condition. Figure~\ref{fig:prospective-actor-trace} traces the matched results back to the retrieved training clips. The two clips in which both source actors were identified showed a reversed direction and an unresolved recipient, respectively.

\subsubsection{Retrieval and Identity-Controlled Direction Choices}

Searching the training library using source footage identified both source actors for all 24 targets and, for 21, a training candidate whose designated direction in the same bin was confirmed by two masked model-assisted readings. One candidate per target was fixed before inspecting neural ranks. With matched recordings, the adjusted visual retrieval rule ranked these candidates at a median of 1,386 among 3,949 eligible training clips (Fig.~\ref{fig:verified-visual-input}a). The appearance- and role-based readout ranked six candidates higher and 15 lower, with a median of 1,895; its top-ranked candidate preserved the interaction for none of the 24 targets. The remaining three targets had identity-matched candidates without agreement on the required direction.

Six targets had training alternatives showing the same actors with opposite unilateral looks. Both retrieval rules selected the correct direction for 2/6 targets under either recording assignment. For the four targets additionally matched in setting and clothing with only the two actors visible, the visual rule selected the correct direction once under each assignment, while the role readout selected it twice under each. Matched recordings gained one correct choice and lost another under the visual rule. In the separate graph-edge reversal control, all three NeuroSECI checkpoints consistently selected the first local actor as the looker. The identity-controlled comparisons thus showed no net matched-recording advantage on these targets (Appendix~\ref{app:fixed-dyad}).

\subsubsection{Visual Intervention and Blinded Human Evaluation}

We supplied the 21 visually selected training clips to the same CogVideoX-2B decoder with the sampling seed fixed per target. Two masked model-assisted readings identified both source actors in all 21 outputs and the designated look in 18; for brain-selected inputs, the corresponding counts were two and zero (Fig.~\ref{fig:verified-visual-input}b).

R1 and R2 independently judged the reconstructions. Both confirmed the designated gaze in 22 of 24 viewed sources and none of the 24 matched or exchanged reconstructions (Table~\ref{tab:blind-gaze-final}). Of 21 visually selected inputs, the readers jointly confirmed the look in 12. In the generated outputs for those 21 targets, joint confirmation increased from 0/21 with brain-selected inputs to 9/21 with visually selected inputs, a paired difference of 42.9 percentage points (95\% within-episode bootstrap interval 28.6 to 57.1 points, two-sided exact McNemar $p=0.0039$). Among 19 sources in which both readers confirmed the look, it was retained in eight of 11 outputs with a jointly confirmed input and in none of eight with an unconfirmed input (Fig.~\ref{fig:verified-visual-input}c). The ninth positive output judgment came from one of the two sources without joint confirmation. The visual intervention identifies retrieval as a source of information loss on these targets; failures with human-confirmed inputs locate additional loss during synthesis.

\begin{table}[htbp]
\centering
\caption{\textbf{Blind gaze judgments by R1 and R2.} \emph{Both actors} counts clips where both readers recognized both people. Gaze counts are shown for each reader and for their joint confirmation.}
\label{tab:blind-gaze-final}
\seciTeal
\seciTableStyle
\setlength{\tabcolsep}{16pt}
\begin{tabularx}{\linewidth}{>{\raggedright\arraybackslash}Xrrr>{\columncolor{seciBand}}r}
\toprule
\rowcolor{seciHead}
\textbf{Clip shown} & \textbf{N} & \textbf{\shortstack[r]{Both\\actors}} & \textbf{\shortstack[r]{Gaze\\R1/R2}} & \textbf{\shortstack[r]{Gaze\\both}} \\
\midrule
Viewed source & 24 & 23 & 23 / 23 & 22 \\
Brain-selected input & 24 & 2 & 0 / 1 & 0 \\
Output (matched) & 24 & 2 & 0 / 1 & 0 \\
Output (exchanged) & 24 & 1 & 0 / 0 & 0 \\
\midrule[0.3pt]
Visually selected input & 21 & 14 & 15 / 14 & 12 \\
Output (visual input) & 21 & 11 & 12 / 12 & 9 \\
\bottomrule
\end{tabularx}
\end{table}

\FloatBarrier
\Needspace{105pt}
\section{Discussion}
\label{sec:discussion}

\subsection{Reference Quality and Stimulus-Specific Neural Decoding}

R5 sometimes saw gaze between a designated pair where neither earlier reader had recorded it. Because both the reader and the question changed, these cases show how annotation scope affects which events enter the reference. R3 likewise identified looks absent from the machine graphs, raising attention F1 for the same frozen predictions. Across the actor-verified direction queries, changing the reference had a larger effect on measured accuracy than exchanging the recordings (Table~\ref{tab:hv-replay}).

All five joint decoders exceeded the training prior in actor-presence timing, but none exceeded it in directed-relation macro F1 (Table~\ref{tab:graph}). The MLP retained its timing advantage after recording exchange, which limits how much of that gain can be attributed to the matched stimulus. Frame-change and actor-count readouts showed greater sensitivity to recording assignment (Tables~\ref{tab:stimulus-readouts} and~\ref{tab:human-replay}).

\subsection{Stage-Wise Preservation of Social Events}

Graph consistency training improved visual correspondence on the 2B backbone, yet the brain readout had difficulty distinguishing opposite looks even when the two actors were fixed. With the generator and seed held constant, visually selected inputs preserved the designated gaze in more outputs. Some human-confirmed inputs still lost the look during synthesis. Checking both the retrieved clip and the generated video reveals where actor-specific gaze was lost.

\subsection{Limitations and Future Directions}
\label{sec:limitations}

SECI covers one television series, and paired neural evaluation covers three viewers. The five bins define stimulus timing. Their duration does not establish the temporal resolution of fMRI decoding. The cognitive labels cover observable social attention. Machine coverage varies across bins. The fifth-reader check favored visible actors and covered one pair and bin per eligible clip. Few of these queries had a single direction from both original readers, limiting the precision of direction agreement. The held-out review enriched selected relations, and R4 localized interactions only in clips that had screened positive. Four of the 27 direction queries with verified actors concerned attention. The estimates for these selected events and three test episodes have limited precision. The architecture comparison uses one shared fMRI projection and training budget, so the observed rankings apply to those input representations and fits. Reconstruction depends on the selected targets, reader familiarity and available visual examples. The cycle comparisons covered one test episode and one training seed per condition.

\Needspace{150pt}
\section{Conclusion}
\label{sec:conclusion}
SECI links brain recordings to the participants, timing and direction of social events. Independent readers agreed more often on which actors interacted over a clip than on the bin in which the interaction occurred. Human review changed which directions counted as correct. Verifying the actors and locating additional events expanded the set of testable directions. Across five joint decoders, the accuracy of direction choices on machine-scored clips changed little after recording exchange, even when individual choices changed. On the 27 follow-up queries with verified actors, the original NeuroSECI decoder selected the same direction as the prior under every exchange. During reconstruction, visually selected inputs restored the designated look in some outputs, while other looks were lost even with human-confirmed inputs. These comparisons locate losses that a score for overall scene similarity cannot resolve.

\FloatBarrier
\Needspace{135pt}
\section*{Acknowledgements}
\addcontentsline{toc}{section}{Acknowledgements}
We thank the CineBrain team for collecting and releasing the synchronized EEG and fMRI recordings and indexing the audiovisual stimuli used in this study \citep{gao2026cinebrain}. We acknowledge the developers of Qwen2.5-Omni \citep{xu2025qwenomni}, CogVideoX \citep{yang2024cogvideox}, DINOv2 \citep{oquab2024dinov2}, CBraMod \citep{wang2025cbramod}, EEGPT \citep{wang2024eegpt}, and LaBraM \citep{jiang2024labram} for making their models and research resources publicly available. We thank R1 and R2 for independently annotating social events and participating in the blinded evaluations, R3 for reviewing the held-out clips, and R4 for matching actors and locating directed interactions. We thank R5 for the blinded review of gaze direction between designated actors in fixed time intervals.

\section*{Statements and Declarations}
\addcontentsline{toc}{section}{Statements and Declarations}
\subsection*{Ethics of the original neural recording study}
We analyzed recordings released by CineBrain. The original study reports ethics committee approval for data collection and written informed consent from its participants \citep{gao2026cinebrain}.

\subsection*{Data and code availability}
The \seciHFfile{resources/README.md}{\seciHFmark SECI release on Hugging Face} provides both versions of the event graphs, the human annotations and reviews, and the scores reported here. Clip and observation identifiers link these files to the original television stimuli, EEG and fMRI in the \href{https://huggingface.co/datasets/Fudan-fMRI/CineBrain}{official CineBrain release} \citep{gao2026cinebrain}. The \seciCode{}{\seciGHmark SECI code release on GitHub} includes the baselines and the \seciCode{/benchmarks/decoder-comparison}{decoder training and evaluation scripts}. \hyperref[sec:reader-resources]{Online Resources 1--4} index the annotation release and reconstruction examples. \hyperref[sec:reader-resources]{Online Resources 5--9} document the neural readouts, channel and timing controls, and controlled gaze comparisons. \hyperref[sec:reader-resources]{Online Resources 10 and 11} contain the blinded judgments and held-out reviews. Appendices~\ref{sec:graph-exchange}--\ref{sec:detailed-methods} include the supplementary methods, tables and figures. Appendix~\ref{sec:reader-resources} indexes the associated files.

\iflatexml\else
\par\bigskip
\renewcommand{\bibsection}{\section*{References}\addcontentsline{toc}{section}{References}}
\fi

\iflatexml
  \section*{Supplementary Information}\label{supplement}
\else
  \clearpage
\fi
\appendix
\setcounter{figure}{0}\setcounter{table}{0}\setcounter{equation}{0}
\renewcommand{\thetable}{S\arabic{table}}
\renewcommand{\thefigure}{S\arabic{figure}}
\renewcommand{\theequation}{S\arabic{equation}}
\iflatexml\else
\renewcommand{\theHtable}{supp.\arabic{table}}
\renewcommand{\theHfigure}{supp.\arabic{figure}}
\renewcommand{\theHequation}{supp.\arabic{equation}}
\renewcommand{\sectionmark}[1]{\markboth{Supplementary Information}{Supplementary Information}}
\markboth{Supplementary Information}{Supplementary Information}
\phantomsection\label{supplement}
\addcontentsline{toc}{part}{Supplementary Information}
\noindent{\sffamily\seciBlack\fontsize{23}{26}\selectfont\color{ink}Supplementary Information\par}
\vspace{5pt}
\entry{appindex:A}{Recording Exchange and Additional Graph Prediction Results}
\entry{appindex:B}{Reconstruction Controls and Examples}
\entry{appindex:C}{Event Readouts from the Reference Model}
\entry{appindex:D}{Human Annotation Agreement and Held-Out References}
\entry{appindex:E}{Actor Identity, Temporal Coverage, and Signal Controls}
\entry{appindex:F}{Stage-Wise Diagnosis of Directed Gaze}
\entry{appindex:G}{Identity-Controlled Gaze Choices}
\entry{appindex:H}{Blinded Human Evaluations}
\entry{appindex:I}{Detailed Dataset Statistics}
\entry{appindex:J}{Online Resources}
\entry{appindex:K}{Training and Statistical Methods}
\vspace{3pt}
\titleformat{\section}{\sffamily\seciBlack\fontsize{14.1}{16.6}\selectfont\color{ink}\raggedright}{\color{blueink}\thesection}{.65em}{}
\fi
\Needspace{90pt}
\section{Recording Exchange and Additional Graph Prediction Results}\label{appindex:A}
\label{sec:graph-exchange}
\subsection{Original NeuroSECI checkpoints}
We retained the original three checkpoints and validation thresholds. Each of six viewer--episode groups contains 270 clips. The 100 exchanges used for Table~\ref{tab:graph-frozen} sampled a circular shift independently within each group, moving paired EEG and fMRI together by at least four positions. Matched relation macro F1 exceeded its exchanged value in all three seeds. The sign varied across seeds for relation micro F1. Speech was active in 6,883 of the 8,100 test recording--bins, and predicting speech throughout yielded the prior and decoder F1 of 0.9188.

The 79 annotated attention edges in 50 clips produced 612 positive decisions among 21,264 co-present ordered pair--bins. Mean attention precision was 0.0409, recall 0.5806 and F1 0.0758. The prior attained 0.0847 F1. Table~\ref{tab:relation-candidates} reports the corresponding scores when all ordered pairs are eligible. The prior also ranked higher at all three graph retrieval cutoffs in Table~\ref{tab:retrieval-check}.

\begin{table}[!htbp]
\centering
\caption{\textbf{Graph prediction with the original NeuroSECI checkpoints on 1,620 held-out recordings.} All scores use the original machine reference. The three frozen checkpoints share the same 100 within-viewer, within-episode recording exchanges.}
\label{tab:graph-frozen}
\seciPurple\seciTableStyle
\setlength{\tabcolsep}{6pt}
\begin{tabularx}{\textwidth}{>{\raggedright\arraybackslash}Xrrrr}
\toprule
\rowcolor{seciHead}
& & \multicolumn{3}{c}{\textbf{Temporal NeuroSECI}} \\
\rowcolor{seciHead}
\textbf{Graph output} & \textbf{Training prior} & \textbf{Matched (mean $\pm$ SD)} & \textbf{Exchanged} & $\boldsymbol{\Delta}$ \\
\midrule
Actor presence F1     & 0.7472 & $0.74806\pm0.0008$ & 0.74823 & $-0.00016$ \\
Speech activity F1    & 0.9188 & $0.91877\pm0.0000$ & 0.91877 & $0.00000$ \\
Affect macro F1       & 0.0949 & $0.09418\pm0.0022$ & 0.09399 & $+0.00019$ \\
\midrule[0.3pt]
Relation macro F1     & 0.0897 & $0.09027\pm0.0030$ & 0.08936 & $+0.00091$ \\
Relation micro F1     & 0.3583 & $0.37674\pm0.0661$ & 0.37633 & $+0.00041$ \\
Directed attention F1 & 0.0847 & $0.07579\pm0.0036$ & 0.07613 & $-0.00034$ \\
\midrule[0.3pt]
Actor count macro F1 & 0.1030 & $0.1046\pm0.0014$ & --- & --- \\
Temporal presence IoU & 0.5674 & $0.5634\pm0.0057$ & --- & --- \\
Affect intensity MAE & 0.9564 & $0.9367\pm0.0068$ & --- & --- \\
\bottomrule
\end{tabularx}
\par\smallskip{\raggedright\footnotesize Exchanged scores are means over shifts and seeds. $\Delta$ is matched minus exchanged, computed before rounding. Relation scores use reference co-present actor pairs. Attention uses the aggregate relation presence gate. Dashes indicate outcomes reported only for matched recordings.\par}
\end{table}

\subsection{Retrieval Among Held-Out Graph Descriptions}
\label{sec:retrieval-check}
Table~\ref{tab:retrieval-check} compares the graph readout with a fixed ranking obtained from the mean training graph embedding. Each recording is a query. A stimulus with more eligible viewers therefore contributes more queries, which can give a fixed ranking a higher recall than the uniform random expectation. The fixed ranking slightly exceeded the neural model on all three recall measures.

\begin{table}[!htbp]
\centering
\caption{\textbf{Graph-text retrieval among 810 candidate graphs.} Neural scores are means over three seeds. The across-seed SD for R@10 was 0.0009.}
\label{tab:retrieval-check}
\seciPurple
\seciTableStyle
\setlength{\tabcolsep}{9pt}
\fontsize{9.55}{11.8}\selectfont\renewcommand{\arraystretch}{1.29}
\begin{tabularx}{\linewidth}{>{\raggedright\arraybackslash}Xrrrr}
\toprule
\rowcolor{seciHead}
\textbf{Predictor} & \textbf{R@1} & \textbf{R@5} & \textbf{R@10} & \textbf{Mean rank} \\
\midrule
Uniform random & 0.0012 & 0.0062 & 0.0123 & 405.50 \\
Training mean graph & 0.0019 & 0.0086 & 0.0154 & 387.69 \\
\rowcolor{seciBand} Temporal NeuroSECI & 0.0016 & 0.0082 & 0.0152 & 388.41 \\
\bottomrule
\end{tabularx}
\end{table}

\subsection{Sensitivity to the Revised Affect Reference}
\label{sec:reference-replay}
Of the 140 affect records originally labelled uncertain, 104 entries across 77 clips cited generic missing evidence. Recoding them as not observable retained 36 uncertainty records across 16 clips, including two test clips. All three temporal NeuroSECI checkpoints made zero positive predictions for uncertainty, unobservable affect, or surprise on the paired test recordings, and their mean affect macro F1 remained 0.0942 with both the original and revised machine labels.

\begin{figure}[!htbp]
\centering
\includegraphics[width=\linewidth, height=.84\textheight, keepaspectratio]{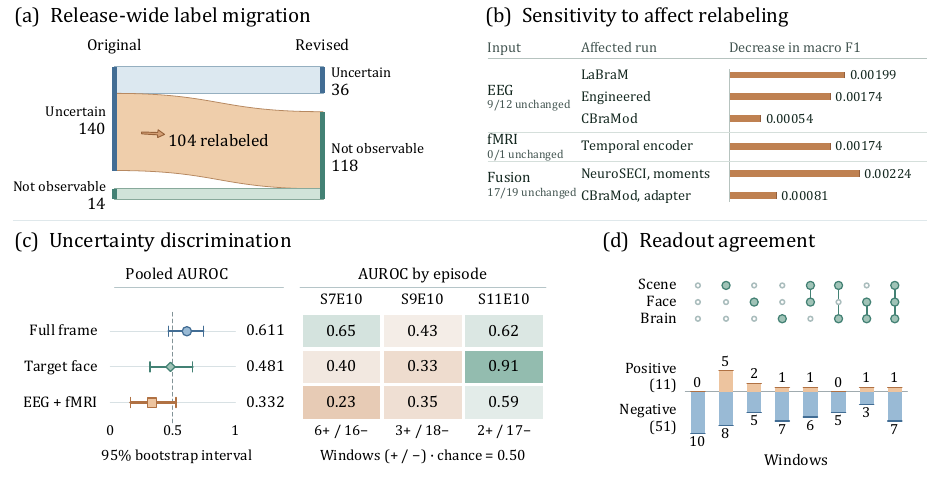}
\caption{\textbf{Reference quality and rare-affect decoding.}
(a) Migration of affect labels after review. (b) Bars give the decrease in macro F1 for six affected configurations. Counts show how many configurations per input received identical scores.
(c) Pooled and episode-wise uncertainty AUROC; pooled 95\% bootstrap intervals. (d) Readout agreement at saved cutoffs.}
\label{fig:affect-release-sensitivity}
\end{figure}

With predictions fixed, the revision decreased affect macro F1 in six of 32 checkpoint and modality configurations, all attributable to uncertainty. The largest decrease was 0.00224 for moment-pooled fusion (Fig.~\ref{fig:affect-release-sensitivity}a,b).

Table~\ref{tab:reference-impact} reports four EEG-only and five fusion systems replayed against both graph references. Revising the test references changed eight of the 810 retrieval candidate vectors. We held the training vocabulary, text weights and predictions fixed. Recall at one, five and ten was unchanged for all replayed configurations.

\begin{table}[!htbp]
\centering
\caption{\textbf{Affect macro F1 after reference correction.} Frozen predictions and thresholds; maximum original replay difference $\leq 0.000214$.}
\label{tab:reference-impact}
\seciPurple
\seciTableStyle
\setlength{\tabcolsep}{26pt}
\fontsize{9.55}{11.8}\selectfont\renewcommand{\arraystretch}{1.29}
\begin{tabularx}{\linewidth}{>{\raggedright\arraybackslash}Xrr}
\toprule
\rowcolor{seciHead}
\textbf{System} & \textbf{Original} & \textbf{Revised} \\
\midrule
\rowcolor{seciGroup} \textbf{EEG} &  &  \\
Engineered & 0.09829 & 0.09771 \\
CBraMod & 0.09820 & 0.09802 \\
EEGPT & 0.09684 & 0.09684 \\
LaBraM & 0.09873 & 0.09807 \\
\rowcolor{seciGroup} \textbf{EEG + fMRI} &  &  \\
NeuroSECI, temporal & 0.09416 & 0.09416 \\
NeuroSECI, moments & 0.09587 & 0.09512 \\
CBraMod, frozen & 0.09605 & 0.09605 \\
CBraMod, adapter & 0.09748 & 0.09721 \\
EEGPT & 0.09673 & 0.09673 \\
\bottomrule
\end{tabularx}
\end{table}

\subsection{Additional Rare-Affect Diagnostics}
\label{sec:rare-affect-supp}
On visually reviewed actor windows, the full-scene readout detected seven of 11 uncertainty positives with 26 false alarms among 51 negatives. Face features detected five positives with 21 false alarms, and neural features detected three with 22. Five positives were detected only by the scene readout; at least one readout detected all 11 positives and flagged 41 negatives. Scene features exceeded neural features in AUROC by 0.280 (95\% CI $[0.012,0.529]$); within-episode positive--negative comparisons yielded a difference of 0.245 (95\% CI $[-0.049,0.516]$; Fig.~\ref{fig:affect-release-sensitivity}c,d).

\begin{figure}[!htbp]
\centering
\includegraphics[width=.596\linewidth]{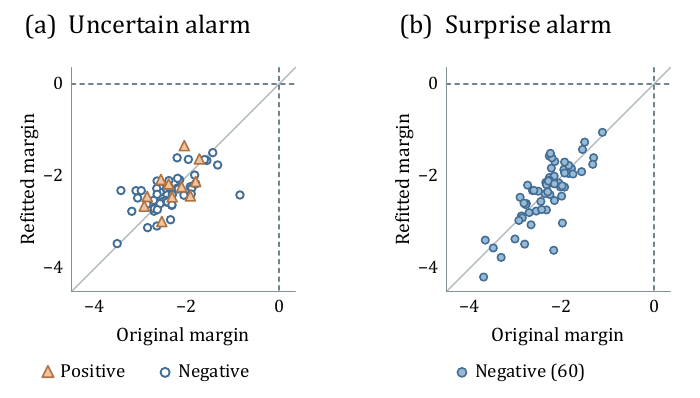}
\caption{\textbf{Rare-affect alarm margins.}
(a) Uncertainty. (b) Surprise. Margins are scores minus their cutoffs.}
\label{fig:affect-reference-audit}
\end{figure}

\FloatBarrier
At their saved thresholds, the original and refitted rare-class alarms made no positive calls on the 62 uncertainty clips. For surprise, the strict training set contained one positive clip; all 60 eligible test clips were negative, with zero false positives from either alarm (Fig.~\ref{fig:affect-reference-audit}).

Fig.~\ref{fig:affect-reference-audit} compares the original and refitted neural alarm margins for uncertainty and surprise; discrimination and readout agreement are reported in Fig.~\ref{fig:affect-release-sensitivity}c,d.

\FloatBarrier
\Needspace{115pt}
\subsection{EEG-Only Encoder Comparison}
\label{sec:eeg-encoder-supp}
\noindent\textbf{EEG encoders.} Using the same graph decoder architecture, we compare engineered EEG features with three open EEG encoders (Table~\ref{tab:eeg}). With 64 scalp channels, relation macro F1 reached 0.0878 for engineered features, 0.0885 for CBraMod, and 0.0892 for LaBraM. Engineered scalp features yielded the lowest intensity MAE among scalp-only systems, while affect macro F1 varied by less than 0.002 across all rows. The 69-row engineered input and the 64-channel scalp-only systems are distinguished explicitly.

\begin{table}[!htbp]
\centering
\caption{\textbf{EEG-only graph prediction.} Mean $\pm$ SD over three seeds; affect and relation use macro F1. Eng. = engineered.}
\label{tab:eeg}
\seciPurple
\seciTableStyle
\setlength{\tabcolsep}{11pt}
\fontsize{9.55}{11.8}\selectfont\renewcommand{\arraystretch}{1.29}
\begin{tabularx}{\linewidth}{>{\raggedright\arraybackslash}Xrrrr}
\toprule
\rowcolor{seciHead}
\textbf{System} & \textbf{\shortstack[r]{Time\\IoU $\uparrow$}} & \textbf{\shortstack[r]{Affect\\F1 $\uparrow$}} & \textbf{\shortstack[r]{Int.\\MAE $\downarrow$}} & \textbf{\shortstack[r]{Rel.\\F1 $\uparrow$}} \\
\midrule
Eng. (69) & \seciStack{0.5735}{$\pm$0.0183} & \seciStack{0.0983}{$\pm$0.0022} & \seciStack{0.7844}{$\pm$0.0143} & \seciStack{0.0848}{$\pm$0.0033} \\
Eng. (64 scalp) & \seciStack{0.5629}{$\pm$0.0001} & \seciStack{0.0985}{$\pm$0.0010} & \seciStack{0.7948}{$\pm$0.0428} & \seciStack{0.0878}{$\pm$0.0007} \\
CBraMod & \seciStack{0.5629}{$\pm$0.0000} & \seciStack{0.0982}{$\pm$0.0020} & \seciStack{0.8168}{$\pm$0.0241} & \seciStack{0.0885}{$\pm$0.0015} \\
EEGPT & \seciStack{0.5599}{$\pm$0.0053} & \seciStack{0.0969}{$\pm$0.0037} & \seciStack{0.8163}{$\pm$0.0250} & \seciStack{0.0854}{$\pm$0.0053} \\
LaBraM & \seciStack{0.5629}{$\pm$0.0000} & \seciStack{0.0988}{$\pm$0.0002} & \seciStack{0.8388}{$\pm$0.0073} & \seciStack{0.0892}{$\pm$0.0017} \\
\bottomrule
\end{tabularx}
\par\vspace{2pt}{\raggedright\fontsize{8.5}{10.2}\selectfont Only the 69-row input includes non-scalp rows.\par}
\end{table}

\FloatBarrier
\Needspace{100pt}
\subsection{Fusion and Component Comparisons}
\label{sec:fusion-extra}
\noindent\textbf{Fusion in the original models.} Using the original full-width fMRI inputs and training objectives, we evaluated the earlier encoder and fusion configurations separately from the controlled refits. On 1,620 paired test recordings, adding the 69-row engineered EEG input to temporal fMRI increased mean relation macro F1 from 0.0843 to 0.0903, with gains in two of three seeds. Relation micro F1 changed from 0.3968 to 0.3767 and temporal presence IoU from 0.5969 to 0.5634 (Table~\ref{tab:fusion}). The CBraMod adapter increased mean relation micro F1 from 0.3380 to 0.3659.

In the paired scalp-only refits, removing the five auxiliary rows increased pooled relation F1 over all distinct pairs from 0.1561 to 0.1890 for EEG alone, with the increase attributable to one seed. For fusion, the corresponding scores were 0.2207 and 0.2212, with two of three seeds scoring lower after removal. Fusion relation macro F1 increased in all three seeds, from 0.0605 to 0.0617 on average (Table~\ref{tab:scalp-control}). These comparisons characterize the metric- and seed-dependent effects of the input rows.

\begin{table}[!htbp]
\centering
\caption{\textbf{Fusion and fMRI-only graph prediction.} Mean $\pm$ SD over three seeds; relations use reference co-present pairs.}
\label{tab:fusion}
\seciPurple
\seciTableStyle
\setlength{\tabcolsep}{14pt}
\fontsize{9.55}{11.8}\selectfont\renewcommand{\arraystretch}{1.29}
\begin{tabularx}{\linewidth}{>{\raggedright\arraybackslash}Xrrr}
\toprule
\rowcolor{seciHead}
\textbf{System} & \textbf{\shortstack[r]{Time\\IoU}} & \textbf{\shortstack[r]{Rel.\\macro}} & \textbf{\shortstack[r]{Rel.\\micro}} \\
\midrule
Temporal fMRI & \seciStack{0.5969}{$\pm$0.0560} & \seciStack{0.0843}{$\pm$0.0083} & \seciStack{0.3968}{$\pm$0.0421} \\
\midrule[0.3pt]
\rowcolor{seciBand} NeuroSECI (temp.) & \seciStack{0.5634}{$\pm$0.0057} & \seciStack{0.0903}{$\pm$0.0030} & \seciStack{0.3767}{$\pm$0.0661} \\
NeuroSECI (mom.) & \seciStack{0.5812}{$\pm$0.0269} & \seciStack{0.0854}{$\pm$0.0027} & \seciStack{0.4040}{$\pm$0.0743} \\
CBraMod (frozen) & \seciStack{0.5675}{$\pm$0.0001} & \seciStack{0.0866}{$\pm$0.0018} & \seciStack{0.3380}{$\pm$0.0042} \\
CBraMod (adapter) & \seciStack{0.5644}{$\pm$0.0052} & \seciStack{0.0863}{$\pm$0.0009} & \seciStack{0.3659}{$\pm$0.0524} \\
EEGPT & \seciStack{0.6008}{$\pm$0.0555} & \seciStack{0.0793}{$\pm$0.0042} & \seciStack{0.3285}{$\pm$0.0699} \\
\bottomrule
\end{tabularx}
\end{table}

\noindent\textbf{Component ablations.} With shared initialization, removing cross-viewer alignment or input-dependence regularization increased temporal presence IoU from 0.5474 to 0.6663 or 0.6612, respectively, while relation macro F1 decreased from 0.0915 to 0.0769 or 0.0752. Removing balanced sampling increased affect macro F1 from 0.0910 to 0.0964 in this single-seed comparison (Table~\ref{tab:abl}).

\begin{table}[!htbp]
\centering
\caption{\textbf{NeuroSECI component ablations.} Shared seed and initialization; Align./Dep./Bal./Smooth. denote alignment, input-dependence, balanced sampling, and label smoothing.}
\label{tab:abl}
\seciPurple
\seciTightTable
\setlength{\tabcolsep}{13pt}
\begin{tabularx}{\linewidth}{>{\raggedright\arraybackslash}X>{\columncolor{seciBand}}rrrrr}
\toprule
\rowcolor{seciHead}
\textbf{Metric} & \textbf{Full} & \textbf{\shortstack[r]{w/o\\Align.}} & \textbf{\shortstack[r]{w/o\\Dep.}} & \textbf{\shortstack[r]{w/o\\Bal.}} & \textbf{\shortstack[r]{w/o\\Smooth.}} \\
\midrule
Presence F1 & 0.7363 & 0.8102 & 0.8080 & 0.7472 & 0.7403 \\
Time IoU & 0.5474 & 0.6663 & 0.6612 & 0.5674 & 0.5537 \\
Affect macro F1 & 0.0910 & 0.0914 & 0.0914 & 0.0964 & 0.0895 \\
Rel. macro F1 & 0.0915 & 0.0769 & 0.0752 & 0.0898 & 0.0872 \\
Rel. micro F1 & 0.3579 & 0.3633 & 0.3735 & 0.3448 & 0.3708 \\
\bottomrule
\end{tabularx}
\end{table}

\Needspace{96pt}
\subsection{Recording Exchange Across Decoders and Input Modalities}
\label{sec:bench-exchange-supp}
Table~\ref{tab:bench-exchange-full} separates changes in accuracy from changes in the chosen direction. The prior has no neural input. Each fitted decoder uses its own frozen validation-selected checkpoint for each seed and input modality. NeuroSECI throughout these three tables denotes the controlled refit. The original checkpoint results are reported in Table~\ref{tab:hv-replay}.

\begin{table}[!htbp]
\centering
\caption{\textbf{Recording exchange on 497 machine-reference direction choices.} Overall accuracy gives the mean and sample SD across three seeds. The last two columns give matched/exchanged accuracy within each relation type.}\label{tab:bench-exchange-full}
\seciPurple\seciTableStyle
\setlength{\tabcolsep}{3.8pt}
\begin{tabularx}{\textwidth}{>{\raggedright\arraybackslash}Xrrrrrrr}
\toprule
\rowcolor{seciHead} & \multicolumn{2}{c}{\textbf{Accuracy (\%)}} & \multicolumn{2}{c}{\textbf{Difference (pp)}} & \textbf{Changed} & \multicolumn{2}{c}{\textbf{Matched/exchanged (\%)}} \\
\rowcolor{seciHead}\textbf{Decoder} & \textbf{Matched} & \textbf{Exchanged} & \textbf{Difference} & \textbf{95\% interval} & \textbf{choice (\%)} & \textbf{Comm. (468)} & \textbf{Attention (29)} \\
\midrule
Training prior & $77.46$ & $77.46$ & $0.00$ & $[0.00,\,0.00]$ & $0.00$ & $77.99\,/\,77.99$ & $68.97\,/\,68.97$ \\
\midrule[0.3pt]
\rowcolor{seciGroup}\multicolumn{8}{l}{\textbf{EEG}} \\
Logistic regression & $76.59\mathord{\pm}0.41$ & $76.21\mathord{\pm}0.05$ & $+0.39$ & $[-0.36,\,1.24]$ & $3.21$ & $77.45\,/\,76.98$ & $62.84\,/\,63.77$ \\
\rowcolor{seciBand}MLP & $77.41\mathord{\pm}0.10$ & $77.43\mathord{\pm}0.06$ & $-0.02$ & $[-0.11,\,0.06]$ & $0.16$ & $77.96\,/\,77.99$ & $68.58\,/\,68.26$ \\
TCN & $76.89\mathord{\pm}0.61$ & $76.93\mathord{\pm}0.45$ & $-0.03$ & $[-0.41,\,0.32]$ & $1.56$ & $77.99\,/\,77.98$ & $59.20\,/\,59.93$ \\
\rowcolor{seciBand}Transformer & $76.96\mathord{\pm}0.24$ & $76.94\mathord{\pm}0.34$ & $+0.02$ & $[-0.37,\,0.38]$ & $1.53$ & $77.84\,/\,77.79$ & $62.84\,/\,63.31$ \\
NeuroSECI refit & $77.36\mathord{\pm}0.10$ & $77.37\mathord{\pm}0.09$ & $0.00$ & $[-0.04,\,0.03]$ & $0.05$ & $77.99\,/\,77.99$ & $67.24\,/\,67.30$ \\
\midrule[0.3pt]
\rowcolor{seciGroup}\multicolumn{8}{l}{\textbf{fMRI}} \\
Logistic regression & $67.54\mathord{\pm}4.16$ & $68.13\mathord{\pm}4.55$ & $-0.59$ & $[-1.43,\,0.39]$ & $6.55$ & $68.49\,/\,69.04$ & $52.11\,/\,53.35$ \\
\rowcolor{seciBand}MLP & $77.06\mathord{\pm}0.64$ & $76.92\mathord{\pm}0.48$ & $+0.14$ & $[-0.22,\,0.54]$ & $0.98$ & $77.99\,/\,77.99$ & $62.07\,/\,59.58$ \\
TCN & $76.68\mathord{\pm}1.07$ & $76.50\mathord{\pm}0.55$ & $+0.18$ & $[-0.25,\,0.61]$ & $2.13$ & $77.43\,/\,77.69$ & $64.56\,/\,57.22$ \\
\rowcolor{seciBand}Transformer & $75.65\mathord{\pm}1.30$ & $75.57\mathord{\pm}1.39$ & $+0.09$ & $[-0.49,\,0.64]$ & $3.32$ & $76.67\,/\,76.60$ & $59.20\,/\,58.84$ \\
NeuroSECI refit & $77.33\mathord{\pm}0.12$ & $77.35\mathord{\pm}0.10$ & $-0.02$ & $[-0.12,\,0.07]$ & $0.18$ & $77.99\,/\,77.99$ & $66.67\,/\,67.03$ \\
\midrule[0.3pt]
\rowcolor{seciGroup}\multicolumn{8}{l}{\textbf{EEG + fMRI}} \\
Logistic regression & $67.87\mathord{\pm}0.93$ & $68.25\mathord{\pm}1.98$ & $-0.37$ & $[-1.97,\,1.14]$ & $13.84$ & $68.68\,/\,69.07$ & $54.79\,/\,54.87$ \\
\rowcolor{seciBand}MLP & $77.42\mathord{\pm}0.17$ & $77.44\mathord{\pm}0.10$ & $-0.02$ & $[-0.11,\,0.06]$ & $0.16$ & $78.03\,/\,78.02$ & $67.62\,/\,68.16$ \\
TCN & $75.36\mathord{\pm}2.77$ & $75.89\mathord{\pm}1.92$ & $-0.52$ & $[-1.16,\,0.09]$ & $3.70$ & $76.33\,/\,76.83$ & $59.77\,/\,60.63$ \\
\rowcolor{seciBand}Transformer & $77.36\mathord{\pm}0.23$ & $77.08\mathord{\pm}0.17$ & $+0.28$ & $[-0.01,\,0.59]$ & $0.94$ & $77.90\,/\,77.86$ & $68.77\,/\,64.42$ \\
NeuroSECI refit & $77.32\mathord{\pm}0.05$ & $77.40\mathord{\pm}0.06$ & $-0.08$ & $[-0.20,\,0.01]$ & $0.13$ & $77.99\,/\,77.99$ & $66.48\,/\,67.77$ \\
\bottomrule
\end{tabularx}
\par\smallskip{\raggedright\footnotesize Each of 263 within-viewer, within-episode shifts receives equal weight. Changed choice is the percentage of swaps that alter the preferred direction or tie status. Intervals use 5,000 paired resamples of ten-clip blocks within the three test episodes.\par}
\end{table}

Tables~\ref{tab:bench-human-direction} and~\ref{tab:bench-human-dyad} separate forced direction choice from detection of a directed event. A direction question requires a unique direction under both scoring references. Dyad F1 also includes determinate absences or events in both directions. Each comparison keeps the recorded actor pair and time bin fixed.

\begin{table}[!htbp]
\centering
\caption{\textbf{Direction choices on the two human-reviewed subsets.} Within each subset, machine and human references score the same predictions. Accuracy entries give matched/exchanged percentages. The difference and paired 95\% interval, both in percentage points, use the human reference.}\label{tab:bench-human-direction}
\seciTeal\seciTableStyle
\setlength{\tabcolsep}{2.25pt}\renewcommand{\arraystretch}{1.12}
\begin{tabularx}{\textwidth}{>{\raggedright\arraybackslash}Xrrrrrrrr}
\toprule
\rowcolor{seciHead} & \multicolumn{4}{c}{\textbf{R3 shared queries (21 clips)}} & \multicolumn{4}{c}{\textbf{R4 identity-checked queries (27 clips)}} \\
\rowcolor{seciHead}\textbf{Decoder} & \textbf{Machine} & \textbf{Human} & \textbf{Diff.} & \textbf{95\% interval} & \textbf{Machine} & \textbf{Human} & \textbf{Diff.} & \textbf{95\% interval} \\
\midrule
Training prior & $80.95\,/\,80.95$ & $52.38\,/\,52.38$ & $0.00$ & $[0.00,\,0.00]$ & $85.19\,/\,85.19$ & $59.26\,/\,59.26$ & $0.00$ & $[0.00,\,0.00]$ \\
\midrule[0.3pt]
\rowcolor{seciGroup}\multicolumn{9}{l}{\textbf{EEG}} \\
Logistic regression & $75.93\,/\,75.55$ & $54.23\,/\,52.74$ & $+1.49$ & $[-2.99,\,6.97]$ & $82.10\,/\,83.49$ & $59.88\,/\,58.88$ & $+0.99$ & $[-2.96,\,5.38]$ \\
\rowcolor{seciBand}MLP & $78.31\,/\,79.16$ & $53.44\,/\,53.59$ & $-0.15$ & $[-2.20,\,1.66]$ & $84.57\,/\,84.53$ & $59.88\,/\,59.91$ & $-0.03$ & $[-1.11,\,1.13]$ \\
TCN & $72.49\,/\,73.31$ & $60.85\,/\,59.18$ & $+1.67$ & $[-2.21,\,5.82]$ & $77.98\,/\,78.22$ & $66.46\,/\,66.13$ & $+0.33$ & $[-0.38,\,1.33]$ \\
\rowcolor{seciBand}Transformer & $73.28\,/\,77.83$ & $53.70\,/\,54.87$ & $-1.17$ & $[-5.14,\,2.18]$ & $81.89\,/\,83.00$ & $61.32\,/\,61.18$ & $+0.14$ & $[-1.84,\,2.10]$ \\
NeuroSECI refit & $80.42\,/\,79.05$ & $52.91\,/\,54.28$ & $-1.37$ & $[-3.32,\,-0.02]$ & $85.19\,/\,84.86$ & $59.26\,/\,59.58$ & $-0.32$ & $[-0.97,\,-0.02]$ \\
\midrule[0.3pt]
\rowcolor{seciGroup}\multicolumn{9}{l}{\textbf{fMRI}} \\
Logistic regression & $62.96\,/\,67.99$ & $54.50\,/\,53.90$ & $+0.60$ & $[-6.88,\,7.45]$ & $75.93\,/\,76.73$ & $64.81\,/\,62.80$ & $+2.02$ & $[-3.07,\,8.10]$ \\
\rowcolor{seciBand}MLP & $80.69\,/\,79.28$ & $55.82\,/\,53.81$ & $+2.01$ & $[-1.06,\,7.29]$ & $84.16\,/\,84.18$ & $60.29\,/\,60.27$ & $+0.02$ & $[-0.91,\,1.13]$ \\
TCN & $75.13\,/\,73.76$ & $56.61\,/\,58.05$ & $-1.44$ & $[-6.27,\,2.82]$ & $81.89\,/\,79.77$ & $62.55\,/\,64.19$ & $-1.64$ & $[-4.31,\,0.20]$ \\
\rowcolor{seciBand}Transformer & $75.66\,/\,77.13$ & $52.91\,/\,53.67$ & $-0.76$ & $[-2.48,\,0.55]$ & $81.48\,/\,82.73$ & $60.49\,/\,60.94$ & $-0.45$ & $[-1.78,\,0.56]$ \\
NeuroSECI refit & $74.07\,/\,73.93$ & $59.26\,/\,59.41$ & $-0.15$ & $[-1.02,\,0.46]$ & $80.25\,/\,80.49$ & $64.20\,/\,63.95$ & $+0.25$ & $[-0.62,\,1.29]$ \\
\midrule[0.3pt]
\rowcolor{seciGroup}\multicolumn{9}{l}{\textbf{EEG + fMRI}} \\
Logistic regression & $70.11\,/\,70.10$ & $64.81\,/\,53.23$ & $+11.59$ & $[2.99,\,21.96]$ & $79.01\,/\,77.91$ & $70.37\,/\,61.36$ & $+9.01$ & $[2.80,\,17.49]$ \\
\rowcolor{seciBand}MLP & $79.10\,/\,79.39$ & $52.65\,/\,52.64$ & $+0.01$ & $[-0.79,\,0.99]$ & $84.36\,/\,84.55$ & $60.08\,/\,59.89$ & $+0.19$ & $[-0.20,\,0.88]$ \\
TCN & $74.87\,/\,76.46$ & $55.29\,/\,55.69$ & $-0.40$ & $[-5.87,\,5.62]$ & $80.25\,/\,81.79$ & $61.73\,/\,62.08$ & $-0.35$ & $[-4.92,\,4.80]$ \\
\rowcolor{seciBand}Transformer & $78.31\,/\,78.63$ & $53.44\,/\,52.97$ & $+0.47$ & $[-2.29,\,3.41]$ & $84.16\,/\,84.61$ & $60.29\,/\,59.76$ & $+0.53$ & $[-0.17,\,1.80]$ \\
NeuroSECI refit & $80.95\,/\,80.47$ & $52.38\,/\,52.86$ & $-0.48$ & $[-1.30,\,0.00]$ & $85.19\,/\,85.13$ & $59.26\,/\,59.31$ & $-0.05$ & $[-0.12,\,0.00]$ \\
\bottomrule
\end{tabularx}
\par\smallskip{\raggedright\footnotesize The subsets share 16 queries. Each clip receives equal weight after averaging over eligible viewers. Ties receive half credit. Intervals condition on the observed episodes, seeds and viewers and are unadjusted for multiple comparisons.\par}
\end{table}

\begin{table}[!htbp]
\centering
\caption{\textbf{Human-scored F1 for directed events on shared actor pairs.} Entries give matched/exchanged F1. Each column names the relation and number of eligible clips. A clip contributes one queried pair and time bin.}\label{tab:bench-human-dyad}
\seciTeal\seciTableStyle
\setlength{\tabcolsep}{5.2pt}\renewcommand{\arraystretch}{1.12}
\begin{tabularx}{\textwidth}{>{\raggedright\arraybackslash}Xrrrr}
\toprule
\rowcolor{seciHead} & \multicolumn{2}{c}{\textbf{R3 shared queries}} & \multicolumn{2}{c}{\textbf{R4 identity-checked queries}} \\
\rowcolor{seciHead}\textbf{Decoder} & \textbf{Attention (37)} & \textbf{Communication (34)} & \textbf{Attention (16)} & \textbf{Communication (25)} \\
\midrule
Training prior & $0.4706\,/\,0.4706$ & $0.6207\,/\,0.6207$ & $0.5432\,/\,0.5432$ & $0.6829\,/\,0.6829$ \\
\midrule[0.3pt]
\rowcolor{seciGroup}\multicolumn{5}{l}{\textbf{EEG}} \\
Logistic regression & $0.5533\,/\,0.5563$ & $0.5593\,/\,0.5514$ & $0.6095\,/\,0.6078$ & $0.7148\,/\,0.7133$ \\
\rowcolor{seciBand}MLP & $0.4564\,/\,0.4215$ & $0.5936\,/\,0.5790$ & $0.3749\,/\,0.4075$ & $0.6569\,/\,0.6473$ \\
TCN & $0.6087\,/\,0.5967$ & $0.5736\,/\,0.5795$ & $0.6927\,/\,0.6880$ & $0.6940\,/\,0.6877$ \\
\rowcolor{seciBand}Transformer & $0.5518\,/\,0.5258$ & $0.5685\,/\,0.5877$ & $0.5762\,/\,0.5458$ & $0.6371\,/\,0.6548$ \\
NeuroSECI refit & $0.3700\,/\,0.3772$ & $0.5845\,/\,0.5822$ & $0.3509\,/\,0.3647$ & $0.6520\,/\,0.6597$ \\
\midrule[0.3pt]
\rowcolor{seciGroup}\multicolumn{5}{l}{\textbf{fMRI}} \\
Logistic regression & $0.4865\,/\,0.4646$ & $0.5787\,/\,0.5694$ & $0.5318\,/\,0.5407$ & $0.7297\,/\,0.7410$ \\
\rowcolor{seciBand}MLP & $0.5870\,/\,0.5873$ & $0.5676\,/\,0.5569$ & $0.6605\,/\,0.6628$ & $0.6836\,/\,0.6833$ \\
TCN & $0.5392\,/\,0.5463$ & $0.5836\,/\,0.5759$ & $0.6155\,/\,0.6121$ & $0.6917\,/\,0.7004$ \\
\rowcolor{seciBand}Transformer & $0.5267\,/\,0.5383$ & $0.5716\,/\,0.5754$ & $0.6239\,/\,0.6074$ & $0.6727\,/\,0.6829$ \\
NeuroSECI refit & $0.5634\,/\,0.5610$ & $0.5655\,/\,0.5665$ & $0.6216\,/\,0.6169$ & $0.7064\,/\,0.7061$ \\
\midrule[0.3pt]
\rowcolor{seciGroup}\multicolumn{5}{l}{\textbf{EEG + fMRI}} \\
Logistic regression & $0.4790\,/\,0.4668$ & $0.5816\,/\,0.5659$ & $0.5531\,/\,0.5476$ & $0.7243\,/\,0.7277$ \\
\rowcolor{seciBand}MLP & $0.5287\,/\,0.5280$ & $0.5834\,/\,0.5827$ & $0.5602\,/\,0.5536$ & $0.6649\,/\,0.6684$ \\
TCN & $0.4969\,/\,0.5007$ & $0.5537\,/\,0.5589$ & $0.4978\,/\,0.4763$ & $0.6808\,/\,0.6898$ \\
\rowcolor{seciBand}Transformer & $0.5262\,/\,0.5273$ & $0.5836\,/\,0.5726$ & $0.5726\,/\,0.5587$ & $0.6669\,/\,0.6673$ \\
NeuroSECI refit & $0.5941\,/\,0.5945$ & $0.5803\,/\,0.5776$ & $0.6937\,/\,0.6822$ & $0.6788\,/\,0.6667$ \\
\bottomrule
\end{tabularx}
\par\smallskip{\raggedright\footnotesize F1 pools positive calls and human labels over both directions and eligible recordings. We compute F1 separately for each of 100 exchanges before averaging across exchanges and training seeds. R4 columns include all eligible identity-checked queries in that follow-up.\par}
\end{table}

\FloatBarrier
\subsection{Graph Prediction by Training Seed}
\label{sec:bench-seeds}
Table~\ref{tab:bench-by-seed} gives the individual runs behind Table~\ref{tab:graph}. The \seciHFdir{benchmarks/decoder-comparison}{decoder comparison} provides full-precision scores in \texttt{graph-by-seed.csv}, including the corresponding recording exchanges.

\begin{table}[!htbp]
\centering
\caption{\textbf{Graph prediction by training seed on the matched recordings.}
Each row gives scores for one decoder and seed on the same 810 held-out clips. The final three columns use both modalities.}
\label{tab:bench-by-seed}
\seciPurple\seciTableStyle
\setlength{\tabcolsep}{2.2pt}
\begin{tabularx}{\textwidth}{l r *{6}{>{\raggedleft\arraybackslash}X}}
\toprule
\rowcolor{seciHead} & & \multicolumn{3}{c}{\textbf{Relation macro F1}} & \multicolumn{3}{c}{\textbf{Joint input}} \\
\rowcolor{seciHead}\textbf{Decoder} & \textbf{Seed} & \textbf{EEG} & \textbf{fMRI} & \textbf{\shortstack[r]{EEG +\\ fMRI}} & \textbf{\shortstack[r]{Relation\\ micro F1}} & \textbf{\shortstack[r]{Affect\\ macro F1}} & \textbf{\shortstack[r]{Actor time\\ IoU}} \\
\midrule
Logistic regression & 20261121 & 0.0899 & 0.0839 & 0.0852 & 0.3498 & 0.0972 & 0.6501 \\
 & 20261122 & 0.0892 & 0.0823 & 0.0841 & 0.3154 & 0.0989 & 0.6512 \\
 & 20261123 & 0.0895 & 0.0787 & 0.0842 & 0.3423 & 0.0999 & 0.6569 \\
\midrule[0.3pt]
\rowcolor{seciBand} MLP & 20261121 & 0.0873 & 0.0907 & 0.0885 & 0.3698 & 0.0974 & 0.6489 \\
\rowcolor{seciBand}  & 20261122 & 0.0914 & 0.0864 & 0.0884 & 0.3384 & 0.0960 & 0.6646 \\
\rowcolor{seciBand}  & 20261123 & 0.0898 & 0.0897 & 0.0871 & 0.3694 & 0.0954 & 0.6647 \\
\midrule[0.3pt]
TCN & 20261121 & 0.0918 & 0.0874 & 0.0784 & 0.4022 & 0.0999 & 0.6607 \\
 & 20261122 & 0.0898 & 0.0887 & 0.0912 & 0.3331 & 0.0976 & 0.6121 \\
 & 20261123 & 0.0895 & 0.0890 & 0.0877 & 0.3602 & 0.0970 & 0.5488 \\
\midrule[0.3pt]
\rowcolor{seciBand} Transformer & 20261121 & 0.0862 & 0.0961 & 0.0891 & 0.3579 & 0.0929 & 0.6273 \\
\rowcolor{seciBand}  & 20261122 & 0.0888 & 0.0937 & 0.0927 & 0.4111 & 0.0950 & 0.6602 \\
\rowcolor{seciBand}  & 20261123 & 0.0905 & 0.0913 & 0.0857 & 0.3331 & 0.0980 & 0.5758 \\
\midrule[0.3pt]
NeuroSECI refit & 20261121 & 0.0900 & 0.0910 & 0.0882 & 0.3350 & 0.0889 & 0.6323 \\
 & 20261122 & 0.0906 & 0.0907 & 0.0911 & 0.3362 & 0.0942 & 0.5525 \\
 & 20261123 & 0.0790 & 0.0843 & 0.0876 & 0.2820 & 0.0982 & 0.5875 \\
\bottomrule
\end{tabularx}
\end{table}

\Needspace{90pt}
\section{Reconstruction Controls and Examples}\label{appindex:B}
\subsection{Visual Semantic Evaluator Control}
\label{sec:visual-judge}

We tested whether an automated evaluator could distinguish a reconstruction's viewed source from a different source. Qwen2.5-Omni-7B received two videos at one frame per second with audio disabled. It rated preservation of each visible attribute as contradicted (0), partial (1) or preserved (2), with an option for unobservable attributes. This model is independent of the graph critic used during cycle training, but it also belongs to the model family used to annotate the source videos.

We used the 32 CogVideoX-2B outputs with corrected intensity inputs for each cycle setting. For the reference exchange, we kept each cycle-trained output fixed and advanced its source clip by 16 positions in the ordered set, wrapping at the end. Every output was then compared with a different four-second segment from the same episode. We verified the source video for every exchange. Table~\ref{tab:judge-check} reports all four attributes. The evaluator gave the maximum score for actor count, visible affect and social interaction in every condition, including all 32 exchanged pairs. These ratings cannot distinguish source-specific preservation of the three attributes on this panel.

\begin{table}[!htbp]
\centering
\caption{\textbf{Visual evaluator control.} Mean ratings (0--2) on 32 paired videos; only the reference changes in Exch.}
\label{tab:judge-check}
\seciTeal
\seciTableStyle
\setlength{\tabcolsep}{19pt}
\begin{tabularx}{\linewidth}{>{\raggedright\arraybackslash}Xrrr}
\toprule
\rowcolor{seciHead}
 & \textbf{Cycle off} & \multicolumn{2}{c}{\textbf{Cycle on}} \\
\cmidrule(lr){3-4}
\rowcolor{seciGroup}
\textbf{Attribute} & \textbf{Viewed} & \textbf{Viewed} & \textbf{Exch.} \\
\midrule
Actor count & 2.0000 & 2.0000 & 2.0000 \\
Visible affect & 2.0000 & 2.0000 & 2.0000 \\
Social interaction & 2.0000 & 2.0000 & 2.0000 \\
Visible speaking & 1.4063 & 1.3438 & 1.2813 \\
\bottomrule
\end{tabularx}
\end{table}
\subsection{Qualitative Graph-Conditioned Reconstructions}
\label{sec:graph-generation-qualitative}
With corrected intensity inputs, graph consistency training on the 2B backbone increased DINOv2 similarity for 26 of 32 consecutive S07E10 test clips, increased latent cosine similarity for 30, and decreased latent MSE for 31 (Table~\ref{tab:cycle}). \seciHFdir{resources/online-02}{Online Resource~2} indexes all five evaluation frames for 18 of these clips.

The earlier dual-backbone comparison included the first 27 clips from the same episode with complete outputs under all four conditions and shared participant and sampling seed per target. Cycle training increased mean DINOv2 similarity by 0.0286 for 2B and 0.0012 for 5B. The 5B backbone achieved higher mean similarity in both settings. Similarity improved on 20 of 27 clips for 2B and 13 for 5B, including ten clips for both backbones (\seciHFdir{resources/online-04}{Online Resource~4}).

Fig.~\ref{fig:recon-5b} illustrates the relationship between visual similarity and event fidelity. In clip 002517, two men sit side by side, and the man on the right looks down in both videos. In clip 002532, people gather around an object in both sequences, but the model railway on the floor becomes a colorful construction on a table.

\subsection{Spatial Retrieval Examples}
\label{sec:spatial-examples}
The spatial pathway isolates the effect of visual input selection. With a fixed sampling seed per target, directly supplying spatial features from eight validation clips yielded mean viewed-source similarity of 0.822, compared with 0.189 after exchanging the features. All eight targets scored higher with their own features; in both conditions every output was closest to the clip supplying its spatial features (Fig.~\ref{fig:recon-ranks}c).

For neural retrieval, we exchanged recordings in 12 within-viewer, within-episode pairs of validation clips. The 24 targets retained their sampling seeds under the original and frequency-adjusted retrieval rules, yielding 96 videos. Evaluation ranked the 24 viewed sources by mean five-frame DINOv2 similarity (Table~\ref{tab:recon-control}). The viewed source never ranked first under matched recordings for either rule. Matched similarity exceeded exchanged similarity on 14 of 24 targets under the original rule and 12 of 24 under the adjusted rule, with median matched-source rank 12 under both rules. Among these targets with higher similarity, seven of 14 and six of 12, respectively, also ranked their viewed source higher (Fig.~\ref{fig:recon-ranks}d). The 95\% bootstrap intervals for mean matched advantage were $[-0.0218,0.0217]$ and $[-0.0342,0.0156]$, respectively; exact two-sided sign-flip tests across the 12 pairs gave $p=0.938$ and $p=0.503$ (Fig.~\ref{fig:recon-ranks}a,b).

Fig.~\ref{fig:recon-scenes} illustrates the effect of selected references, with face boxes and gestures obtained through model-assisted frame inspection. Panels (a,b) show the two highest matched scores among targets with a matched advantage of at least 0.05. Clip 002260 retains two people in a kitchen but replaces an action over a paper bag with a seated conversation. Clip 007782 depicts a woman without a visible partner at the midpoint, whereas the matched reconstruction seats two people opposite each other. Both viewed sources ranked fourth. Panels (b,c) select the same training reference (002123) under matched recordings, producing different versions of its caf\'e table with different seeds. In (c), matched and exchanged recordings select the same reference with the same seed and produce identical outputs. Panel (d) shows the only top-1 hit under exchanged input: similarity for clip 002388 increased from 0.193 to 0.334, moving the viewed source from thirteenth to first. \seciHFdir{resources/online-03}{Online Resource~3} lists the donor IDs and ranks for the four cases.

\Needspace{90pt}
\section{Event Readouts from the Reference Model}\label{appindex:C}
\label{sec:benchmark-readouts}

\subsection{Coarse and Directed Event Readouts}
Table~\ref{tab:event-readouts} uses the same 810 clips for each input modality before task-specific eligibility checks. The coarse tasks ask whether a clip contains multiple actors and whether a bin contains speech or any directed relation. The prior uses training frequencies, with separate time-bin frequencies for speech and relations. For valence, we retain actor--bins annotated exclusively as neutral, positive (joy or amusement) or negative (sadness, anger, fear or anxiety, or disgust). Attention direction compares the two orientations of a co-present actor pair when only one is labelled. Timing compares active and inactive bins of the same directed relation while both actors are present. Only 20 clips contain an eligible track with a change in status. We exchanged predictions by half an episode within each viewer and resampled contiguous ten-clip blocks within each test episode for paired intervals.

\begin{table}[!htbp]
\centering
\caption{\textbf{Event readouts on held-out episodes.} AUC = AUROC; F1 = macro F1; Acc. = accuracy; Conc. = concordance.}
\label{tab:event-readouts}
\seciPurple
\seciTightTable
\setlength{\tabcolsep}{11pt}
\begin{tabularx}{\linewidth}{>{\raggedright\arraybackslash}Xrrrrrr}
\toprule
\rowcolor{seciHead}
\textbf{Readout} & \textbf{N} & \textbf{Prior} & \textbf{EEG} & \textbf{fMRI} & \textbf{Fusion} & \textbf{Exch.} \\
\midrule
Multi-actor (AUC) & 810 & 0.500 & 0.473 & 0.523 & 0.546 & 0.496 \\
Speech (AUC) & 810 & 0.740 & 0.744 & 0.734 & 0.736 & 0.737 \\
Any rel. (AUC) & 810 & 0.665 & 0.660 & 0.647 & 0.665 & 0.673 \\
Valence (F1) & 788 & 0.280 & 0.117 & 0.283 & 0.195 & 0.194 \\
Attn. dir. (Acc.) & 41 & 0.734 & 0.578 & 0.693 & 0.674 & 0.674 \\
Rel. time (Conc.) & 20 & 0.693 & 0.586 & 0.633 & 0.656 & 0.646 \\
\bottomrule
\end{tabularx}
\par\vspace{2pt}{\raggedright\fontsize{8.5}{10.2}\selectfont Revised reference; neural scores average three seeds with equal stimulus weight across viewers.\par}
\end{table}

A separate linear ridge readout used the same paired clips and selected its penalty on the validation episodes. It used training-standardized EEG features and a fixed 483-dimensional signed projection of the fMRI features. With fMRI alone, its AUROC for detecting multiple actors was 0.624 with the matched recording and 0.596 after exchange. The difference was 0.028 with a 95\% block interval of $[-0.013,0.071]$. For speech, the bin-specific training frequencies already achieved an AUROC of 0.740. Across the five test bins, the fraction with annotated speech was 0.889, 0.925, 0.931, 0.922 and 0.553. Comparing clips only within the same episode and bin position reduced fusion speech AUROC from 0.736 to 0.517. Exchanged recordings gave 0.526 within those same strata. The bin index therefore explains part of the apparent speech discrimination.

\subsection{Stimulus-Based Timing Control}
We measured frame-to-frame grayscale change, mean luminance and audio level directly from the source clips. We fitted a separate ridge readout per viewer. EEG inputs summarized the 64 scalp channels and fMRI inputs summarized blocks of voxels in release order. CineBrain reports a four-second lag in its fMRI preprocessing \citep{gao2026cinebrain}. We tested nine offsets from $-3.2$ to $+6.4$ seconds relative to the released index, taking each window from a single acquisition run. Every offset used the same clips. Frame change on the validation set selected $-0.8$ seconds. At this offset, validation correlation was 0.324, compared with 0.323 at the released index.

\begin{table}[!htbp]
\centering
\caption{\textbf{Linear stimulus readouts (Pearson correlation).} Full: 801 clips; Window: 495 (6--17 min); Refit trains on this window; Exch. shifts by half a window.}
\label{tab:stimulus-readouts}
\seciPurple
\seciTableStyle
\setlength{\tabcolsep}{13pt}
\begin{tabularx}{\linewidth}{>{\raggedright\arraybackslash}Xrrrr}
\toprule
\rowcolor{seciHead}
\textbf{Input} & \textbf{Full} & \textbf{Window} & \textbf{Refit} & \textbf{Exch.} \\
\midrule
\rowcolor{seciGroup} \textbf{Frame change} &  &  &  &  \\
EEG & -0.030 & -0.032 & 0.006 & 0.042 \\
fMRI, released & 0.292 & 0.020 & 0.119 & 0.006 \\
fMRI, selected & 0.301 & 0.037 & 0.130 & -0.029 \\
\rowcolor{seciGroup} \textbf{Luminance} &  &  &  &  \\
EEG & -0.013 & -0.004 & -0.034 & -0.027 \\
fMRI, released & 0.038 & -0.099 & -0.100 & 0.057 \\
fMRI, selected & 0.042 & -0.102 & -0.097 & 0.045 \\
\rowcolor{seciGroup} \textbf{Sound level} &  &  &  &  \\
EEG & -0.025 & -0.052 & -0.031 & 0.012 \\
fMRI, released & 0.032 & 0.029 & 0.024 & -0.066 \\
fMRI, selected & 0.019 & 0.016 & 0.014 & -0.066 \\
\bottomrule
\end{tabularx}
\par\vspace{2pt}{\raggedright\fontsize{8.5}{10.2}\selectfont Correlations average viewers within episode, then episodes.\par}
\end{table}

The full-episode readout was sensitive to episode position. On 801 test clips the fMRI readout at the released index had a frame-change correlation of 0.292. Restricting evaluation to minutes 6 through 17 reduced it to 0.020. We then refitted the same readout within that narrative window as a follow-up. At the validation-selected offset, its frame-change correlation was 0.130 with matched recordings and $-0.029$ after exchange. The three episode correlations were 0.069, 0.168 and 0.153. The paired difference across episodes was 0.159 with a 95\% moving-block interval of $[0.032,0.276]$. Frame change includes camera motion and cuts. In the same narrative refit, the selected fMRI readout had correlations of $-0.097$ for luminance and 0.014 for sound level.

\subsection{Choices Between Similar Social Events}
\label{sec:event-choice-details}
We selected pairs from the same minute of the same held-out episode, within the narrative window, with equal actor counts and identical speech activity across the five bins. A pair had to differ in its nonempty affect sets while preserving its relation-type set, or differ in relation types while preserving its affect set. Actor identifiers were local to each clip. Within each episode and contrast type, we selected nonoverlapping pairs from the upper quartile of DINOv2 source similarity, taking the closest pair first. The resulting 21 affect pairs and ten relation pairs had median similarities of 0.937 and 0.892. Each recording was scored against both candidates using the predicted probabilities of the classes that distinguish them. A class could be present at any actor slot and time. We balanced the two possible source clips within each pair and averaged 100 within-viewer, within-episode shifts for the exchange control. Averaged over pairs, viewers and seeds, the fusion readout favored the same candidate for both recordings in 99.2\% of affect comparisons and all relation comparisons. On the same close pairs a linear readout fitted to original-video DINOv2 features also achieved single-query accuracy of 0.500 for both tasks. These 31 pairs contain 60 distinct clips. Seven appear in the human cohort, each in one annotator's assignment. The two clips in a pair were never both assigned in the original annotation exercise. For affect, accuracy was 50.00\% for the prior, 50.40\% for matched recordings and 50.00\% after exchange. For relations these values were 50.00\%, 50.00\% and 50.03\%. Section~\ref{app:human-blind-final} reports a subsequent blind comparison on all 31 pairs.

A second comparison changes one field within a clip. We reversed a communication or attention edge only when the reverse direction was unannotated over its entire interval. In the timing comparison, the relation moved by one bin with duration fixed. Both actors had to remain present, and the shift had to change at least one occupied and one unoccupied bin. We chose one eligible edit per clip and task by a fixed hash, before scoring. The recorded evidence text was held fixed so the comparison isolates the structured fields. All 497 direction edits and all 18 interval edits produced exactly the same graph description as the original. The text readout consequently ties those candidates. The structured readout scored the supplied actors, relation type and interval from the frozen edge and type probabilities. Averaging all admissible within-viewer, within-episode shifts gave the same direction accuracy as matched recordings in each seed. The training frequencies of directed edges by actor slot and bin gave 0.775 accuracy on that task. For the 18 timing choices, the prior scored 44.44\%, matched recordings 41.67\% and exchanged recordings 41.61\%.

\Needspace{90pt}
\section{Human Annotation Agreement and Held-Out References}\label{appindex:D}
\label{sec:human-reference}
R2 confirmed that fractional intervals in clips 000801 through 002989 were recorded in seconds and that other integer intervals used bin indices. Of the 79 clips with fractional intervals, 68 had all such endpoints on the 0.8-second grid. In 11 clips, some endpoints fell off the grid or beyond the four-second window. We retained their submitted values and excluded those records from the complete-record analysis. As a sensitivity check, we omitted the entire range of clip IDs from the paired analysis. This left 138 representative and 77 challenge clips. Affect F1 between annotators was 0.462 and 0.585, and relation-type F1 was 0.402 and 0.332. On the full jointly valid sample in Table~\ref{tab:human-agreement}, we also scored the revised machine annotations against each reader. For the representative clips, machine-to-reader positive F1 was 0.413 for affect and 0.322 for relation types against R1, and 0.526 and 0.456 against R2. For the challenge clips, the corresponding affect and relation scores were 0.392 and 0.379 against R1 and 0.512 and 0.491 against R2.

We also checked whether the events fit the actors' recorded presence intervals. Starting from the primary paired sample, we excluded a clip if either annotator recorded overlapping presence intervals for one actor, assigned affect or evidence outside that actor's presence, or placed a relation outside the joint presence of its two actors. Among the remaining 130 representative and 77 challenge clips, affect F1 was 0.467 and 0.602. Relation-type F1 was 0.409 and 0.358.

We scored the three saved fusion runs against each annotator separately on held-out episodes. Of the 90 assigned test clips, 79 had a valid complete reference from at least one annotator and 28 had two. On one further jointly assigned clip, R2 confirmed three people in the scene but supplied only a partial event description. We omitted this clip from R2's complete-record scores. Each clip received equal total weight across its viewers. We exchanged recordings by shifting the full sequence of 270 clips by 135 positions within the same viewer and episode before selecting clips with a human reference. Speech and relation presence give one binary decision per bin and actor multiplicity gives one per clip. In the representative sample, only 3 of R1's 40 clips and 3 of R2's 31 clips had fewer than two actors (Table~\ref{tab:human-replay}).

\begin{table}[!htbp]
\centering
\caption{\textbf{Human-referenced NeuroSECI replay.} Mean AUROC: matched (top), exchanged (bottom). Rec. = recordings.}
\label{tab:human-replay}
\seciTeal
\seciTightTable
\setlength{\tabcolsep}{14pt}
\begin{tabularx}{\linewidth}{>{\raggedright\arraybackslash}Xrrrrr}
\toprule
\rowcolor{seciHead}
\textbf{Sample} & \textbf{Clips} & \textbf{Rec.} & \textbf{\shortstack[r]{Multi-\\actor}} & \textbf{Speech} & \textbf{\shortstack[r]{Any\\relation}} \\
\midrule
R1 (rep.) & 40 & 82 & \seciPair{0.571}{0.430} & \seciPair{0.775}{0.772} & \seciPair{0.569}{0.570} \\
R2 (rep.) & 31 & 56 & \seciPair{0.673}{0.535} & \seciPair{0.541}{0.537} & \seciPair{0.532}{0.529} \\
R1 (chal.) & 19 & 33 & \seciPair{0.646}{0.532} & \seciPair{0.747}{0.756} & \seciPair{0.616}{0.622} \\
R2 (chal.) & 17 & 27 & \seciPair{0.618}{0.567} & \seciPair{0.619}{0.638} & \seciPair{0.517}{0.526} \\
\bottomrule
\end{tabularx}
\end{table}

\subsection{Sampling and Scope of the Third-Reader Review}
\label{sec:hv-provenance}
The sample contained 63 clips from S07E10, 74 from S09E10, and 63 from S11E10. Existing annotations covered both readers for 28 clips, R1 alone for 31, and R2 alone for 20. The other 121 clips needed both records. R1 supplied 141 new records and R2 supplied 152. Both records passed the original field checks in 197 clips. The other three contained one reverse-direction value and three confidence values outside the codebook. We flagged these fields and retained their submitted values.

The two actor descriptions, their local identifiers, and the candidate bin came from the same reader's record. A fixed hash selected the relation, pair and bin among eligible proposals and set the display order of the two actors. This yielded 56 attention questions, 72 communication questions, and 72 whole-clip screens. Of the 72 clips routed to screening, 71 had no directed event proposal in the usable records. In the other clip the two actors could not be distinguished by their descriptions. One clip assigned to an attention question and one assigned to screening already had full adjudications. Both were excluded from the focused counts.

The revised machine labels determined the sampling strata, so screen outcomes do not estimate event prevalence across SECI. For these 200 clips, the earlier review files had 3.78--3.80 seconds of audio. R3 received the same frames with the full four-second soundtrack. The focused review did not ask whether a last-bin judgment depended on the additional audio.

\subsection{Paired Evaluation Against Two References}
\label{sec:hv-dual-details}
We used model-assisted inspection of actor descriptions and stimulus frames to map both people to decoder slots in 93 of 128 direction queries. We froze this mapping before examining predictions. R3 judged the actors in the footage. The slot assignments were made separately. One mapped query had an earlier full adjudication and one had an unclear direction, leaving 91 determinate queries. Of these, 71 met the machine co-presence requirement for paired F1. In the excluded 20 bins, ten per relation, the machine recorded no positive directions and R3 recorded 18. Unqueried directions were excluded throughout.

Both references specified a single direction on six attention and 15 communication queries. They agreed on two attention directions and 11 communication directions. Matched and exchanged predictions agreed with R3 on 2/6 attention and 10/15 communication queries, compared with 4/6 and 12/15 under machine scoring. Direction choice used half credit for ties and equal clip weights after averaging eligible viewers within clip. Exchanged accuracy averaged all 263 admissible shifts within viewer and episode. F1 pooled the frozen binary calls across eligible recordings and both directions of each queried pair. We computed F1 per exchange before averaging over 100 exchanges. Both metrics averaged three seeds. The direction-choice task used the revised machine graphs and the graph F1 task used the original graphs. Their relevant labels and co-presence masks agreed on the mapped reviewed queries.

Pooling attention and communication, matched minus exchanged F1 was 0.0008 under machine scoring and 0.0056 under R3 scoring. Table~\ref{tab:hv-gaps} gives paired percentile intervals from 5,000 resamples of the 27 ten-clip blocks within each episode. Both references, all viewers, seeds and exchange results for a clip received the same weight. We omitted draws with no eligible clip for the subgroup. Intervals condition on the three episodes and the frozen runs. The relation-specific comparisons have no multiplicity correction.

\begin{table}[!htbp]
\centering
\caption{\textbf{Paired 95\% intervals for matched minus exchanged F1.} The pooled comparison covers 71 reviewed queries.}
\label{tab:hv-gaps}
\seciTeal\seciTableStyle
\setlength{\tabcolsep}{17pt}
\begin{tabularx}{\linewidth}{@{}>{\raggedright\arraybackslash}Xrr@{}}
\toprule
\rowcolor{seciHead}\textbf{Query} & \textbf{Machine} & \textbf{R3} \\
\midrule
Attention & $[-0.0219,0.0008]$ & $[-0.0066,0.0100]$ \\
Communication & $[-0.0059,0.0116]$ & $[0.0009,0.0215]$ \\
Pooled & $[-0.0063,0.0077]$ & $[-0.0005,0.0124]$ \\
\bottomrule
\end{tabularx}
\end{table}

Relaxing the single-direction criterion for the machine reference increased the direction task to 53 co-present queries. Against R3, prior, matched and exchanged accuracies were 54.72\%, 56.60\% and 56.60\%. Removing the machine presence requirement as well gave 71 mapped queries with one R3 direction, of which 53 belonged to the paired F1 sample. Accuracies were then 56.34\%, 58.22\% and 58.07\%. Expanding F1 to all 91 determinate queries gave matched and exchanged scores of 0.3906 and 0.3906 under the machine reference and 0.5624 and 0.5578 under R3. On the primary 34 communication clips, the matched advantage against R3 ranged from 0.0076 to 0.0128 when we omitted one episode at a time.

\subsection{Fourth-Reader Identity Checks and Event Localization}
\label{sec:r4-followup}
All 99 assigned clips were returned. Table~\ref{tab:r4-support} follows each group from review to scoring. In 35 previously unmapped queries, R4 matched seven actor pairs. Three pairs supported strict direction choice and four supported paired F1. In 43 whole-clip screens R4 located 27 attention events and 14 communication events, leaving two clips unclear. Of the 13 localized attention queries eligible for F1, the machine marked neither direction in ten, both directions in two and exactly one in one. This yielded only one new strict attention choice. Ten of the 11 new strict choices concerned communication.

\begin{table}[!htbp]
\centering
\caption{\textbf{Actor mapping and eligibility in the fourth-reader follow-up.} Counts are distinct clips, with one query per clip. The last two columns give correct direction choices on the strict subset. Prior, matched and exchanged assignments made the same choice.}
\label{tab:r4-support}
\seciTeal\seciTableStyle
\setlength{\tabcolsep}{4pt}
\begin{tabularx}{\textwidth}{>{\raggedright\arraybackslash}X rrrr rr}
\toprule
\rowcolor{seciHead}
\textbf{Reason for review} & \textbf{Clips} & \textbf{\shortstack[r]{Actors\\mapped}} & \textbf{\shortstack[r]{F1\\eligible}} & \textbf{\shortstack[r]{Strict\\direction}} & \textbf{\shortstack[r]{Correct vs.\\machine}} & \textbf{\shortstack[r]{Correct vs.\\human}} \\
\midrule
Earlier mapping checked & 21 & 16 & 16 & 16 & 13/16 & 8/16 \\
Unmapped, R3 unidirectional & 25 & 6 & 4 & 3 & 2/3 & 3/3 \\
Unmapped, R3 both or neither & 10 & 1 & 0 & 0 & --- & --- \\
R3 positive screen & 43 & 23 & 21 & 8 & 8/8 & 5/8 \\
\midrule
\rowcolor{seciBand} All follow-up clips & 99 & 46 & 41 & 27 & 23/27 & 16/27 \\
\bottomrule
\end{tabularx}
\par\smallskip{\raggedright\footnotesize R3 supplied the directions in the first three groups. R4 supplied the directions in the whole-clip screens. F1 requires a determinate human outcome and co-presence in the original machine reference. Strict direction choice also requires a single direction under each reference and co-presence in the revised graphs.\par}
\end{table}

The original analysis had 21 strict direction queries and 71 paired F1 queries. The follow-up added 11 and 25 distinct queries, respectively. This brings the historical totals to 32 and 96. Sixteen original direction queries were confirmed by R4 and five could not be mapped by that reader. The follow-up analysis therefore uses 27 strict queries with R4-verified identities. Across these 27, 56 eligible viewer--clip observations and three seeds yielded 168 matched choices. All matched choices agreed with the prior, and every one of the 44,184 exchanged choices agreed with its matched counterpart. With exactly one contribution per clip, the human-minus-machine accuracy difference was $-25.9$ percentage points (95\% interval $-47.2$ to $0.0$). These estimates summarize the selected clips from the three test episodes.

In the newly localized F1 sample, human-scored attention F1 was 0.6568 with matched recordings and 0.6644 with exchanged recordings across 13 clips. Its matched-minus-exchanged difference was $-0.0076$ (95\% interval $-0.0232$ to $0.0055$). For communication, the analogous scores across eight clips were 0.7350 and 0.7223, a difference of 0.0127 (95\% interval $-0.0039$ to $0.0256$). These relation-specific intervals use the same within-episode block resampling as the R3 analysis. \seciHFfile{human/online-resource-11/README.md}{Online Resource~11} contains the per-group scores for each reference, including the four F1 queries recovered by actor mapping.

\subsection{Fifth-Reader Gaze Check}
\label{sec:r5-review}
The original clip supplied a common-frame identity cue on 182 queries and separate cues from the same clip on 20. The other 43 clips had no reliable pair to display. The assignment of the letters A and B was counterbalanced across the 202 queries. We could link the displayed pair to R1's actor identifiers in 182 cases and to R2's in 152, with 146 in common. Table~\ref{tab:r5-gaze} reports the complete responses and the two reader-specific comparisons. The pooled counts include the representative and challenge samples. For each pooled conditional proportion we report a two-sided Wilson 95\% interval, treating each eligible clip as one independent observation. These intervals describe the selected queries and do not account for clustering by episode. The \seciHFfile{human/r5-gaze-audit/r5-queries.csv}{per-clip query table} identifies which comparisons were eligible.

\begin{table}[!htbp]
\centering
\caption{\textbf{Blinded gaze judgments with actors and interval fixed.} Counts are clips. The middle panel gives pooled fractions and their Wilson 95\% intervals. The six cases with a shared single direction are a subset of the 14 cases with gaze marked by both readers. The lower panel conditions on a single direction from each original reader separately.}
\label{tab:r5-gaze}
\seciTeal\seciTableStyle
\setlength{\tabcolsep}{7pt}
\begin{tabularx}{\linewidth}{>{\raggedright\arraybackslash}Xrrr}
\toprule
\rowcolor{seciHead}
\textbf{R5 outcome} & \textbf{Rep.} & \textbf{Chal.} & \textbf{All} \\
\midrule
One direction & 42 & 32 & 74 \\
Both directions & 22 & 21 & 43 \\
Neither direction & 61 & 22 & 83 \\
Insufficient evidence & 2 & 0 & 2 \\
No pair supplied & 29 & 14 & 43 \\
Total & 156 & 89 & 245 \\
\end{tabularx}\par\nointerlineskip
\begin{tabularx}{\linewidth}{>{\raggedright\arraybackslash}Xrrrr}
\midrule[0.3pt]
\rowcolor{seciGroup}
\multicolumn{5}{l}{\textbf{R5 given both earlier judgments}} \\
\textbf{Judgment} & \textbf{Rep.} & \textbf{Chal.} & \textbf{All} & \textbf{95\% CI (\%)} \\
Gaze seen when both recorded gaze & 7/8 & 6/6 & 13/14 & 68.5--98.7 \\
Same direction when both agreed on one direction & 2/4 & 1/2 & 3/6 & 18.8--81.2 \\
Gaze seen when neither recorded an edge & 18/44 & 12/18 & 30/62 & 36.4--60.6 \\
\end{tabularx}\par\nointerlineskip
\begin{tabularx}{\linewidth}{>{\raggedright\arraybackslash}Xrr}
\midrule[0.3pt]
\rowcolor{seciGroup}
\textbf{R5 versus original direction} & \textbf{R1} & \textbf{R2} \\
Same single direction & 15 & 11 \\
Opposite single direction & 8 & 7 \\
Both directions & 17 & 10 \\
Neither direction & 10 & 9 \\
Total & 50 & 37 \\
\bottomrule
\end{tabularx}
\end{table}

\Needspace{90pt}
\section{Actor Identity, Temporal Coverage, and Signal Controls}\label{appindex:E}
\label{sec:updated-controls}

\subsection{Relation Candidate Sets}
There are six actor slots and five time bins per recording. For 1,620 test recordings this gives 243,000 candidate ordered pairs of distinct slots across bins. The original evaluation uses the 21,264 candidates for which both actors are present in the reference (Table~\ref{tab:graph-frozen}). Changing the candidate set preserves all 8,932 positive relation-type decisions, the validation thresholds and the predicted-presence requirement. The additional candidates contribute false positives when the model predicts a relation involving an absent actor. For the three fusion seeds, the wider evaluation counts an additional 26,006, 25,496 and 17,176 false positive class decisions. We fit the frequency baseline on the 12,952 paired training observations, verified its thresholds on the 1,620 paired validation observations and applied the same two evaluation masks to its frozen output. Across all candidate pairs, exchanging neural recordings with the 100 within-viewer, within-episode shifts used in Section~\ref{sec:graph-exchange} gave mean macro F1 of 0.0558, pooled F1 of 0.2242 and attention F1 of 0.0450. The fixed prior is invariant to these exchanges.

\begin{table}[!htbp]
\centering
\caption{\textbf{Relation prediction over all 243,000 ordered actor-slot pairs and bins.} Predictions and thresholds are fixed. Table~\ref{tab:graph-frozen} reports the corresponding scores for co-present actors.}
\label{tab:relation-candidates}
\seciPurple
\seciTableStyle
\setlength{\tabcolsep}{20pt}
\begin{tabularx}{\linewidth}{>{\raggedright\arraybackslash}Xrrr}
\toprule
\rowcolor{seciHead}
\textbf{System} & \textbf{Macro F1} & \textbf{Micro F1} & \textbf{Attn. F1} \\
\midrule
Prior & 0.0549 & 0.1910 & 0.0416 \\
NeuroSECI & 0.0563 & 0.2244 & 0.0447 \\
\bottomrule
\end{tabularx}
\end{table}

\subsection{Actor Matching in Attention Annotations}
We also compared attention annotations at the level of individual actors. Of the 245 clips with two valid annotations, 138 contained an attention edge in at least one return. A model-assisted visual review mapped the two sets of local actor identifiers using clothing, appearance, shot position and source frames. The review used actor descriptions and visible intervals with the annotation fields for affect, speech and relations withheld. Ambiguous, grouped or split identities remained unmatched. We froze the mappings before scoring attention. A second model-assisted review independently mapped six clips per stratum. The two mappings agreed on all 31 R1 actor assignments across these 12 clips, including decisions to leave an actor unmatched. One clip had already been used as a figure example. Excluding it left 29 concordant assignments across 11 clips.

Clip 000212 illustrates why the match matters. Both readers wrote an edge from their first actor to their second actor in the first bin. R1 assigned the first identifier to the man in yellow and R2 assigned it to the woman in black, so the two edges point in opposite directions.

Table~\ref{tab:attention-counts} gives the counts behind the layered scores. Actor counts in this table refer to the clips with at least one attention annotation. Among these clips, 186 distinct actor correspondences could be established in the representative sample and 122 in the challenge sample. In representative clips both endpoints could be mapped for 143/162 R1 decisions and 188/206 R2 decisions. In challenge clips the corresponding counts were 110/131 and 175/190. Within the pairs that both readers named somewhere in the clip, the overlap of their positive bins was higher. Temporal F1 was 0.711 in representative clips and 0.831 in challenge clips. This conditional comparison excludes pairs marked by only one reader. For conditional direction agreement, 18 of the 20,000 challenge resamples contained no shared single-direction judgment. Its interval uses the remaining 19,982 samples.

\begin{table}[!htbp]
\centering
\caption{\textbf{Actor matching and temporal overlap for attention.} Paired counts report R1 and R2 in that order.}
\label{tab:attention-counts}
\seciTeal\seciTableStyle
\setlength{\tabcolsep}{12pt}
\begin{tabularx}{\linewidth}{@{}>{\raggedright\arraybackslash}Xrr@{}}
\toprule
\rowcolor{seciHead}
\textbf{Measure} & \textbf{Rep.} & \textbf{Chal.} \\
\midrule
Clips with attention (either reader) & 79 & 59 \\
Actors in these clips (R1/R2) & 217 / 208 & 145 / 139 \\
One-to-one actor matches & 186 & 122 \\
Directed decisions (R1/R2) & 162 / 206 & 131 / 190 \\
Both endpoints matched (R1/R2) & 143 / 188 & 110 / 175 \\
Mapped pair--clip decisions (R1/R2) & 47 / 49 & 30 / 34 \\
Same pair in the clip & 19 & 10 \\
Mapped pair--bins (R1/R2) & 135 / 151 & 107 / 126 \\
Same pair and bin, either direction & 43 & 27 \\
Same pair, direction and bin & 33 & 25 \\
Same pair and bin, opposite direction & 10 & 2 \\
Other identifiable (R1/R2) & 100 / 145 & 83 / 148 \\
Unmatched endpoint (R1/R2) & 19 / 18 & 21 / 15 \\
\midrule[0.3pt]
Clips contributing a single direction per reader & 14 & 7 \\
Same direction given one per reader & 21/31 & 11/13 \\
\bottomrule
\end{tabularx}
\par\smallskip{\raggedright\fontsize{8.5}{10.2}\selectfont Opposite-direction counts exclude exact matches. The last row counts pair--bins where both readers named the same actors and each assigned one direction.\par}
\end{table}

\subsection{Fifth-Bin Annotation Coverage}
For each field, we counted clips with at least one positive entry in a given bin. We compared the earliest archived machine response with the normalized annotation and the released graph. All 8,100 saved responses could be parsed again. Replaying the original frame sampler on hash-matched inputs placed at least one frame inside the fifth bin of every clip. The 8,082 clips processed at 1.5 frames per second supplied one frame at 3.25 seconds and no frame inside the fourth bin. The other 18 clips supplied two frames in each of those bins. For all 245 jointly valid clips, the reviewers' video files matched the machine inputs. The audio streams ended between 3.776 and 3.797 seconds, partway through the fifth bin.

\begin{table}[!htbp]
\centering
\caption{\textbf{Final-bin annotation coverage.} Clip counts out of 8,100 by annotation field.}
\label{tab:final-bin-audit}
\seciTeal
\seciTableStyle
\setlength{\tabcolsep}{11pt}
\begin{tabularx}{\linewidth}{>{\raggedright\arraybackslash}Xrrrr}
\toprule
\rowcolor{seciHead}
& \multicolumn{2}{c}{Raw response} & \multicolumn{2}{c}{Released graph} \\
\cmidrule(lr){2-3}\cmidrule(l){4-5}
\rowcolor{seciGroup}
Field & Bin 4 & Bin 5 & Bin 4 & Bin 5 \\
\midrule
Actor present & 7,716 & 4,620 & 7,686 & 4,592 \\
Affect & 7,625 & 4,519 & 7,595 & 4,491 \\
Relation & 7,430 & 4,195 & 6,345 & 3,012 \\
Speech & 7,610 & 4,382 & 7,197 & 4,122 \\
\bottomrule
\end{tabularx}
\end{table}

Most of the fourth-to-fifth bin decline was already present in the original responses (Table~\ref{tab:final-bin-audit}). Cleaning invalid entries further reduced relation coverage. Converting normalized bin indices to half-open spans preserved coverage for all four fields in every clip. Coverage was also identical across the two graph releases. Sparse visual sampling and the audio endpoint are properties of these inputs. Their individual effects on the annotations remain unknown.

On the representative sample, restricting evaluation to the first four bins raised machine-to-reader positive F1 for affect from 0.413 to 0.443 against R1 and from 0.526 to 0.550 against R2. For relation types, the corresponding changes were 0.322 to 0.339 and 0.456 to 0.500. Human-to-human positive F1 changed from 0.456 to 0.470 for affect and from 0.403 to 0.406 for relations. Table~\ref{tab:four-bin-replay} applies the same restriction to the frozen model and prior.

\begin{table}[!htbp]
\centering
\caption{\textbf{Sensitivity to the final bin.} Fixed thresholds and reference co-present pairs; three frozen runs.}
\label{tab:four-bin-replay}
\seciPurple
\seciTableStyle
\setlength{\tabcolsep}{14pt}
\begin{tabularx}{\linewidth}{>{\raggedright\arraybackslash}Xrrrr}
\toprule
\rowcolor{seciHead}
 & \multicolumn{2}{c}{\textbf{Prior}} & \multicolumn{2}{c}{\textbf{NeuroSECI}} \\
\cmidrule(lr){2-3}\cmidrule(l){4-5}
\rowcolor{seciGroup}
\textbf{Metric / bins} & \textbf{1--5} & \textbf{1--4} & \textbf{1--5} & \textbf{1--4} \\
\midrule
Speech F1 & 0.9188 & 0.9618 & 0.9188 & 0.9618 \\
Affect macro F1 & 0.0949 & 0.0950 & 0.0942 & 0.0944 \\
Rel. macro F1 & 0.0897 & 0.0897 & 0.0903 & 0.0910 \\
Rel. micro F1 & 0.3583 & 0.3583 & 0.3767 & 0.3779 \\
Attention F1 & 0.0847 & 0.0850 & 0.0758 & 0.0769 \\
\bottomrule
\end{tabularx}
\par\vspace{2pt}{\raggedright\fontsize{8.5}{10.2}\selectfont Both systems predict speech in every bin.\par}
\end{table}

\subsection{Scalp-Only EEG Control}
We verified the feature layout by rereading 120 time bins from 47 clips across six participants, covering source arrays with both 69 and 70 rows. All seven recomputed channel statistics matched the cached values. The engineered EEG-only model and the temporal fusion model each had three pairs of independent fits. Within each pair we verified that the initial weights, ordered split identifiers and scalp feature values matched across the two inputs. The EEG-only model selected a checkpoint by validation loss and the fusion model by its balanced validation score, following the original protocols. Each EEG-only fit had 3,240 test recordings and each fusion fit had 1,620, covering the same 810 held-out clips. Table~\ref{tab:scalp-control} compares the two channel conditions within each modality. \seciHFdir{resources/online-06}{Online Resource~6} includes individual seed results, paired differences, between-seed variation and validation thresholds.

\begin{table}[!htbp]
\centering
\caption{\textbf{Scalp-only input control.} Matched retraining on 64 or 69 rows; mean over three seeds.}
\label{tab:scalp-control}
\seciPurple
\seciTableStyle
\setlength{\tabcolsep}{15pt}
\begin{tabularx}{\linewidth}{>{\raggedright\arraybackslash}Xrrrr}
\toprule
\rowcolor{seciHead}
 & \multicolumn{2}{c}{\textbf{EEG}} & \multicolumn{2}{c}{\textbf{EEG + fMRI}} \\
\cmidrule(lr){2-3}\cmidrule(l){4-5}
\rowcolor{seciGroup}
\textbf{Metric / rows} & \textbf{69} & \textbf{64} & \textbf{69} & \textbf{64} \\
\midrule
Affect macro F1 & 0.0988 & 0.0985 & 0.0910 & 0.0902 \\
\rowcolor{seciGroup} \textbf{Co-present pairs} &  &  &  &  \\
Rel. macro F1 & 0.0852 & 0.0878 & 0.0903 & 0.0924 \\
Rel. micro F1 & 0.3080 & 0.3452 & 0.3544 & 0.3577 \\
\rowcolor{seciGroup} \textbf{All distinct pairs} &  &  &  &  \\
Rel. macro F1 & 0.0517 & 0.0552 & 0.0605 & 0.0617 \\
Rel. micro F1 & 0.1561 & 0.1890 & 0.2207 & 0.2212 \\
Attention F1 & 0.0311 & 0.0366 & 0.0425 & 0.0426 \\
\bottomrule
\end{tabularx}
\par\vspace{2pt}{\raggedright\fontsize{8.5}{10.2}\selectfont Candidate sets share predictions within each fit.\par}
\end{table}

\subsection{Actor-Specific Attention in Reconstructions}
\label{sec:attention-target-audit}
We screened every source graph in the published reconstruction panels for a directed attention edge. We also screened all 200 consecutive test clips with paired seed-17 CogVideoX-2B outputs, using the archived videos and checking their hashes and sampling settings. The 27-clip dual-backbone series is a subset of this archive. The corrected 32-clip 2B experiment used a different pair of checkpoints. We kept the eight direct visual-input controls separate from recording-guided reconstructions. None of the machine-positive sources in these panels had been assigned to R1 or R2.

An observation is a source actor, a recipient and a 0.8-second bin. For each eligible source and output, we sampled frames at 15\%, 50\% and 85\% of the way through every bin. In two separate passes, the same vision-capable assistant coded the sheets with condition names, machine edges and the other pass's responses withheld. The sheets included five source stills and appearance descriptions to help identify actors. A source shown as its own query could therefore be recognizable. Identical sampled frames for the same source received one reading per pass. For each bin the assistant recorded the recognizable actors and any visible eye or head orientation toward a particular person. It required a distinctive appearance cue supported by other visible features to match an actor across clips. Conversation or facing a group gave insufficient evidence for an individual recipient. These sampled visual readings are distinct from the two human annotations used elsewhere in the paper.

We retained a machine-labeled arrow as a reference for this test only when both passes could see its source, recipient and direction in the original bin. For every output condition we divided the number of arrows recovered in the same bin by this fixed reference count. Both passes had to identify the same two actors and see the original direction. Unmatched actors and unclear directions remained in the denominator. We also counted the bins in which both endpoints could be identified, regardless of the direction observed. An empty reference denominator leaves the preservation rate undefined. The counts describe preservation of visible positive edges in the sampled frames. \seciHFdir{resources/online-07}{Online Resource~7} includes all candidate edges, single-pass results, frame indices, video hashes and executable scoring code.

\begin{table}[!htbp]
\centering
\caption{\textbf{Visible attention-target preservation.} Actor--recipient--bin counts; Verif. = jointly verified source; Actors/Target = jointly confirmed output. Dashes indicate empty denominators.}
\label{tab:recon-attention-target}
\seciTeal
\seciTableStyle
\setlength{\tabcolsep}{12pt}
\begin{tabularx}{\linewidth}{>{\raggedright\arraybackslash}Xrrrr}
\toprule
\rowcolor{seciHead}
\textbf{Condition} & \textbf{Raw} & \textbf{Verif.} & \textbf{Actors} & \textbf{Target} \\
\midrule
\rowcolor{seciGroup} \textbf{2B archive (200)} &  &  &  &  \\
No cycle & 47 & 4 & 0 & 0 \\
Cycle & 47 & 4 & 0 & 0 \\
\rowcolor{seciGroup} \textbf{Dual backbone (27)} &  &  &  &  \\
2B no cycle & 3 & 0 & -- & -- \\
2B cycle & 3 & 0 & -- & -- \\
5B no cycle & 3 & 0 & -- & -- \\
5B cycle & 3 & 0 & -- & -- \\
\rowcolor{seciGroup} \textbf{Corrected 2B (32)} &  &  &  &  \\
No cycle & 3 & 0 & -- & -- \\
Cycle & 3 & 0 & -- & -- \\
\rowcolor{seciGroup} \textbf{Recording-guided (24)} &  &  &  &  \\
Original, matched & 30 & 2 & 1 & 1 \\
Original, exchanged & 30 & 2 & 0 & 0 \\
Adjusted, matched & 30 & 2 & 1 & 1 \\
Adjusted, exchanged & 30 & 2 & 0 & 0 \\
\rowcolor{seciGroup} \textbf{Visual features (8)} &  &  &  &  \\
Matched & 2 & 0 & -- & -- \\
Exchanged & 2 & 0 & -- & -- \\
\bottomrule
\end{tabularx}
\par\vspace{2pt}{\raggedright\fontsize{8.5}{10.2}\selectfont Group sizes are source clip counts. Raw = machine labels; Actors/Target = verified units with both actors/the required look confirmed.\par}
\end{table}

Across the overlapping panels, 13 distinct clips contained 79 unique machine-labeled source edge--bins. One visual reading supported ten, the other six, with six in common across four clips. For example, the green-shirted man's eyes are outside the frame in much of the annotated bookcase window in Fig.~\ref{fig:seci-motivation}a. The readings did not confirm the machine's direction in any of the three bins labeled for this pair. In the 200-clip archive, beyond the four jointly verified bins, the first pass accepted four additional source bins. Neither pass observed a preserved target under either cycle setting on its own reference set. On the four jointly verified bins, both passes saw at most one person in three generated bins per setting, and could not jointly match the two source actors in the remaining bin. In the spatial retrieval panel both passes independently returned the same matched and exchanged counts. The two successes for matched recordings refer to the same source arrow under the two retrieval rules. These observations span too few source clips to estimate a population difference between conditions.

\Needspace{90pt}
\section{Stage-Wise Diagnosis of Directed Gaze}\label{appindex:F}
\label{app:verified-donors}
We screened 108 source clips, 36 per held-out episode, for the experiment in Section~\ref{sec:look-protocol}. We excluded openings, credits and clips in earlier reconstruction panels. We prioritized clips with exactly two annotated actors over those with larger casts and ordered each group by a hash of the clip identifier. The source screen accepted visible looks regardless of the machine attention label. Within each episode we retained the first eight eligible, nonadjacent clips with paired neural data. When several directions or bins qualified, a fixed hash order selected one. The resulting 12 reciprocal pairs shared viewer and episode. Each target kept its own sampling seed when recordings were exchanged. Subsequent blinded source rereading recovered 22 of the 24 preselected looks. All 24 remained in the primary denominator.

\begin{figure}[!htbp]
\centering
\includegraphics[width=.93\linewidth, height=.84\textheight, keepaspectratio]{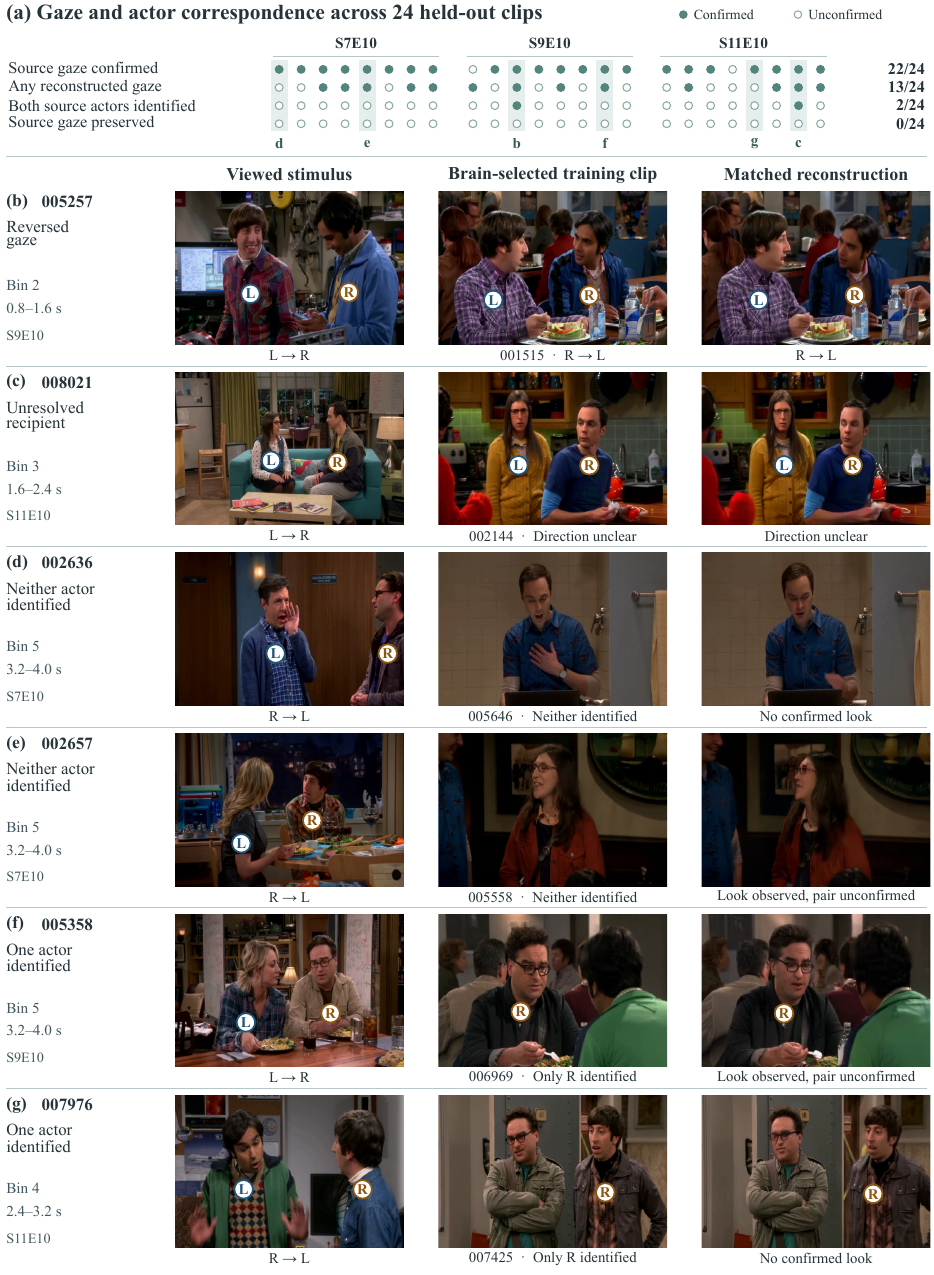}
\caption{\textbf{Actor correspondence in test reconstruction.} Each column in (a) represents one held-out clip. Both source actors were identified through retrieval and reconstruction in (b,c), neither in (d,e), and one in (f,g). Panels (e,f) show a directed look in an output with an unconfirmed source pair. Each image shows the middle of three scored frames. L and R identify actors by their positions in the viewed clip.}
\label{fig:prospective-actor-trace}
\end{figure}

At the preselected time, the two masked model-assisted readings identified both source actors in two of the 24 retrieved clips, one actor in six, and neither actor in sixteen. The same actors were identifiable in the corresponding reconstructions. Figure~\ref{fig:prospective-actor-trace}b,c shows the two cases in which both actors were identified. In one, the gaze direction was reversed in both the retrieved clip and the output. In the other, the recipient was unclear at both stages.

Panels d--g compare gaze in reconstructions with zero or one identified source actor. A directed look was visible in nine of the sixteen reconstructions with neither source actor identified and in two of the six with one actor identified. Each group is illustrated by one output with a confirmed look and one in which the readings could not confirm a look. The source reread confirmed the preselected look for all six illustrated clips. \seciHFdir{resources/online-08}{Online Resource~8} reports the outcomes for all 24 targets. Across all 69 agreed source directions in 63 bins, matched outputs preserved one direction and exchanged outputs preserved none. Multiple observations from the same clip contribute to this secondary count.

The alternative readout used 7,906 training recordings paired with 3,949 training clips. We encoded character descriptions, co-present appearance cues and separate descriptions of the looker and recipient from the training graphs, retaining bin order. We represented these features by TF--IDF and a 48-component singular value decomposition fitted on training clips. A ridge readout mapped frozen neural visual features to this representation. We calibrated its regularization and its weight relative to the baseline on 246 validation clips. The criterion was normalized discounted cumulative gain at ten, averaged across viewers, using the similarity between graph descriptors as relevance. Calibration selected regularization 1 and weight 1 on the new readout. On 247 separate validation clips this proxy rose from 0.5832 to 0.5943. At test time a single recording supplied the query for the entire clip.

For the visual control, we indexed five frames per training clip with face detection and appearance embeddings, then reviewed candidate frames at the target time. We sought one positive training clip per target. Other relevant clips may rank above the listed candidate. Model-assisted screening identified a candidate for 21 targets, using 18 distinct training clips. For three partially occluded source actors, neighbouring footage helped establish identity. Direction was always scored within the locked bin. The 21 new reconstructions and 24 baseline matched reconstructions were pooled and masked for two readings. These were model-assisted readings, separate from the R1 and R2 annotations. \seciHFfile{human/blind/README.md}{Online Resource~10} records the individual blinded judgments from R1 and R2 under the two input conditions, including those for clips 005233 and 008021.

Table~\ref{tab:verified-donor-clips} gives the rank of the designated candidate among all 3,949 training clips. With the matched recording, six candidates moved up and 15 moved down under the role readout. Median rank changed from 1,386 to 1,895. With the exchanged recording the medians were 1,093 and 1,883. Both model-assisted readings found the required direction in 18 of the 21 outputs generated from visually selected inputs. They disagreed on clips 005329 and 007954, and both saw only the opposite direction in clip 005358. Excluding the three targets that used additional source footage for identity gave 15 successes in 18 reconstructions.

\begin{table}[!htbp]
\centering
\caption{\textbf{Designated training candidates.} Matched ranks; L/R = source actors. Dashes: no agreed direction/output; Disagr./Opp. = disagreement/opposite direction.}
\label{tab:verified-donor-clips}
\seciTeal
\seciTightTable
\setlength{\tabcolsep}{19pt}
\begin{tabularx}{\linewidth}{lclrrr>{\raggedright\arraybackslash}X}
\toprule
\rowcolor{seciHead}
 &  &  &  & \multicolumn{2}{c}{\textbf{Rank}} &  \\
\cmidrule(lr){5-6}
\rowcolor{seciGroup}
\textbf{Clip} & \textbf{Bin} & \textbf{Look} & \textbf{Donor} & \textbf{Adj.} & \textbf{Role} & \textbf{Output} \\
\midrule
002636 & 5 & R$\to$L & 003938 & -- & -- & -- \\
002639 & 1 & R$\to$L & 003939 & -- & -- & -- \\
002652 & 5 & R$\to$L & 006606 & 2,719 & 2,394 & Yes \\
002654 & 2 & R$\to$L & 003071 & 191 & 1,757 & Yes \\
002657 & 5 & R$\to$L & 001022 & 1,561 & 294 & Yes \\
002662 & 2 & R$\to$L & 001798 & 904 & 1,382 & Yes \\
002667 & 3 & R$\to$L & 003070 & 225 & 2,657 & Yes \\
002671 & 2 & R$\to$L & 006609 & 2,975 & 171 & Yes \\
\midrule[0.3pt]
005233 & 4 & R$\to$L & 003693 & 1,090 & 1,895 & Yes \\
005247 & 1 & L$\to$R & 005869 & 442 & 2,952 & Yes \\
005257 & 2 & L$\to$R & 000115 & 2,113 & 949 & Yes \\
005324 & 4 & L$\to$R & 004726 & 1,481 & 2,283 & Yes \\
005329 & 4 & R$\to$L & 004752 & 1,433 & 3,291 & Disagr. \\
005331 & 5 & L$\to$R & 004722 & 1,601 & 1,653 & Yes \\
005358 & 5 & L$\to$R & 003211 & 541 & 1,962 & Opp. \\
005363 & 3 & R$\to$L & 000115 & 893 & 1,171 & Yes \\
\midrule[0.3pt]
007935 & 4 & R$\to$L & 003211 & 1,939 & 89 & Yes \\
007949 & 2 & R$\to$L & 005498 & 1,820 & 1,919 & Yes \\
007954 & 3 & R$\to$L & 001172 & 11 & 2,403 & Disagr. \\
007962 & 4 & R$\to$L & 005499 & 1,386 & 1,883 & Yes \\
007976 & 4 & R$\to$L & 003604 & 3,212 & 4 & Yes \\
008018 & 3 & R$\to$L & 000416 & 929 & 2,134 & Yes \\
008021 & 3 & L$\to$R & 005499 & 824 & 2,410 & Yes \\
008065 & 5 & R$\to$L & 007145 & -- & -- & -- \\
\bottomrule
\end{tabularx}
\par\vspace{2pt}{\raggedright\fontsize{8.5}{10.2}\selectfont Yes = preserved; dashes denote candidates with both source actors but no agreed direction and no rendered output.\par}
\end{table}

\Needspace{90pt}
\section{Identity-Controlled Gaze Choices}\label{appindex:G}
\label{app:fixed-dyad}

The initial source screening gave one direction on 19 of the 24 locked bins. Nine received the same single direction from both readers at screening and again during the masked rereading. Two of these shots showed the recipient from behind. Adjacent shots established her identity, but her gaze in the locked bin remained unclear. Seven source shots passed the visibility check. Across the candidate search we reviewed 265 distinct training-clip windows, with 293 target--candidate comparisons after reuse across sources. A candidate qualified for either direction only when both model-assisted readings identified the original two characters and agreed on an unreciprocated look in at least two of three frames. We tracked characters by identity even when they changed sides on screen. The search found both directions for six of the seven sources. For clip 002636 it verified the matching direction only. These counts describe the reviewed windows in the available library.

We selected one pair for each eligible source before scoring the matched and exchanged recordings. We preferred donors from the same episode within eight clip intervals, then the smallest interval gap. For the remaining alternatives we preferred the same episode and used spatially pooled colour histograms and donor IDs to break ties. The two candidates were identical across recording assignments. Four targets admitted the stricter comparison after we required that only the two people appear in all three sampled frames and that both donors show the same setting and clothing. Among eligible pairs we preferred the same camera view. Only clip 007976 satisfied that last condition. The other three pairs use different framings of one scene. Pose and movement can still vary between the two natural videos.

\begin{table}[!htbp]
\centering
\caption{\textbf{Identity-controlled gaze choices.} Same/Reverse: donor IDs; M/E = matched/exchanged; 1 = correct.}
\label{tab:fixed-dyad-video}
\seciTeal
\seciTightTable
\setlength{\tabcolsep}{18pt}
\begin{tabularx}{\linewidth}{>{\raggedright\arraybackslash}Xcrrrr}
\toprule
\rowcolor{seciHead}
\textbf{Clip} & \textbf{Bin} & \textbf{Same} & \textbf{Reverse} & \textbf{Visual M/E} & \textbf{Role M/E} \\
\midrule
\rowcolor{seciGroup} \multicolumn{6}{l}{\textbf{Same actors}} \\
005257 & 2 & 003612 & 001225 & 0/0 & 0/0 \\
005358 & 5 & 002890 & 002888 & 0/0 & 0/0 \\
005363 & 3 & 003609 & 003606 & 0/1 & 0/0 \\
007935 & 4 & 002890 & 002887 & 0/0 & 1/1 \\
007949 & 2 & 006847 & 006194 & 1/1 & 0/0 \\
007976 & 4 & 003609 & 003606 & 1/0 & 1/1 \\
\rowcolor{seciGroup} \multicolumn{6}{l}{\textbf{Strict: two actors, matched setting and clothing}} \\
005358 & 5 & 002890 & 002888 & 0/0 & 0/0 \\
005363 & 3 & 003609 & 003606 & 0/1 & 0/0 \\
007935 & 4 & 002890 & 002887 & 0/0 & 1/1 \\
007976 & 4 & 003609 & 003627 & 1/0 & 1/1 \\
\bottomrule
\end{tabularx}
\end{table}

The six sources span two test episodes, three viewers and four reciprocal recording-exchange groups. The four more closely matched cases span two episodes, two viewers and three exchange groups. There were no score ties. The net change in accuracy was zero for both retrieval rules under both candidate definitions (two-sided sign flips by reciprocal exchange group, $p=1$ in each comparison). The two-person subset contains two character pairs. On its sole same-camera target the matched recording alone made the correct choice under the visual rule, and both recordings made the correct choice under the role readout.

As a sensitivity check, we compared every verified same-direction donor with every verified reverse donor, averaging first within source. Under the six-source definition, accuracy was 54.9\% matched and 52.2\% exchanged for the visual rule, and 53.9\% and 56.5\% for the role readout. Across all same-setting, two-person alternatives on the four-source subset, the corresponding values were 37.5\% and 41.7\% for the visual rule and 64.6\% and 68.8\% for the role readout. A separate analysis that accepted the initial source screening alone admitted two further targets classified as mutual on rereading. On these eight overlapping targets, the designated direction was selected on 2/8 trials under either recording assignment for the visual rule and on 4/8 matched versus 3/8 exchanged for the role readout. \seciHFdir{resources/online-09}{Online Resource~9} gives each source decision, both brain scores and all candidate identities.

\subsection{Graph-Edge Direction Reversal}
\label{sec:source-slot-reversal}
We supplied NeuroSECI with the two actor slots, the attention relation and the time bin of the original shot. The two candidate edges differed only in who looked toward whom. On nine of the 24 sources, both masked model-assisted readers assigned the same single direction at screening and again at rereading. We mapped the visible people to their clip-local graph slots using appearance and clothing. Six graphs marked both actors present in the chosen bin. The other three recorded both actors only through bin four, although they remained visible in bin five. In two of the nine shots, the recipient appeared from behind. Adjacent shots established her identity, but the original view left open whether she returned the look. We also scored the set after excluding those two shots.

\begin{table}[!htbp]
\centering
\caption{\textbf{Opposite attention-edge choices.} Identical across checkpoints; visibility check excludes two occluded recipients.}
\label{tab:source-slot-reversal}
\seciTeal
\seciTableStyle
\setlength{\tabcolsep}{16pt}
\begin{tabularx}{\linewidth}{>{\raggedright\arraybackslash}Xrrr}
\toprule
\rowcolor{seciHead}
\textbf{Eligible source anchors} & \textbf{Match.} & \textbf{Exch.} & \textbf{Prior} \\
\midrule
\rowcolor{seciGroup} \multicolumn{4}{l}{\textbf{Screening and rereading agree}} \\
Both actors marked present & 2/6 & 2/6 & 2/6 \\
All source anchors & 4/9 & 4/9 & 4/9 \\
\rowcolor{seciGroup} \multicolumn{4}{l}{\textbf{Additional visibility check}} \\
Both actors marked present & 1/5 & 1/5 & 1/5 \\
All remaining source anchors & 2/7 & 2/7 & 2/7 \\
\bottomrule
\end{tabularx}
\end{table}

For each candidate we multiplied the predicted edge probability by the conditional probability of attention in the given bin. Exchanging the paired EEG and fMRI recording for the prespecified partner from the same viewer and episode changed the scores but preserved every choice. All three checkpoints and the training prior consistently selected the first local actor, \emph{c1}, as the looker. This actor appeared on the right in the two shots excluded by the visibility check. The choices in Table~\ref{tab:source-slot-reversal} thus followed the actor-slot preference in training when the two source slots were specified for scoring.

\Needspace{90pt}
\section{Blinded Human Evaluations}\label{appindex:H}
\label{app:human-blind-final}
\subsection{Discriminability of Hard Descriptions}
The 31 pairs yielded 62 queries per reader, with each clip presented once within its pair. The source key refers to the description assigned by the machine to the clip being shown. Readers received independently ordered alternatives and could choose the other clip's description or mark the two indistinguishable. On queries where both gave a decisive answer, the two readers chose the same description on 29/38 affect and 11/14 relation queries (Table~\ref{tab:hard-human-final}). Cohen's $\kappa$ for the three response categories was 0.431 for affect and 0.363 for relations. As a descriptive sensitivity check, we kept only pairs for which both readers chose the keyed description for both clips. One of 21 affect pairs qualified. Frozen fusion accuracy on this pair was 50.0\% under both recording assignments. None of the ten relation pairs qualified.

\begin{table}[!htbp]
\centering
\caption{\textbf{Blind choices on original videos.} Key/Alt./Indist. = source key/alternative/indistinguishable.}
\label{tab:hard-human-final}
\seciTeal
\seciTableStyle
\setlength{\tabcolsep}{16pt}
\begin{tabularx}{\linewidth}{>{\raggedright\arraybackslash}Xrrrr}
\toprule
\rowcolor{seciHead}
\textbf{Task / reader} & \textbf{Key} & \textbf{Alt.} & \textbf{Indist.} & \textbf{N} \\
\midrule
Affect / R1 & 25 & 15 & 2 & 42 \\
Affect / R2 & 20 & 20 & 2 & 42 \\
\midrule[0.3pt]
Relation / R1 & 8 & 9 & 3 & 20 \\
Relation / R2 & 7 & 9 & 4 & 20 \\
\bottomrule
\end{tabularx}
\par\smallskip{\raggedright Three-way agreement after undoing randomization: affect 29/42 (69.0\%), relation 12/20 (60.0\%).\par}
\end{table}

\subsection{Source-Locked Attention Judgments}
Each reader submitted a locked backup with 24 source decisions and a final return containing the same 24 decisions plus 113 distinct comparison trials. We verified that the source responses were identical to their backups before unmasking. The three additional search candidates with the right actors but no agreed direction at screening were assessed separately. Neither reader's uncertainty removed a target from its assigned condition. Among the 21 visually selected inputs, the readers each accepted 12 output looks but agreed on nine. They jointly recognized both people in 11 outputs, of which nine preserved the specified direction. The 11 targets on which they confirmed the source and the visual input define a different subset: eight of its outputs preserved the direction, compared with none of the same 11 brain-selected outputs (two-sided exact McNemar $p=0.0078$). For the primary 21-target comparison, the estimated gain was 42.9 percentage points with a 95\% percentile interval of 28.6 to 57.1 points from resampling targets within episode. The three episodes contributed 2/6, 1/8 and 6/7 jointly confirmed visual-input outputs. The interval conditions on these episodes and readers. In a paired sign-flip test, grouping targets that shared a visual input gave $p=0.0078$. Grouping by episode instead gave $p=0.25$ with only three independent groups. \seciHFfile{human/blind/README.md}{Online Resource~10} supplies the anonymized judgments, paired comparisons and scoring code.

\Needspace{90pt}
\section{Detailed Dataset Statistics}\label{appindex:I}
\label{sec:dataset-statistics}

Table~\ref{tab:method-data} complements Fig.~\ref{fig:dataset-overview} with the exact split-wise counts of stimuli, eligible neural recordings, and clips containing annotated events.

\begin{table}[!htbp]
\centering
\caption{\textbf{SECI dataset statistics by episode split.} Each paired record is one viewer and one clip with both modalities in the frozen decoding manifest. Annotation categories may overlap.}
\label{tab:method-data}

\seciTeal
\seciTableStyle
\setlength{\tabcolsep}{15pt}
\begin{tabularx}{\linewidth}{
    >{\raggedright\arraybackslash}X
    rrr
    >{\columncolor{seciBand}}r
}
\toprule
\rowcolor{seciHead}
\textbf{Unit} &
\textbf{Train} &
\textbf{Val.} &
\textbf{Test} &
\textbf{Total} \\
\midrule

\rowcolor{seciGroup} \multicolumn{5}{l}{\textcolor{seciGroupText}{\textbf{Stimuli and observations}}} \\
Stimulus clips
& 6,480 & 810 & 810 & \textbf{8,100} \\

Clips in paired decoding
& 6,474 & 810 & 810 & \textbf{8,094} \\

Participant--clip observations
& 25,920 & 3,240 & 3,240 & \textbf{32,400} \\

\rowcolor{seciGroup} \multicolumn{5}{l}{\textcolor{seciGroupText}{\textbf{Neural input coverage}}} \\
EEG feature records
& 25,632 & 3,240 & 3,240 & \textbf{32,112} \\

Eligible fMRI records
& 12,960 & 1,620 & 1,620 & \textbf{16,200} \\

Paired viewer--clip records
& 12,952 & 1,620 & 1,620 & \textbf{16,192} \\

\rowcolor{seciGroup} \multicolumn{5}{l}{\textcolor{seciGroupText}{\textbf{Event annotation coverage}}} \\
Clips with $\geq$2 actors
& 5,458 & 720 & 635 & \textbf{6,813} \\

Directed relation clips
& 5,447 & 719 & 635 & \textbf{6,801} \\

Directed attention clips
& 486 & 85 & 50 & \textbf{621} \\

Annotated speech clips
& 6,097 & 776 & 777 & \textbf{7,650} \\

\bottomrule
\end{tabularx}
\end{table}

\Needspace{90pt}
\section{Online Resources}\label{appindex:J}
\label{sec:reader-resources}
\noindent\textbf{Annotations and reconstruction examples.}
\seciHFfile{resources/README.md}{Online Resource 1} indexes the original and revised graphs, schema, observation manifest and episode splits.
The linked tables identify the reconstruction examples and their measurements.
\seciHFdir{resources/online-02}{Resource 2} indexes the frames for 18 CogVideoX-2B sequences,
\seciHFdir{resources/online-03}{Resource 3} gives the donor IDs and ranks for four matched and exchanged examples, and
\seciHFdir{resources/online-04}{Resource 4} gives the clip scores for 32 corrected 2B comparisons and 27 shared 2B and 5B comparisons.

\smallskip\noindent\textbf{Neural and reconstruction controls.}
\seciHFdir{resources/online-05}{Resource 5} pairs the independent R1/R2 annotations with frozen readouts.
\seciHFdir{resources/online-06}{Resource 6} gives the scalp-channel and temporal controls, with \seciHFdir{human/layered-attention-agreement/frozen/data}{actor mappings} and \seciCode{/benchmarks/relation-scoring}{relation masks and training priors}.
\seciHFdir{resources/online-07}{Resource 7} contains the two model-assisted readings of attention targets.
\seciHFdir{resources/online-08}{Resource 8} links the retrieval analysis to fixed-generator outcomes across the 24 targets.
\seciHFdir{resources/online-09}{Resource 9} records identity-controlled choices and graph reversals, with a \seciCode{/benchmarks/identity-direction}{candidate-rank replay}.

\smallskip\noindent\textbf{Human evaluations.}
\seciHFfile{human/blind/README.md}{Resource 10} contains R1/R2 judgments for the hard pairs and the blinded reconstruction gaze test.
\seciHFfile{human/online-resource-11/README.md}{Resource 11} links the \seciHFdir{human/online-resource-11/review-protocol}{R3 questions and decisions} for 200 held-out clips to the \seciHFdir{human/online-resource-11/fourth-reader}{R4 actor mappings and event localizations} for 99 of those clips. It includes the query eligibility records and paired-score checks.

\smallskip\noindent\textbf{Additional supplements.}
The \seciHFfile{human/layered-attention-agreement/README.md}{layered attention agreement} files give the frozen actor mappings and per-clip counts for 245 jointly valid clips. The \seciHFfile{human/r5-gaze-audit/README.md}{fifth-reader gaze audit} lists the 202 eligible pair-and-bin queries from that roster. The \seciHFfile{benchmarks/decoder-comparison/README.md}{decoder comparison} reports per-seed scores, validation settings, paired intervals and recording exchanges for the controlled fits.
\Needspace{90pt}
\section{Training and Statistical Methods}\label{appindex:K}

\label{sec:detailed-methods}

\subsection{NeuroSECI Learning Objectives}
\label{sec:loss-details}

The multi-task graph objective is
\begin{equation}
\begin{split}
    \mathcal{L}_{\mathrm{graph}}
    ={}&w_c\mathcal{L}_c+w_p\mathcal{L}_p
      +w_a\mathcal{L}_a+w_I\mathcal{L}_I\\
     &+w_e\mathcal{L}_e+w_r\mathcal{L}_r
      +w_s\mathcal{L}_s ,
\end{split}
    \label{eq:seci-graph-loss}
\end{equation}
In the order above, the weights are $(0.25,0.20,0.35,0.10,0.20,0.25,0.10)$. Count uses weighted cross-entropy. Presence, edge existence, and speech use binary cross-entropy with positive-class weights. For affect and relation type, nonempty multi-label targets become smoothed distributions:
\begin{equation}
    \widetilde y_k=(1-\epsilon)\frac{y_k}{\sum_\ell y_\ell}
                    +\frac{\epsilon}{K},\qquad \epsilon=0.05 .
    \label{eq:seci-training-distribution}
\end{equation}
Class-weighted cross-entropy applies to annotated affect entries and annotated edges between co-present actors. Edge existence uses all ordered distinct co-present pairs; intensity uses smooth L1 on valid entries ($m^I_{it}=1$). Evaluation retains the multi-label targets.

We fit up to 512 character $n$-grams for TF--IDF on training graph descriptions and normalize their vectors $d_n$. The description loss uses
\begin{equation}
    \mathcal L_{\mathrm{cos}}=
        \mathbb E_{n,p}\big[1-\widehat d_{np}^{\top}d_n\big].
    \label{eq:seci-description}
\end{equation}
The description objective is $\mathcal L_{\mathrm{desc}}=\mathcal L_{\mathrm{cos}}+0.10\mathcal L_{\mathrm{text}}$, where $\mathcal L_{\mathrm{text}}$ is within-batch contrastive loss (temperature $0.07$; same-stimulus positives). Retrieval uses cosine similarity.

Cross-viewer contrastive loss $\mathcal L_{\mathrm{view}}$ aligns unit embeddings $z_{np}$ from different viewers of the same stimulus (temperature $0.10$). Input-dependence regularization compares the observed and zero-input evidence $E_q(X,y)$, defined as log probability for count and edge existence, or mean log probability over active labels for affect and conditional relation type. For each valid target,
\begin{equation}
    \ell_q(X,y)=
    \big[\delta-E_q(X,y)+\operatorname{sg}\!\left(E_q(0,y)\right)\big]_+,
    \label{eq:seci-dependence}
\end{equation}
where $\delta=0.05$, $[x]_+=\max(x,0)$ and $\operatorname{sg}$ stops gradients. Both passes use the same participant with dropout disabled. We average valid penalties within each task and then across tasks with valid entries to obtain $\mathcal L_{\mathrm{dep}}$. These terms combine in Eq.~\eqref{eq:seci-total}.

\subsection{Decoder Training and Validation}
\label{sec:fit-details}

We train the original NeuroSECI temporal fusion model with AdamW (learning rate $10^{-4}$, weight decay $0.01$, batch size 96), modality dropout $0.2$, and balanced group sampling. Training stops after ten epochs without sufficient improvement or at 60 epochs. Checkpoint selection maximizes
the weighted validation score in Eq.~\eqref{eq:seci-val-score},
where the affect and relation-type terms are top-one macro F1 over supported classes on annotated actor--bins and edges, respectively; edge F1 uses a 0.5 cutoff on reference co-present ordered distinct pairs. After checkpoint selection, thresholds maximize validation F1 over $\{0.05,0.10,\ldots,0.95\}$ per affect and relation label and separately for presence and speech (0.5 if no positive validation example). Encoder and fusion comparisons use three seeds; engineered EEG-only checkpoints minimize validation loss.

Frozen EEG encoders use 64 scalp channels, mapped to the required montage and standardized within each window; splits, targets, and decoder protocols are shared. For each of three seeds, EEG-only and EEG--fMRI channel controls compare full and scalp-only inputs with matched initialization, data, and optimization but independent checkpoint and threshold selection. Component ablations share one seed and initialization; pooled fMRI replaces temporal vectors with their moments.

\subsection{Paired Statistical Inference}
\label{sec:inference-details}

For the architecture comparison we resample ten-clip blocks within each test episode 5,000 times. Each sampled block retains its viewers, matched and exchanged predictions and all three seeds. We recompute relation macro F1 from pooled confusion counts in each resample. Direction-choice intervals use the paired clip scores. The 95\% percentile intervals describe the three test episodes and are pointwise. For the exploratory direction tests, a two-sided block sign test with 200,000 draws and Holm adjustment covers 75 contrasts across 15 architecture--input combinations and five machine or human scoring conditions.

Cycle comparisons use paired 95\% percentile intervals from 20,000 circular moving-block bootstrap samples (four consecutive S07E10 clips). Validation retrieval exchange uses a two-sided exact test over all $2^{12}$ sign assignments to the twelve pairs. Strict uncertain-affect AUROC differences use 15,000 paired clip resamples stratified by episode and class; strict surprise testing reports false positives because no positive cases remain.

We compare joint human confirmations using exact two-sided McNemar tests. Paired percentile intervals resample targets within episodes. Sensitivity tests flip paired differences jointly within shared visual inputs or episodes. Intervals characterize the sampled episodes and readers.
\end{document}